\documentclass[11pt]{article}
\usepackage[margin=1in]{geometry}
\usepackage[T1]{fontenc}
\usepackage{lmodern,amsmath,amssymb,amsthm,mathtools}
\usepackage{xcolor,booktabs,graphicx,enumitem}
\usepackage{array}
\usepackage{algorithm,algpseudocode}
\newlist{claims}{enumerate}{1}
\setlist[claims]{label=\textup{(\roman*)},leftmargin=*,topsep=4pt,
                 itemsep=4pt,parsep=0pt}
\usepackage[colorlinks=true,linkcolor=teal,citecolor=teal,urlcolor=teal]{hyperref}
\hypersetup{pdftitle={Underdamped Mirror Langevin Algorithms}}
\newtheorem{theorem}{Theorem}[section]
\newcommand{\X}{\mathcal X}
\newcommand{\R}{\mathbb R}
\newcommand{\E}{\mathbb E}
\newcommand{\dd}{\mathrm d}
\newcommand{\eps}{\varepsilon}
\allowdisplaybreaks[2]

\newtheorem{lemma}[theorem]{Lemma}
\newtheorem{proposition}[theorem]{Proposition}
\newtheorem{corollary}[theorem]{Corollary}
\theoremstyle{definition}
\newtheorem{assumption}{Assumption}[section]
\newtheorem{example}{Example}[section]
\theoremstyle{remark}
\newtheorem*{remark}{Remark}
\theoremstyle{plain}
\newcommand{\WG}{\mathcal W_{2,G}}
\newcommand{\WE}{\mathcal W_2}
\newcommand{\ind}{\mathbf 1}
\newcommand{\Prob}{\mathbb P}

\title{Underdamped Mirror Langevin Algorithms\thanks{Code for the numerical
experiments is at \url{https://github.com/gagawjbytw/underdamped_mirror_langevin}.}}
\author{
Xiaoyu Wang\thanks{\raggedright FinTech Thrust, Hong Kong University of Science and Technology (Guangzhou), Guangzhou, Guangdong, People's Republic of China; \texttt{xiaoyuwang@hkust-gz.edu.cn}}
  \and
  Yingli Wang\thanks{\raggedright School of Mathematical Sciences, Fudan University, Shanghai, People's Republic of China; \texttt{yingliwang@fudan.edu.cn}}
  \and
  Lingjiong Zhu\thanks{\raggedright Department of Mathematics, Florida State University, Tallahassee, Florida, United States of America; \texttt{zhu@math.fsu.edu}}}
\date{\today}
\begin{document}
\maketitle

\begin{abstract}
We study the iteration complexity of underdamped mirror Langevin
sampling on convex domains with Hessian metrics.
The underdamped mirror Langevin diffusion (UMLD) considered here specializes the interior
Riemannian Langevin dynamics (Eberle and L\"orler (2026) \textit{J. Funct. Anal.},
\textbf{291}(9), 111605) to Hessian metrics.
For Legendre mirrors with controlled metric
variation and targets with positive lower relative curvature, we prove
exponential convergence of the underdamped mirror Langevin diffusion
and contraction of a randomized position chain.
To implement UMLD in practice, we propose and study a novel discretization scheme, 
underdamped mirror Langevin algorithm
(UMLA). In isometric coordinates, our UMLA integrates a piecewise affine potential exactly along each
randomized trajectory without an acceptance test. At fixed dimension
and relative condition number $\kappa=M/m$, UMLA reaches any fixed intrinsic
Wasserstein tolerance in $\mathcal O(\log\kappa)$ iterations for five
coupled families. For Gaussian, Beta and binary entropy targets,
the mirror Langevin algorithm (MLA) with uniformly bounded deterministic
scalar step sizes requires $\Omega(\kappa)$ iterations at the same
accuracy from the same initial laws. For Beta and binary entropy,
UMLA reaches any sufficiently small fixed Euclidean tolerance in
$\mathcal O(1)$ iterations, while MLA requires $\Omega(\kappa)$.
In experiments on two-dimensional coupled targets, a $100$-dimensional
Gaussian, the uniform law on a $100$-dimensional box and a $30$-dimensional
Bayesian logistic regression posterior based on real data, UMLA reaches
the empirical intrinsic and Euclidean transport tolerances in substantially
fewer outer iterations than MLA. For the logistic regression posterior,
the transport estimates use orthogonal projections.
\end{abstract}

\tableofcontents

\section{Introduction}\label{sec:intro}
In this paper, we propose and study a momentum-based underdamped mirror Langevin algorithm to
sample from a distribution on an open convex set $\X\subseteq\R^d$,
\begin{equation}\label{eqn:pi}
 \pi(\dd x)=p_\pi(x)\dd x,\quad p_\pi(x)=Z^{-1}e^{-f(x)},\qquad
 Z=\int_\X e^{-f(x)}\dd x\in(0,\infty).
\end{equation}
Sampling a given target distribution \eqref{eqn:pi} arises in Bayesian regression \cite{hoff2009first} and deep learning
\cite{wang2016towards,polson2017}.
For large datasets, stochastic gradient Langevin methods reduce the cost
of evaluating $\nabla f$ \cite{dubey2016variance,Raginsky}.

For a quadratic potential on $\R^d$ with extreme Hessian eigenvalues
$0<m\le M$, center the coordinates at the minimizer.
An overdamped Langevin Euler step with constant step size $\alpha>0$
multiplies the mean in each eigendirection by $1-\alpha\lambda$,
where $\lambda$ is the corresponding eigenvalue. Thus stability
requires $\alpha M<2$, and the slow mean has factor $1-\alpha m$. This illustrates the
dependence on conditioning in Langevin error bounds
\cite{Dalalyan,DM,DK2017}. For kinetic Langevin dynamics
\cite{Cheng,Eberle,GGZ,LPW}, the slow mean solves
$\ddot z+\gamma\dot z+mz=0$. Eberle and L\"orler
\cite[Theorems~26--27]{EberleLorlerRelaxation} use singular value gaps
to bound the $L^2$-relaxation time of the joint position and velocity
process. For a Markov semigroup $(P_t)_{t\ge0}$ with invariant law $\nu$,
this time is $t_{\rm rel}=\inf\{t\ge0:\|P_t\|_{L^2_0(\nu)\to L^2_0(\nu)}
\le e^{-1}\}$ \cite[Definition~5]{EberleLorlerLifts}.
For this Gaussian target, their bounds give
$t_{\rm rel}\asymp\max\{1/\gamma,\gamma/m\}$ for all $\gamma>0$.
Thus $\gamma\asymp\sqrt m$ yields $t_{\rm rel}\asymp1/\sqrt m$.

More generally, Eberle and L\"orler
\cite[Example~3 and Theorem~11]{EberleLorlerLifts} show that kinetic
Langevin dynamics and continuous-time randomized Hamiltonian Monte Carlo
are second-order lifts of the overdamped Langevin diffusion.
If the underlying diffusion has relaxation time $T$, they prove that
every second-order lift has relaxation time at least $\sqrt{T/8}$.
Eberle et al.\ \cite[Theorem~12 and Example~15]{EGHLM} use a flow
Poincar\'e inequality to obtain $L^2$ convergence rates for kinetic
Langevin dynamics. For accelerated mixing of randomized Hamiltonian
Monte Carlo on log-concave targets, see \cite{MSWW}.
In mirror coordinates the metric can itself slow down motion, even at
unit relative condition number (Proposition~\ref{pr:barrier}).

\paragraph{Constrained Langevin sampling}
An unadjusted Langevin step \cite{DM} can leave a constrained domain $\X$.
One can project the iterates back to the domain \cite{BEL,Lamperski,PSGLD2026},
reflect the diffusion at the boundary in continuous time
\cite{Mane,Zheng,DFTWZ2025,wang2026constrained,RALD} or penalize constraint violations
\cite{GHZ}. For instance, proximal methods replace a convex set
indicator by a squared distance penalty \cite{DMP,BDMP,2026IslamZhu}.
Mirror methods use a Legendre potential $\phi$ with
$G=\nabla^2\phi\succ0$ and dual coordinates $y=\nabla\phi(x)$.
The inverse on $\mathcal Y=\nabla\phi(\X)$ is $x=\nabla\phi^*(y)$,
where $\phi^*$ is the convex conjugate.
Hsieh et al.\ \cite[Eq.~(3.2)]{Hsieh} apply Euclidean Langevin
dynamics to the dual potential $f(x)+\log\det G(x)$.
With $B_t$ a standard $d$-dimensional Brownian motion,
Zhang et al.\ \cite[Eqs.~(1)--(2)]{Zhang} use the primal gradient
and state-dependent noise in the same coordinates,
\begin{equation}\label{eq:od}
 \dd Y_t=-\nabla f(X_t)\dd t+\sqrt2\left(G(X_t)\right)^{1/2}\dd B_t,
 \qquad X_t=\nabla\phi^*(Y_t).
\end{equation}
The Euler discretization is the \textit{mirror Langevin algorithm} (MLA).
With $\xi\sim\mathcal N(0,I_d)$ independent of the past, the one-step iterate of MLA takes the form
\begin{equation}\label{eq:mla}
 y^+=y-\alpha\nabla f(x)+\sqrt{2\alpha}\left(G(x)\right)^{1/2}\xi,
 \qquad x^+=\nabla\phi^*(y^+).
\end{equation}
Each step $\alpha_j>0$ is deterministic and shared by all coordinates.
The update returns an interior iterate precisely when $y^+\in\mathcal Y$.
Zhang et al.\ \cite[Proposition~1]{Zhang} bound the transport error
with ground cost $|y-y'|^2$. Jiang \cite[Proposition~1 and Theorem~1]{Jiang}
proves exponential decay of relative entropy along \eqref{eq:od} under
a mirror log-Sobolev inequality and, under additional regularity
assumptions, bounds the relative entropy of the MLA iterates.
Other work studies the diffusion and discretizations with vanishing
bias \cite{Chewi,Ahn,Li}.
Baek and Berchuck \cite[Section~3.1, Eq.~(7)]{BaekBerchuck} use
minibatch gradients in a stochastic mirror Langevin algorithm for
Bayesian inference in generalized linear mixed models.

\paragraph{Underdamped mirror Langevin algorithms}
In a pioneering work, Eberle and L\"orler \cite[Section~4]{EberleLorler} establish relaxation
time bounds for Riemannian Langevin dynamics using a Poincar\'e
inequality and a lower Bakry--\'Emery curvature bound.
We specialize their interior diffusion
to the Hessian metric $G=\nabla^2\phi$ and the potential
$U_G=f+\frac12\log\det G$ relative to Riemannian volume.
Changing from velocity $v$ to canonical momentum $p=G(x)v$ gives the
underdamped mirror Langevin diffusion (UMLD) studied in Section~\ref{sec:zhang}.
Its Hamiltonian $U_G+\frac12p^\top G^{-1}p$ also appears in Riemannian Hamiltonian
Monte Carlo \cite{GC,WPL,Kook}. Eberle and L\"orler
\cite[Example~4]{EberleLorlerLifts} pair this Hamiltonian with the
momentum dynamics $\dd p=-\gamma G^{-1}p\,\dd t+\sqrt{2\gamma}\,\dd B_t$
at fixed position.

For unadjusted Hamiltonian Monte Carlo, Bou-Rabee and Eberle
\cite[Section~2.4]{BouRabeeEberle} bound the mixing time of the Verlet
chain and the bias of its invariant law in total variation.
Verheyen \cite[Sections~2.1--2.2]{Verheyen} applies a Metropolis-adjusted
underdamped Langevin algorithm in mirror coordinates to particle event
generation.
Chen et al.\ \cite[Sections~3--5]{CCRZ} use Girsanov-based rejection
sampling on diffusion paths to obtain high-accuracy algorithms for
Euclidean underdamped Langevin dynamics and overdamped mirror Langevin
dynamics. The latter result assumes exact simulation of mirror Brownian
motion.

\paragraph{Our Contributions}
Our main contribution is a discrete-time analysis of the underdamped
mirror Langevin algorithm (UMLA). We bound its iteration complexity
and prove acceleration over MLA for several families of coupled targets.
\begin{enumerate}[leftmargin=*,topsep=3pt,itemsep=2pt,parsep=0pt]
\item \emph{Continuous dynamics and exact flights.}
Even though the convergence bounds have already been established in the seminal
work of \cite{EberleLorler} for the continuous-time underdamped mirror Langevin diffusion (UMLD), 
their curvature bound and discrete spectrum assumption in
\cite[Assumptions~1--2]{EberleLorler} can be difficult to verify in
machine learning applications. In particular, the Bakry--\'Emery
tensor involves second derivatives of $\log\det G$.
For Legendre mirrors with bounded metric variation and targets with
$\nabla^2 f\succeq mG$ (Assumptions~\ref{ass:basic}--\ref{ass:metric}),
we prove exponential convergence of the position law of UMLD and
contraction of the chain of exact Hamiltonian flights (Theorem~\ref{th:exact}).
Proposition~\ref{pr:variation} bounds metric variation via the
Lipschitz constant of $G^{1/2}$ in dual coordinates.
The \hyperref[rem:comparison-el]{remark after Theorem~\ref*{th:exact}}
gives a Gaussian example with Bakry--\'Emery curvature unbounded below.
\item \emph{Discretization and iteration complexity.}
To implement UMLD in practice, one needs a discrete algorithm. 
To the best of our knowledge, we are the first to propose and study UMLA,
based on a discretization scheme of UMLD.
In isometric coordinates, Algorithm~\ref{alg:umla} alternates exact
Hamiltonian flights for a piecewise affine potential with partial
momentum refreshments. We prove that UMLA preserves the grid law
without an acceptance test and separate contraction toward this law
from the interpolation bias (Theorem~\ref{th:mesh}). Under the
uniform bounds in Assumption~\ref{ass:meshscale}, we obtain iteration
bounds for both the intrinsic and Euclidean Wasserstein distances
(Corollary~\ref{cor:complexity}\textup{(ii)--(iii)}).
\item \emph{Curvature-aligned initialization.}
We introduce an initialization for UMLA using the local covariance
in isometric coordinates at a nondegenerate interior minimizer.
The initialization scales each eigendirection by its local standard
deviation, so the local quadratic energy of the initial displacement equals
$|\eta|^2/2$ for the normalized offsets $\eta$, independently of the
covariance eigenvalues, by \eqref{eq:curvature-init}.
We apply this initialization to the $30$-dimensional coupled logistic
regression posterior in Section~\ref{sec:exp-breast-cancer}.
\item \emph{Acceleration over MLA.}
We count each UMLA trajectory, including all face crossings and
momentum refreshments, as one outer iteration. Consider targets of
fixed dimension with relative condition number $\kappa=M/m$ as in
\eqref{eq:relative}.
UMLA reaches fixed intrinsic Wasserstein accuracy in
$\mathcal O(\log\kappa)$ iterations under diagonal scaling with
constant $G$ and for five coupled families
(Theorems~\ref{th:dense}\textup{(ii)} and~\ref{th:full}\textup{(i)}).
These families include two entropy mirrors with unbounded metric
variation (Lemma~\ref{le:models}\textup{(iv)}).
For the Gaussian, Beta and binary entropy families, MLA with uniformly
bounded deterministic scalar step sizes requires $\Omega(\kappa)$
iterations from the same initial laws (Theorem~\ref{th:lower}\textup{(i)}).
For these three families at intrinsic tolerance $\lambda\sqrt\kappa$
with $0<\lambda<0.54\sqrt{3/13}$, UMLA needs $\mathcal O(1)$ iterations and MLA
requires $\Omega(\kappa)$. The same bounds hold at sufficiently small
fixed Euclidean tolerance for Beta and binary entropy
(Theorem~\ref{th:lower}\textup{(ii)--(iii)}).
For Gaussian and Beta, Corollary~\ref{cor:diffusion} compares the two
diffusions in physical time.
\item \emph{Numerical experiments.}
In the $24$ two-dimensional comparisons in Table~\ref{tab:cross},
the empirical transport estimate for UMLA reaches the
prescribed tolerance in two or three outer iterations, compared
with $41$ to $585$ iterations for MLA. On the $100$-dimensional
Gaussian and box targets, the counts at tolerance $0.50$ range
from $2$ to $10$ for UMLA and from $24$ to $729$ for MLA
(Tables~\ref{tab:gaussian100} and~\ref{tab:box100}).
For the $30$-dimensional Bayesian logistic regression posterior on the
UCI breast cancer data, the intrinsic and Euclidean projected transport
estimates reach the reference-based tolerances in $4$ and
$4$ outer iterations by UMLA, compared with $478$ and
$463$ by MLA (Table~\ref{tab:breast-cancer}).
\end{enumerate}

\noindent\begin{minipage}[t]{\linewidth}
\subsection*{Notation}
\phantomsection\label{par:notation}
\begingroup
\small
\renewcommand{\arraystretch}{1.15}
\begin{tabular}{@{}>{\raggedright\arraybackslash}p{0.26\linewidth}
  >{\raggedright\arraybackslash}p{\dimexpr0.74\linewidth-2\tabcolsep\relax}@{}}
\toprule
\textbf{Symbol} & \textbf{Definition} \\
\midrule
$|\cdot|$ & Euclidean norm. \\
$\|\cdot\|_{\rm op},\ \|\cdot\|_{\rm F}$ & Operator and Frobenius norms, respectively. \\
$\|a\|_\infty$ & Essential supremum norm $\operatorname*{ess\,sup}|a|$ with respect to the underlying measure. \\
$A\preceq B$ & $B-A$ is positive semidefinite for symmetric matrices $A,B$. \\
$H_f$ & Hessian $\nabla^2 f$. \\
$|v|_x$ & Local norm $|v|_x:=\sqrt{v^\top G(x)v}$ induced by the Hessian metric at $x$. \\
$D_v h$ & Directional derivative $\sum_{k=1}^d v_k\partial_k h$ of a differentiable scalar, vector or matrix function $h$. \\
$Dw$ & Jacobian of a vector field $w$, with entries $(Dw)_{ij}=\partial_j w_i$. \\
$\operatorname{sym}A$ & Symmetric part $(A+A^\top)/2$ of a square matrix $A$. \\
\addlinespace
$\nu a$ & Integral $\int_E a\,\dd\nu$ for a probability measure $\nu$ on a state space $E$. \\
$\|a\|_\nu$ & $L^2(\nu)$ norm with $\|a\|_\nu^2=\nu(|a|^2)$, using the Frobenius norm for matrices. \\
$\langle a,b\rangle_\nu$ & Inner product $\nu(a^\top b)$ for scalar or vector functions. \\
$L^2_0(\nu)$ & Centered space $\{a\in L^2(\nu):\nu a=0\}$. \\
$F\nu$ & Measure with density $F$ relative to $\nu$. Thus $\mu=F\nu$ means $F=\dd\mu/\dd\nu$. \\
$\mathcal E_\pi(\nu)$ & Density error $\|\dd\nu/\dd\pi-1\|_\pi$ for $\nu\ll\pi$, allowing $+\infty$ when the density ratio is outside $L^2(\pi)$. \\
$Pa(x)$ & $\int_E a(y)P(x,\dd y)$ for a Markov kernel $P$. \\
$(\nu P)(A)$ & $\int_E P(x,A)\nu(\dd x)$. \\
$P^*$ & Adjoint of $P$ on $L^2(\nu)$ when $\nu P=\nu$. \\
$Q_\#\nu$ & Pushforward of $\nu$ by $Q$. \\
\addlinespace
$\ind_A,\ \delta_t$ & Indicator of $A$ and Dirac mass at $t$, respectively. \\
$s_+,\ \log_+s$ & $\max\{0,s\}$ and $\max\{0,\log s\}$ (the latter for $s>0$). \\
$\operatorname{osc}(g)$ & Oscillation $\sup_E g-\inf_E g$ of a bounded function $g$ on $E$. \\
$\sum_{\rm cyc}$ & Sum over $(i,j,k),(j,k,i),(k,i,j)$ for a triple $(i,j,k)$. \\
$c,C$ & Constants that may change from line to line. \\
\addlinespace
$d_B(x,x')$ & For $B=G$ or $I_d$, the infimum of $\int_0^1\sqrt{\dot z_t^\top B(z_t)\dot z_t}\,\dd t$ over piecewise $C^1$ paths $z$ in $\X$ joining $x$ to $x'$. \\
$\Pi(\mu,\nu)$ & Set of all couplings of $\mu$ and $\nu$. \\
$\mathcal W_{2,B},\ \WE$ & Wasserstein distances with ground distances $d_B$ and $d_{I_d}$, respectively. \\
\bottomrule
\end{tabular}
\endgroup
\end{minipage}
\par\medskip

When there is no ambiguity, we use the same symbol for a density
and its associated probability law. The Wasserstein distances are defined by
\begin{equation}\label{eq:wass}
 \mathcal W_{2,B}^2(\mu,\nu)=
 \inf_{\lambda\in\Pi(\mu,\nu)}
 \int_{\X\times\X}\left(d_B(x,x')\right)^2\,\lambda(\dd x,\dd x'),\qquad
 \WE=\mathcal W_{2,I_d},
\end{equation}
We allow the value
$+\infty$ in \eqref{eq:wass}. Convexity gives
$d_{I_d}(x,x')=|x-x'|$. For $\phi(x)=-\log x$ on $(0,\infty)$, the three distances
$d_G$, $d_{I_d}$ and $|y-y'|$ are $|\log(x/x')|$, $|x-x'|$ and
$|1/x-1/x'|$. Taking $x'=2x$ precludes uniform two-sided comparison.

\section{Main Results}\label{sec:results}

\subsection{Preliminaries}\label{sec:zhang}
For the exact dynamics we use Assumptions~\ref{ass:basic}--\ref{ass:metric}
on $f$ and $\phi$.

\begin{assumption}[Basic setting and regularity]\label{ass:basic}
Let $\X\subseteq\R^d$ be open and convex, and let
$f\in C^2(\X)$ with $0<Z<\infty$ in \eqref{eqn:pi}.
The mirror potential $\phi\in C^4(\X)$ satisfies
$G=\nabla^2\phi\succ0$ on $\X$.
\end{assumption}

We use this setting throughout, with the regularity of $\phi$
relaxed to $C^2$ in Theorem~\ref{th:mesh}.

\begin{assumption}[Lower relative curvature]\label{ass:relative}
For some $m>0$,
\begin{equation}\label{eq:lowercurv}
 H_f(x)\succeq mG(x)\qquad (x\in\X).
\end{equation}
\end{assumption}

When an upper bound is available, we define the \emph{relative condition
number} of $f$ with respect to $\phi$ for the given bounds by
\begin{equation}\label{eq:relative}
 mG(x)\preceq H_f(x)\preceq MG(x)\quad(x\in\X),\qquad
 0<m\le M<\infty,\qquad \kappa:=\frac{M}{m}.
\end{equation}
Here $M$ and $m$ are the relative smoothness and relative strong
convexity constants, respectively, following Hendrikx et al.\
\cite[Definition~1 and the text following (9)]{Hendrikx2020}.
The \emph{sharp} relative condition number uses the smallest admissible
$M$ and the largest admissible $m$, namely the supremum and infimum
of $v^\top H_f(x)v/(v^\top G(x)v)$ over $x\in\X$ and $v\ne0$.

\begin{assumption}[Legendre mirror]\label{ass:legendre}
The mirror $\phi$ is Legendre, so $|\nabla\phi(x)|\to\infty$
as $x$ approaches any finite boundary point of $\X$.
\end{assumption}

\begin{remark}[Relation to assumptions in mirror Langevin sampling]
Assumptions~\ref{ass:basic}--\ref{ass:legendre} build on conditions
used in mirror Langevin sampling. Hsieh et al.\ \cite[Assumption~1]{Hsieh}
require a $C^2$ mirror with positive definite Hessian, and
Zhang et al.\ \cite[Section~2.1]{Zhang} use a $C^3$ Legendre mirror.
The lower curvature bound in Assumption~\ref{ass:relative} is the
relative convexity condition of Ahn and Chewi \cite[Assumption~3]{Ahn}
with a positive parameter $m$. Indeed, since
$\nabla^2(f-m\phi)=H_f-mG$, \eqref{eq:lowercurv} holds if and only
if $f-m\phi$ is convex.
\end{remark}

\paragraph{Hamiltonian dynamics}
Let $p$ denote momentum. To obtain a position marginal proportional
to $e^{-f}$ and a conditional momentum law $\mathcal{N}(0,G(x))$, take
\begin{equation}\label{eq:ham}
 \mathcal H(x,p)=f(x)+\frac12\log\det G(x)
                    +\frac12p^\top(G(x))^{-1}p .
\end{equation}
Write $\widehat\pi(\dd x,\dd p)=\pi(\dd x)\mathcal{N}(0,G(x))(\dd p)$.
The \textit{underdamped mirror Langevin diffusion} (UMLD) is given by
\begin{equation}\label{eq:sde}
 \dd X_t=G^{-1}P_t\,\dd t,\qquad
 \dd P_t=-\nabla_x\mathcal H\,\dd t-\gamma P_t\,\dd t+
             \sqrt{2\gamma}\,G^{1/2}\dd B_t ,
\end{equation}
where $\gamma>0$ is the friction coefficient, $G=G(X_t)$ and $\nabla_x\mathcal H$ is evaluated at $(X_t,P_t)$.
The conservative part has velocity $v=G^{-1}p$ and generator
$\mathcal A$ given by
\begin{align}
 \dot x&=v,\quad
 \dot p_i=-\partial_i f+
  \frac12\left(v^\top(\partial_i G)v-
             \operatorname{tr}\left(G^{-1}\partial_i G\right)\right),\label{eq:hamflow}\\
 \mathcal A&=\nabla_p\mathcal H\cdot\nabla_x
                 -\nabla_x\mathcal H\cdot\nabla_p .\notag
\end{align}
The force follows from \eqref{eq:ham} by differentiating $G^{-1}G=I_d$
and $\log\det G$. Under Assumption~\ref{ass:basic}, $f\in C^2(\X)$
and $G=\nabla^2\phi\in C^2(\X)$, so the Hamiltonian vector field
in \eqref{eq:hamflow} is $C^1$.

\paragraph{Metric variation}
The force in \eqref{eq:hamflow} involves the first derivatives
of $G$. Using the directional derivative $D_vG$, define the
normalized derivative $\mathcal T_x(v)$ and, when $H_f\succ0$,
its size relative to $H_f$ by
\begin{equation}\label{eq:variation}
 \mathcal T_x(v):=G^{-1/2}(D_vG)G^{-1/2},\qquad
 \Lambda:=\sup_{x\in\X,\,v\ne0}
     \frac{\|\mathcal T_x(v)\|_{\rm F}}{\sqrt{v^\top H_f v}} .
\end{equation}
An upper bound on $\Lambda$ determines the contraction rates in
Theorem~\ref{th:exact}. To control $G$ near the boundary of $\X$,
Lemma~\ref{le:proper} uses the following bound.

\begin{assumption}[Bounded metric variation]\label{ass:metric}
There exists a constant $0\le K<\infty$ such that
\begin{equation}\label{eq:metricK}
 \|\mathcal T_x(v)\|_{\rm F}\le K|v|_x
 \qquad (x\in\X,\ v\in\R^d).
\end{equation}
\end{assumption}

\begin{remark}[Relation to self-concordance]
For $K=2$, \eqref{eq:metricK} is the strong self-concordance condition
of Laddha, Lee and Vempala \cite[Definition~3]{LLV}.
For $G=\nabla^2\phi\succ0$, classical self-concordance as used by
Ahn and Chewi \cite[Assumption~1]{Ahn} is equivalent to
\[
 \|\mathcal T_x(u)\|_{\rm op}\le 2M_\phi |u|_x
 \qquad (x\in\X,\ u\in\R^d),
\]
where $|u|_x$ is the local norm defined in \hyperref[par:notation]{Notation}.
Indeed, applying \cite[Supplement, Proposition~2]{Ahn} to $u$ and $-u$ gives
$-2M_\phi |u|_xG\preceq D_uG\preceq 2M_\phi |u|_xG$.
By \eqref{eq:variation}, conjugation by $G^{-1/2}$ yields the operator norm bound.
Since $\|A\|_{\rm op}\le\|A\|_{\rm F}\le\sqrt d\,\|A\|_{\rm op}$,
classical self-concordance implies Assumption~\ref{ass:metric} with
$K=2\sqrt d\,M_\phi$. Conversely, \eqref{eq:metricK} gives classical
self-concordance with $M_\phi=K/2$.

The Frobenius norm also determines the variance of the Hamiltonian
force. For $\xi\sim\mathcal N(0,I_d)$ and a symmetric matrix $A$,
diagonalize $A$ with eigenvalues $\lambda_1,\ldots,\lambda_d$.
Independence in the eigenbasis and $\operatorname{Var}(\xi_i^2)=2$ give
\begin{equation}\label{eq:gaussian-quadratic}
 \E\left[\xi^\top A\xi\right]=\operatorname{tr}A,\qquad
 \operatorname{Var}\left(\xi^\top A\xi\right)=2\sum_{i=1}^d\lambda_i^2
 =2\|A\|_{\rm F}^2 .
\end{equation}
At fixed $x$, take $A=\mathcal T_x(u)$ and $p=G^{1/2}\xi$.
By \eqref{eq:hamflow}, \eqref{eq:gaussian-quadratic} and \eqref{eq:metricK},
\begin{align*}
 -u^\top\nabla_x\mathcal H(x,p)+u^\top\nabla f(x)
 &=\frac12\left(\xi^\top A\xi-\operatorname{tr}A\right),\\
 \operatorname{Var}_{p\sim\mathcal N(0,G(x))}
 \left(-u^\top\nabla_x\mathcal H(x,p)\right)
 &=\frac12\|A\|_{\rm F}^2\le\frac12 K^2|u|_x^2.
\end{align*}
\end{remark}

By \eqref{eq:variation}, \eqref{eq:lowercurv} and \eqref{eq:metricK},
$\Lambda\le K/\sqrt m$. Conversely, if $H_f\preceq MG$ and
$\Lambda<\infty$, then $\|\mathcal T_x(v)\|_{\rm F}\le
\Lambda\sqrt{v^\top H_f v}\le\Lambda\sqrt M\,|v|_x$.

The next proposition compares the bounds in Assumptions~\ref{ass:relative}
and~\ref{ass:metric} with the quantities used by Zhang et al.\
\cite[Section~2.1]{Zhang} in dual coordinates. In particular, it
recovers their relative curvature bound
\cite[Proposition~9]{Zhang}.

\begin{proposition}[Relative curvature and metric variation]\label{pr:variation}
Under Assumption~\ref{ass:basic}, let $\Delta h=h(x)-h(x')$ and define
\begin{equation}\label{eq:dualconstants}
 m_Z=\inf_{\substack{x,x'\in\X\\x\ne x'}}
 \frac{\langle\Delta\nabla f,\Delta\nabla\phi\rangle}{|\Delta\nabla\phi|^2},
 \qquad
 \kappa_Z=\sup_{\substack{x,x'\in\X\\x\ne x'}}
 \frac{\sqrt{2}\,\|\Delta(G^{1/2})\|_{\rm F}}{|\Delta\nabla\phi|}.
\end{equation}
We allow $m_Z=-\infty$ and $\kappa_Z=+\infty$. Then
\begin{equation}\label{eq:Zmetric}
 m_Z\le\inf_{x\in\X,\,v\ne0}\frac{v^\top H_f(x)v}{v^\top G(x)v},
 \qquad
 \sup_{x\in\X,\,v\ne0}\frac{\|\mathcal T_x(v)\|_{\rm F}}{|v|_x}
 \le\sqrt{2d}\,\kappa_Z .
\end{equation}
Under Assumptions~\ref{ass:relative} and~\ref{ass:metric},
\begin{equation}\label{eq:Zlambda}
 \Lambda\le\frac{\min\{K,\sqrt{2d}\,\kappa_Z\}}{\sqrt m}.
\end{equation}
\end{proposition}

The proof is given in Appendix~\ref{proof:variation}.

For constant $G$, $\Lambda=0$ whenever $H_f\succ0$. An unscaled
logarithmic barrier satisfies Assumption~\ref{ass:metric} with $K=2$
(see the calculation in Appendix~\ref{app:geometry}), and hence
$\Lambda\le 2/\sqrt m$ under Assumption~\ref{ass:relative}.

\subsection{Discrete-time sampling}\label{sec:discrete}
We use coordinates in which the kinetic energy is Euclidean and
interpolate the potential by a piecewise affine function.

\begin{assumption}[Isometric chart]\label{ass:chart}
There is a $C^1$ diffeomorphism $Q$ from $\X$ onto an open rectangle
$\mathcal Q$ satisfying $(DQ)^\top DQ=G$.
\end{assumption}

For constant $G$ on $\R^d$ take $Q(x)=G^{1/2}x$. More generally,
on $\X=\prod_{i=1}^d I_i$ a separable mirror
$\phi(x)=\sum_{i=1}^d\phi_i(x_i)$ gives the chart
\begin{equation}\label{eq:chart-sep}
 Q_i(x_i)=\int_{c_i}^{x_i}\sqrt{\phi_i''(s)}\,\dd s,\qquad c_i\in I_i .
\end{equation}
Since $Q_i'=\sqrt{\phi_i''}>0$, each $Q_i(I_i)$ is an interval.
The target $f$ may couple the coordinates. The dual map
$\nabla\phi$ used in \cite{Hsieh,Zhang} induces $G^2$.
Lemma~\ref{le:chart-obstruction}\textup{(ii)} gives a nonseparable
mirror for which Assumption~\ref{ass:chart} fails even locally.
By Assumption~\ref{ass:chart}, $|\det DQ(x)|=\sqrt{\det G(x)}$.
Thus for $q=Q(x)$,
\begin{equation}\label{eq:U}
 U(q)=f(x)+\frac12\log\det G(x),\qquad
 Q_\#\pi(\dd q)=\rho(q)\dd q=Z^{-1}e^{-U(q)}\dd q .
\end{equation}
For the exact dynamics, $G\in C^2$ implies $Q\in C^3$ by
Lemma~\ref{le:chart-obstruction}\textup{(i)}. Let $v$ denote momentum
in the $q$ chart. The transformation $p=(DQ)^\top v$ preserves $p^\top\dd x=v^\top\dd q$,
and transforms \eqref{eq:ham} into $U(q)+|v|^2/2$.
Thus $\dot q=v$ and $\dot v=-\nabla U$. For $J=DQ(x)$,
$J^{-\top}G^{1/2}$ is orthogonal since $J^\top J=G$. Hence
$J^{-\top}p\sim\mathcal N(0,I_d)$ conditionally on $x$ under
$\widehat\pi$.

The metric identity gives 
\[
\left|\frac{\dd}{\dd t}Q(z_t)\right|^2
=\dot z_t^\top G(z_t)\dot z_t.
\]
Every path therefore has length
at least $|Q(x)-Q(x')|$. The segment in $\mathcal Q$ joining
these two images pulls back to a $C^1$ path of this length.
Transporting couplings by $Q$ and $Q^{-1}$ yields
\begin{equation}\label{eq:iso}
 d_G(x,x')=|Q(x)-Q(x')|,\qquad
 \WG(\mu,\pi)=\WE\left(Q_\#\mu,Q_\#\pi\right).
\end{equation}

Take a locally finite rectangular grid in $q$, with mesh points
tending to both ends of each interval. We use $\delta$ to index
the grid, allowing the spacing to vary across cells. For a cell
$C=\prod_{i=1}^d[l_i,u_i]$, let $\lambda_i(q)=(q_i-l_i)/(u_i-l_i)$.
For each permutation $\sigma$ of $\{1,\ldots,d\}$ take the simplex
\begin{equation}\label{eq:triangulation}
 S_\sigma(C)=\{q\in C:1\ge\lambda_{\sigma(1)}(q)\ge\cdots
                        \ge\lambda_{\sigma(d)}(q)\ge0\}.
\end{equation}
Let $V$ be the continuous piecewise affine interpolant of $U$ on
these simplices. The $d+1$ vertices of each simplex
are obtained by successively increasing one component from
its lower to its upper endpoint in decreasing fractional order.
Once the chart is fixed, the nodal values of $U$ in \eqref{eq:U}
depend only on $f$ and $G$. Thus $C^2$ regularity of the mirror
suffices for this construction.

\paragraph{Curvature-aligned initialization}
Suppose $f$ has an interior minimizer $\widehat x\in\X$ with
$H_f(\widehat x)\succ0$. Let $q_\star=Q(\widehat x)$ and
$J_\star=DQ(\widehat x)$. Since $\nabla f(\widehat x)=0$, differentiation
of $f\circ Q^{-1}$ at $q_\star$ gives
\[
 \nabla^2(f\circ Q^{-1})(q_\star)
 =J_\star^{-\top}H_f(\widehat x)J_\star^{-1}.
\]
The local covariance associated with this Hessian is
\[
 C_q=J_\star H_f(\widehat x)^{-1}J_\star^\top.
\]
By $J_\star^\top J_\star=G(\widehat x)$, the relative curvature bounds
\eqref{eq:relative} yield $M^{-1}I_d\preceq C_q\preceq m^{-1}I_d$.
Let $C_q=O_\star D_qO_\star^\top$ be an eigendecomposition, where
$O_\star$ is orthogonal and $D_q$ is diagonal and positive definite.
In the quadratic approximation of $f\circ Q^{-1}$ at $q_\star$,
a displacement $sO_\star e_j$ has energy $s^2/(2(D_q)_{jj})$.
Thus a given displacement incurs larger quadratic energy in directions
with smaller local variance. To normalize the quadratic energies
of the initial displacement across eigendirections, we initialize by
\begin{equation}\label{eq:curvature-init}
 Q(X_0)=q_\star+O_\star D_q^{1/2}\eta,
\end{equation}
where $\eta$ has bounded support chosen so that
$q_\star+O_\star D_q^{1/2}\eta\in\mathcal Q$ almost surely.
Each eigendirection is scaled by its local standard deviation, and
\[
 \frac12\left(Q(X_0)-q_\star\right)^\top C_q^{-1}
 \left(Q(X_0)-q_\star\right)=\frac12|\eta|^2.
\]
For a fixed law of $\eta$, the local quadratic displacement is thus
independent of the eigenvalues of $C_q$.

\paragraph{Exact Hamiltonian flights}
We first define a reference position kernel $P$ using the exact flow
\eqref{eq:hamflow} in the original coordinates $(x,p)$.
By Lemma~\ref{le:proper}, Assumptions~\ref{ass:basic}--\ref{ass:metric} imply that
$\mathcal H$ has compact sublevels. Thus the flow \eqref{eq:hamflow}
is global and preserves $\widehat\pi$ by energy conservation and
the identity $\operatorname{div}(\nabla_p\mathcal H,
-\nabla_x\mathcal H)=0$.

The reference chain and the algorithm below use the same time scale
$r>0$ and clock interval $h>0$. Let $\gamma=1/(2r)$,
$L=\lceil3r/h\rceil$ and $T=Lh$.
For one step of $P$ from $x_0=x$, draw $p_0\sim\mathcal N(0,G(x))$
and independently draw the observation time $\tau$ from
\begin{equation}\label{eq:time}
 \frac12\operatorname{Unif}(0,T)
       +\frac1{2L}\sum_{j=1}^L\delta_{jh}.
\end{equation}
Run \eqref{eq:hamflow} to $\tau$, applying at clock times $jh<\tau$
the momentum refreshment
\begin{equation}\label{eq:ou}
 p_{jh}=\beta p_{jh-}+\sqrt{1-\beta^2}\left(G(x_{jh})\right)^{1/2}\xi_j,
 \qquad \beta=e^{-\gamma h},\qquad \xi_j\sim \mathcal{N}(0,I_d).
\end{equation}
The law of $x_\tau$ is $P(x,\cdot)$. All innovations are independent.
Each flight preserves $\widehat\pi$, and \eqref{eq:ou} preserves
the conditional Gaussian. Thus $\pi P=\pi$.

\paragraph{One-step update of UMLA}
In the \textit{underdamped mirror Langevin algorithm} (UMLA),
given $x_n\in\X$, set $q_0=Q(x_n)$ and $t_0=0$.
Draw $v_0\sim\mathcal N(0,I_d)$ and independently draw the observation time
\begin{equation}\label{eq:mixture}
 \tau\sim\frac78\operatorname{Unif}[1.5r,2.1r]
       +\frac1{16}\operatorname{Unif}(0,T)
       +\frac1{16L}\sum_{j=1}^L\delta_{jh}.
\end{equation}
The last two terms equal one eighth of the law in \eqref{eq:time}.
Since $T\ge3r$, we have $\tau\le T$. Section~\ref{sec:exp-coupled}
explains the choice of the window $[1.5r,2.1r]$.

Let $k$ index the substeps within iteration $n$. For $t_k<\tau$,
let $b_k:=-\nabla(V|_{S_k})$ be the constant force in the current
simplex $S_k$ and let $s_{{\rm face},k}$ be the time to the next
face crossing under this force. Each substep ends at a face crossing,
a clock time or $\tau$, whichever comes first. Set
\begin{equation}\label{eq:umla-time}
 j_k:=\lfloor t_k/h\rfloor+1,\qquad
 s_k:=\min\left\{s_{{\rm face},k},\,j_kh-t_k,\,\tau-t_k\right\},\qquad
 t_{k+1}:=t_k+s_k .
\end{equation}
With $s_k$ from \eqref{eq:umla-time}, update the position and momentum of UMLA by
\begin{align}
 q_{k+1}&=q_k+s_kv_k+\frac12s_k^2 b_k,\qquad
 v_{k+1}^-=v_k+s_k b_k,\label{eq:flight}\\
 v_{k+1}&=
 \begin{cases}
  \beta v_{k+1}^-+\sqrt{1-\beta^2}\,\xi_{j_k},
      & t_{k+1}=j_kh<\tau,\\
  v_{k+1}^-, & \text{otherwise}.
 \end{cases}\label{eq:umla}
\end{align}
Here $v_{k+1}^-$ is the momentum before refreshment, $\beta=e^{-\gamma h}$,
and the $\xi_j\sim\mathcal N(0,I_d)$ are independent of one another,
$v_0$ and $\tau$. In isometric coordinates, \eqref{eq:flight} advances
the Hamiltonian part of \eqref{eq:sde} with $U$ replaced by $V$.
At a refreshment the position is fixed, so the transformation
$v=J^{-\top}p$ with $J=DQ(x)$ takes the noise in \eqref{eq:ou} to
$\sqrt{1-\beta^2}$ times a fresh standard Gaussian, since
$J^{-\top}G^{1/2}$ is orthogonal. Thus \eqref{eq:umla} is the
refreshment \eqref{eq:ou} in isometric coordinates.

To compute $s_{{\rm face},k}$, write $\Phi_s^b(q,v)=(q(s),v(s))$
for the map in \eqref{eq:flight} with step size $s$ and force $b$.
For each face of $S_k$ with outward normal $\nu$ and supporting plane
$\nu^\top q=c$, solve $\nu^\top(q_k+sv_k+s^2b_k/2)=c$.
Let $s_{{\rm face},k}$ be the smallest strictly positive root over all
faces, or $+\infty$ if none exists. At a regular hit exactly one
face attains this minimum and $\nu^\top(v_k+s_{{\rm face},k}b_k)>0$.
Switch to the adjacent simplex at each regular crossing before
$\tau$ and recompute the force. Since the simplices share $d$ vertices, this
requires at most one new value of $U$.

Algorithm~\ref{alg:umla} repeats \eqref{eq:umla-time}--\eqref{eq:umla}
until $t_k=\tau$ and returns the next position without an acceptance test,
\[
 N_\tau=\min\{k\ge0:t_k=\tau\},\qquad x_{n+1}=Q^{-1}(q_{N_\tau}).
\]
Declare a path exceptional if it starts on a face, encounters a
tangency or multiple faces at once, hits a face at a clock or
terminal time, or has infinitely many crossings by $\tau$.
On this event define $x_{n+1}=x_n$. The conditional law of $x_{n+1}$
given $x_n$ defines $P_\delta(x_n,\cdot)$. Theorem~\ref{th:mesh}\textup{(i)}
shows that the exceptional paths have probability zero for the initial
laws considered there.

\begin{algorithm}[htbp]
\caption{One iteration of the underdamped mirror Langevin algorithm (UMLA)}
\label{alg:umla}
\begin{algorithmic}[1]
\Require Position $x$, chart $Q$, interpolant $V$, time scale $r$ and interval $h$.
\State Set $q=Q(x)$, $t=0$, $j=1$, $\beta=e^{-h/(2r)}$,
       $L=\lceil3r/h\rceil$ and $T=Lh$.
\State Draw $v\sim\mathcal N(0,I_d)$ and independently draw $\tau$ from \eqref{eq:mixture}.
\If{$q$ lies on a face} \State \Return $x$. \EndIf
\State Locate the unique simplex $S$ containing $q$ and set $b=-\nabla(V|_S)$.
\While{$t<\tau$}
  \State Compute $s_{\rm face}$ from \eqref{eq:flight} and set
         $s=\min\{s_{\rm face},jh-t,\tau-t\}$.
  \If{$s=s_{\rm face}$ and (the hit is irregular or $t+s\in\{jh,\tau\}$)}
    \State \Return $x$.
  \EndIf
  \State Update $(q,v,t)\gets\left(q+sv+s^2b/2,v+sb,t+s\right)$.
  \If{$t=\tau$}
    \State \Return $Q^{-1}(q)$.
  \ElsIf{$s=s_{\rm face}$}
    \State Replace $S$ by the adjacent simplex and set $b=-\nabla(V|_S)$.
  \Else
    \State Draw an independent $\xi_j\sim\mathcal N(0,I_d)$.
    \State Set $v\gets\beta v+\sqrt{1-\beta^2}\,\xi_j$ and $j\gets j+1$.
  \EndIf
\EndWhile
\end{algorithmic}
\end{algorithm}

\subsection{Contraction and discretization error}\label{sec:contract}
For $H_f\succ0$, the conversion from a density error to
$\mathcal W_{2,B}$ uses
\begin{equation}\label{eq:S}
 S_B^2=\sup_{x\in\X,\,v\ne0}
       \frac{v^\top B(x)v}{v^\top H_f(x)v},
 \qquad B=G\ \text{or}\ I_d .
\end{equation}
By \eqref{eq:lowercurv} and \eqref{eq:S}, $S_G\le1/\sqrt m$.
If also $G\succeq g_* I_d$ for some $g_*>0$, then
$S_{I_d}\le1/\sqrt{mg_*}$.
The next theorem bounds the density error $\mathcal E_\pi$ at
deterministic times for the diffusion and at randomized times for the exact flights.

\begin{theorem}[Continuous diffusion and exact flights]\label{th:exact}
Suppose Assumptions~\ref{ass:basic}--\ref{ass:metric} hold.
Start from $\mu=F\pi$ with $F\in L^2(\pi)$ and draw the initial
momentum conditionally from $\mathcal{N}(0,G(X_0))$.
Set $r=1/\sqrt m$, $\gamma=1/(2r)$ and choose $0<h\le r$.
For any finite upper bound $\Lambda_0$ on $\Lambda$ in
\eqref{eq:variation}, for example $K/\sqrt m$, let
\begin{equation}\label{eq:directD}
 D=\sqrt{1+2(1+\Lambda_0/2)^2}.
\end{equation}
\begin{claims}
\item\label{it:exact-diffusion} \emph{Continuous-time contraction.}
Let $\nu_t$ be the position law of \eqref{eq:sde}. Then
\begin{equation}\label{eq:cont}
 \mathcal E_\pi(\nu_t)\le C_D e^{-c_D t/r}\|F-1\|_\pi,\qquad t\ge0,
\end{equation}
where $\sigma=[4(1+(D+1/2)^2)]^{-1}$,
$C_D=\sqrt{(1+\sigma)/(1-\sigma)}$ and
$c_D=\sigma/[2(1+\sigma)]$.

\item\label{it:exact-flights} \emph{Discrete-time contraction with exact flights.}
The position kernel $P$ defined by \eqref{eq:time}--\eqref{eq:ou} satisfies
\begin{equation}\label{eq:exact}
 \mathcal E_\pi(\mu P^n)\le\theta^n\|F-1\|_\pi,\qquad
 \theta=\sqrt{1-[8(D+1)^2]^{-1}},\qquad n\ge0.
\end{equation}

\item\label{it:exact-wasserstein} \emph{Wasserstein error bounds.}
For $\nu=\nu_t$ or $\nu=\mu P^n$,
\begin{align}
 \mathcal W_{2,B}(\nu,\pi)&\le 2S_B\mathcal E_\pi(\nu)
                    \qquad(S_B<\infty),\label{eq:exactW}\\
 \WE(\nu,\pi)&\le\sqrt2\left(\E_\pi\left[|X|^4\right]\right)^{1/4}
                         \left(\mathcal E_\pi(\nu)\right)^{1/2}.\label{eq:exactE}
\end{align}

\item\label{it:exact-cost} \emph{Cost per iteration.}
Each iteration of $P$ uses at most $L=\lceil3r/h\rceil$
exact Hamiltonian intervals and at most $4/\sqrt m$ units of physical time.
\end{claims}
\end{theorem}

The proof is given in Appendix~\ref{proof:exact}. Both contraction
arguments use the Hamiltonian observables $W=p^\top G^{-1}\nabla u$
and $\mathcal A W$ for $u\in C_c^\infty(\X)$. The transport estimates
used for the Wasserstein bounds are proved in Appendix~\ref{app:transport}.

Under \eqref{eq:relative}, taking $h=1/\sqrt M$ gives
$L=\lceil3\sqrt\kappa\rceil\le4\sqrt\kappa$. By Proposition~\ref{pr:variation}, we may take
$\Lambda_0=\min\{K,\sqrt{2d}\,\kappa_Z\}/\sqrt m$ in \eqref{eq:directD}.
In particular, $\kappa_Z^2\le2m$ gives $\Lambda\le2\sqrt d$
by \eqref{eq:Zlambda}.
Lemma~\ref{le:weighted-contraction} gives the contraction estimates
under a weighted Poincar\'e inequality.

\begin{remark}[Comparison with Eberle and L\"orler]
\phantomsection\label{rem:comparison-el}
Since $\dd\operatorname{vol}_G=\sqrt{\det G}\,\dd x$, the potential
$U_G=f+\frac12\log\det G$ gives $e^{-U_G}\dd\operatorname{vol}_G=e^{-f}\dd x$.
With $p=G(x)v$, the Hamiltonian $U_G(x)+\frac12v^\top G(x)v$ in
\cite[Section~4.1]{EberleLorler} becomes \eqref{eq:ham}, and the
velocity noise becomes the momentum noise in \eqref{eq:sde}.

Let $\nabla^G$ be the Levi--Civita connection of $G$. We use the
curvature convention of \cite[Sections~3.1.1 and~3.1.4]{Petersen}.
For vector fields $v,w,z$, the Riemann curvature tensor and its
contraction, the Ricci tensor, are given by
\[
 \mathcal R_G(z,v)w
 =\nabla^G_z\nabla^G_v w-\nabla^G_v\nabla^G_z w-\nabla^G_{[z,v]}w,
 \qquad
 \operatorname{Ric}_G(v,w)
 =\operatorname{tr}\left(z\mapsto\mathcal R_G(z,v)w\right).
\]
For the weight $e^{-U_G}$ relative to $\dd\operatorname{vol}_G$,
the Bakry--\'Emery Ricci tensor \cite[p.~377]{WeiWylie} is
\begin{equation}\label{eq:weighted-ricci}
 \operatorname{Ric}_{G,U_G}=\operatorname{Ric}_G+\operatorname{Hess}_G U_G,
 \qquad
 \operatorname{Hess}_G U_G(v,w)=v(wU_G)-\left(\nabla^G_v w\right)U_G .
\end{equation}

Eberle and L\"orler \cite[Assumptions~1--2]{EberleLorler} assume a
Poincar\'e inequality with constant $1/m_{\rm EL}$, discrete spectrum
of the weighted Laplacian and
$\operatorname{Ric}_{G,U_G}\succeq-\rho_{\rm EL}G$.
For a suitable choice of friction, they obtain
$t_{\rm rel}=\mathcal O\left(m_{\rm EL}^{-1/2}\sqrt{1+\rho_{\rm EL}/m_{\rm EL}}\right)$
\cite[proof of Corollary~17]{EberleLorler}.
For Hessian metrics, let $w=G^{-1}\nabla u$ with $u\in C_c^\infty(\X)$
and $a=\operatorname{div}w-\nabla f\cdot w$.
Step~1 of the proof of Theorem~\ref{th:exact} establishes the
integration by parts identity
\[
 \left\|G^{1/2}DwG^{-1/2}\right\|_\pi^2+\left\|H_f^{1/2}w\right\|_\pi^2=\|a\|_\pi^2 .
\]
Together with \eqref{eq:lowercurv} and \eqref{eq:variation}, this gives
$\|p^\top w\|_{\widehat\pi}\le m^{-1/2}\|a\|_\pi$ and
$\|\mathcal A(p^\top w)\|_{\widehat\pi}\le D\|a\|_\pi$.
By \eqref{eq:directD}--\eqref{eq:cont},
\[
 \mathcal E_\pi(\nu_t)\le\frac12\mathcal E_\pi(\mu)
 \qquad\text{for}\qquad
 t\ge\frac{\log(2C_D)}{c_D\sqrt m}
 =\mathcal O\!\left(\frac{1+\Lambda_0^2}{\sqrt m}\right).
\]

The curvature bound can fail even for a Gaussian target. On $\X=\R$,
let $f(x)=x^2/2$ and $\phi(x)=x^2-\sin x$. Since $1\le G(x)=2+\sin x\le3$
and $|G'(x)|\le1$, Assumptions~\ref{ass:basic}--\ref{ass:metric}
hold with $m=1/3$ and $K=1$, and \eqref{eq:variation} gives $\Lambda\le1$.
In the coordinate $q=Q(x)$ with $Q'=\sqrt G$, the metric is
$\dd q^2$ and $U=U_G\circ Q^{-1}$ by \eqref{eq:U}. Thus
$\nabla^G_{\partial_q}\partial_q=0$ and $\mathcal R_G=0$.
By \eqref{eq:weighted-ricci},
\[
 \operatorname{Ric}_G=0,\qquad
 \operatorname{Ric}_{G,U_G}(\partial_q,\partial_q)=U''(q).
\]
At $x_n=2\pi n$ we have $G(x_n)=2$, $G'(x_n)=1$ and $G''(x_n)=0$.
Thus \eqref{eq:U} gives
\[
 U''(Q(x_n))
 =\left.\frac{1}{\sqrt G}\frac{\dd}{\dd x}
   \left(\frac{x+G'/(2G)}{\sqrt G}\right)\right|_{x=x_n}
 =\frac{13}{32}-\frac{x_n}{8}\longrightarrow-\infty .
\]
Conversely, \cite[Remark~12]{EberleLorler} covers uniform sampling
with reflection on smooth compact convex domains, where $H_f=0$
and \eqref{eq:lowercurv} fails.
\end{remark}

A large metric in a narrow strip reduces the normal velocity.
The example below gives a mixing time lower bound of order $N$
at unit relative condition number.

\begin{proposition}[Slow convergence at unit relative condition number]\label{pr:barrier}
For each $N\ge1$ there exist $f_N=\phi_N\in C^\infty(\R^2)$
with the following properties.
\begin{claims}
\item\label{it:barrier-geometry} \emph{Geometry.}
For every $x\in\R^2$ we have $f_N(-x)=f_N(x)$ and
\[
 H_{f_N}=G_N=\nabla^2\phi_N\succeq I_2,\qquad
 \partial_{12}f_N>0 .
\]
In particular, the sharp relative condition number is one.

\item\label{it:barrier-mass} \emph{Mass in the opposite half-plane.}
Let $\pi_N(\dd x)=Z_N^{-1}e^{-f_N(x)}\dd x$ and
$\nu_{N,x}=\mathcal N(0,G_N(x))$.
Start from $X_0\sim\pi_N(\cdot\mid x_1>0)$ and
$P_0\mid X_0=x\sim\nu_{N,x}$. Let $\mu_t$ be the position law
of either \eqref{eq:sde} with $\gamma>0$ or \eqref{eq:hamflow}
with momentum updates on an independent locally finite schedule.
Conditional on this schedule, the $j$-th update fixes $x$ and
uses a Markov kernel $R_{j,x}$ with $\nu_{N,x}R_{j,x}=\nu_{N,x}$.
Then
\begin{equation}\label{eq:barrier-crossing}
 \mu_t(x_1\le0)\le Ct/N \qquad(t\ge0).
\end{equation}

\item\label{it:barrier-wasserstein} \emph{Wasserstein lower bounds.}
For either dynamics in \textup{(ii)},
\begin{equation}\label{eq:barrier-lower}
 \mathcal W_{2,G_N}(\mu_t,\pi_N)\ge\WE(\mu_t,\pi_N)\ge c_0
 \qquad(0\le t\le c_1N).
\end{equation}
\end{claims}
The constants $C,c_0,c_1>0$ are independent of $N$, $\gamma$,
the schedule and the momentum kernels.
\end{proposition}

The proof is given in Appendix~\ref{proof:barrier}.

\paragraph{Confinement and interpolation error}
Since UMLA uses the piecewise affine interpolant $V$ of $U$ to compute
Hamiltonian flights exactly, we study the bias in its invariant
distribution introduced by this interpolation.

\begin{assumption}[Confinement of the grid law]\label{ass:interpolant}
Let $V$ be the interpolant from Section~\ref{sec:discrete}.
\begin{claims}
\item\label{it:grid-compact} \emph{Compactness.}
The sublevel sets of $V$ are compact in $\mathcal Q$.
\item\label{it:grid-normalization} \emph{Normalization.}
The integral $Z_\delta:=\int_{\mathcal Q}e^{-V(q)}\,\dd q$ belongs to $(0,\infty)$.
\end{claims}
\end{assumption}

The next lemma gives separate criteria for the two parts of
Assumption~\ref{ass:interpolant} and bounds the density error
in terms of the interpolation error.

\begin{lemma}[Confinement and density bounds for the grid law]\label{le:grid-law}
Under Assumption~\ref{ass:chart}, let $V$ interpolate $U$ from
\eqref{eq:U} on the triangulation in Section~\ref{sec:discrete}.
Let $\eta=2\|V-U\|_\infty$, allowing $\eta=\infty$.
\begin{claims}
\item If $U$ has compact sublevels in $\mathcal Q$, then
Assumption~\ref{ass:interpolant}\ref{it:grid-compact} holds.
\item Under Assumption~\ref{ass:interpolant}\ref{it:grid-normalization},
let $\omega(\dd q)=Z_\delta^{-1}e^{-V(q)}\dd q$
and $\pi_\delta=(Q^{-1})_\#\omega$. Then
\begin{equation}\label{eq:gridratio}
 R_\delta(x)=\frac{\dd\pi_\delta}{\dd\pi}(x)
 =\frac{Z}{Z_\delta}\exp\left((U-V)(Q(x))\right),\qquad
 b_\delta=\|R_\delta-1\|_\pi .
\end{equation}
\item If $\eta<\infty$, then
Assumption~\ref{ass:interpolant}\ref{it:grid-normalization} holds and
\begin{equation}\label{eq:gridnormalizer}
 e^{-\eta/2}\le Z_\delta/Z\le e^{\eta/2},\qquad
 e^{-\eta}\le R_\delta\le e^\eta,\qquad b_\delta\le e^\eta-1 .
\end{equation}
\end{claims}
\end{lemma}

\begin{proof}
For (i), each simplex meeting $\{V\le s\}$ has a vertex in
$\{U\le s\}$ since $V$ is a convex combination of the nodal
values of $U$. By local finiteness of the triangulation
\eqref{eq:triangulation}, every point of $\{U\le s\}$ has a
neighborhood meeting only finitely many simplices. Compactness of
$\{U\le s\}$ gives a finite subcover. Thus only finitely many
closed simplices meet $\{U\le s\}$, and their compact union
contains the relatively closed set $\{V\le s\}$.

For (ii), the change of variables in \eqref{eq:U} gives
$R_\delta=(\dd\omega/\dd\rho)\circ Q$, yielding \eqref{eq:gridratio}. For (iii), $|U-V|\le\eta/2$ gives
\[
 e^{-\eta/2}\le\frac{Z_\delta}{Z}
 =\int_{\mathcal Q}e^{U(q)-V(q)}\,\rho(\dd q)\le e^{\eta/2}.
\]
Since $0<Z<\infty$, this proves normalization. By
\eqref{eq:gridratio}, $e^{-\eta}\le R_\delta\le e^\eta$ and hence
$b_\delta\le\max\{1-e^{-\eta},e^\eta-1\}=e^\eta-1$.
\end{proof}

Under Assumptions~\ref{ass:basic}--\ref{ass:chart},
Lemma~\ref{le:proper} and \eqref{eq:U} give compactness of
$\{U\le s\}=Q(\{x\in\X:\mathcal H(x,0)\le s\})$ for every $s\in\R$.
Lemma~\ref{le:grid-law}\textup{(i)} then gives
Assumption~\ref{ass:interpolant}\ref{it:grid-compact}.

\paragraph{Weighted divergence on the grid}
For a smooth field $w$, the product rule along \eqref{eq:flight}
inside a simplex gives
\[
 \frac{\dd}{\dd s}\left(v(s)^\top w(q(s))\right)
 =v(s)^\top\operatorname{sym}Dw(q(s))v(s)
       -\nabla V(q(s))\cdot w(q(s)).
\]
At $s=0$, averaging over $v\sim\mathcal N(0,I_d)$ replaces
$v^\top\operatorname{sym}Dw(q)v$ by $\operatorname{div}w(q)$.
We require this conditional mean to represent a dense set
of centered functions.

\begin{assumption}[Weighted divergence on the grid]\label{ass:grid}
There exists $0\le C_0<\infty$ such that for every $a$ in a dense
subset of $L^2_0(\omega)$ there is
$w\in H^1_{\rm loc}(\mathcal Q;\R^d)$ satisfying
\begin{equation}\label{eq:grid-field}
 \begin{aligned}
 \operatorname{div}w-\nabla V\cdot w&=a\quad\text{a.e.},\\
 \|w\|_\omega&\le C_0r\|a\|_\omega,\qquad
 \left\|\operatorname{sym}Dw\right\|_\omega\le C_0\|a\|_\omega .
 \end{aligned}
\end{equation}
\end{assumption}

One way to verify Assumption~\ref{ass:grid} uses Neumann problems on
boxes. Let $R=\operatorname{diag}(r_1,\ldots,r_d)$ with $1\le r_i\le r$,
$L_V=\Delta-\nabla V\cdot\nabla$ and $\omega_K=\omega(\cdot\mid K)$.
It suffices that on an exhaustion of $\mathcal Q$ by compact interior
boxes $K$, every $u\in H^2(K)$ with zero normal derivative satisfy
\begin{equation}\label{eq:regular}
 \left\|\nabla^2 u\right\|_{\omega_K}+\left\|R^{-1}\nabla u\right\|_{\omega_K}
 \le C_0\|L_Vu\|_{\omega_K}.
\end{equation}
Lemma~\ref{le:box-field} constructs $w$ in \eqref{eq:grid-field}
as a weak limit of gradients of Neumann solutions on these boxes,
with the same constant $C_0$.
Appendix~\ref{app:checks} gives criteria for \eqref{eq:regular}.

\paragraph{Density and Wasserstein errors}
For $\mu=F\pi$ let $F_0=F/R_\delta$ and define
\[
 a_0=\|F_0-1\|_{\pi_\delta},\qquad
 M_\delta=\|R_\delta\|_\infty,\qquad H_\delta=\|F_0\|_\infty .
\]
For a bounded start $0\le F\le H_0$ we have
\begin{equation}\label{eq:warmL2}
 \|F-1\|_\pi^2=\int_\X F^2\,\dd\pi-1
 \le H_0\int_\X F\,\dd\pi-1=H_0-1.
\end{equation}

The next theorem separates the contraction toward $\pi_\delta$
from the interpolation bias $b_\delta$.

\begin{theorem}[Contraction and bias of UMLA]\label{th:mesh}
Suppose Assumption~\ref{ass:basic} holds with $\phi\in C^2(\X)$ in place of $C^4(\X)$,
and that Assumptions~\ref{ass:chart} and~\ref{ass:interpolant} hold.
Use Algorithm~\ref{alg:umla} with \eqref{eq:mixture}. For $\mu=F\pi$ write
$E_n=\mathcal E_\pi(\mu P_\delta^n)$ for $n\ge0$.
\begin{claims}
\item \emph{Invariant distribution.}
The iterations are almost surely well defined from $\mu$, and
$\pi_\delta P_\delta=\pi_\delta$.

\item \emph{Density error.}
Suppose also that Assumption~\ref{ass:grid} holds.
Let $D=\sqrt{1+2C_0^2}$ and
$\theta_{\rm U}=\frac78+\frac18\sqrt{1-[8(D+C_0)^2]^{-1}}$.
Then
\begin{align}
 E_n&\le \sqrt{M_\delta}\,\theta_{\rm U}^n a_0+b_\delta
       &&(M_\delta,a_0<\infty),\label{eq:bias-upper}\\
 E_n&\le\theta_{\rm U}^n\sqrt{H_\delta-1}+H_\delta b_\delta
       &&(H_\delta,b_\delta<\infty).\label{eq:bias-integrated}
\end{align}
In particular, for $\eta<\infty$ and $F\in L^2(\pi)$,
\begin{equation}\label{eq:bias}
 E_n\le e^{\eta/2}\theta_{\rm U}^n\sqrt{e^\eta\|F\|_\pi^2-1}+e^\eta-1 .
\end{equation}
\item \emph{Wasserstein error.}
If $H_f\succ0$ and $S_B<\infty$, then for every $n$ with $E_n<\infty$,
\begin{equation}\label{eq:gridW}
 \mathcal W_{2,B}(\mu P_\delta^n,\pi)\le 2S_B E_n .
\end{equation}
\end{claims}
\end{theorem}

\begin{proof}
For (i), first consider measurability of one iteration. For a face
$\nu^\top q=c$ of $S_k$, the hitting equation in \eqref{eq:flight}
is $As^2+Bs+C=0$, where
\[
 A=\nu^\top b_k/2,\qquad B=\nu^\top v_k,\qquad
 C=\nu^\top q_k-c,\qquad \Delta=B^2-4AC .
\]
Let $p(s)=s$ for $s>0$ and $p(s)=+\infty$ otherwise. The first
positive root for this face is
\[
 s_\nu=
 \begin{cases}
 \displaystyle\min_{\pm}p\left(\frac{-B\pm\sqrt{\Delta}}{2A}\right),
       & A\ne0,\ \Delta\ge0,\\
 p(-C/B), & A=0,\ B\ne0,\\
 +\infty, & \text{otherwise}.
 \end{cases}
\]
The case $A=B=C=0$ cannot occur on an active path, since a substep
starts in the interior or enters through a face transversely.
Thus $s_\nu$ and the minimum over the $d+1$ faces are Borel
functions. Ties, tangencies ($2As_\nu+B=0$ at a finite hit)
and coincidences with a clock or terminal time are Borel tests.
The locally finite triangulation \eqref{eq:triangulation} is countable
by compact exhaustion of $\mathcal Q$. On each simplex the force
is constant and the adjacent simplex is determined by the crossed face.

Let $\lambda$ be the joint law on $\Xi=\R^d\times(0,T]\times(\R^d)^{L-1}$ of
$\xi=(v_0,\tau,\xi_1,\ldots,\xi_{L-1})$. For $k\ge0$, let $A_k$ be the set of pairs
$(x,\xi)$ reaching substep $k+1$ and $B_{k+1}$ the subset on which
the algorithm returns normally at that substep. Thus $A_0$ excludes starts on faces.
The face tests and \eqref{eq:umla-time}--\eqref{eq:umla} show inductively
that $A_k$, $B_{k+1}$ and the states on their domains are Borel.
The number of substeps is $N(x,\xi)=\sum_{k=0}^\infty\ind_{A_k}(x,\xi)$.
On $B_k$ we have $N=N_\tau=k$ for $k\ge1$. Since $A_{k+1}\subseteq A_k$,
\[
 \{N=+\infty\}=\bigcap_{k=0}^\infty A_k,\qquad
 B_{\rm exc}=(\X\times\Xi)\setminus\bigcup_{k=1}^\infty B_k .
\]
There are at most $L-1$ clock times before $\tau$, so $\{N=+\infty\}$
is precisely the event of accumulating face crossings by $\tau$.
For Borel $D\subseteq\X$, the exceptional path convention gives
\[
 P_\delta(x,D)=\int_{\Xi}
 \left[\ind_{B_{\rm exc}}(x,\xi)\ind_D(x)
 +\sum_{k=1}^\infty\ind_{B_k}(x,\xi)\ind_D(Q^{-1}(q_k))\right]\lambda(\dd\xi),
\]
where each summand is extended by zero off $B_k$. This defines a
measurable kernel.

By Lemma~\ref{le:flow}, the phase process started from
$\widehat\omega=\omega\otimes\mathcal N(0,I_d)$ exists almost surely
and has law $\widehat\omega$ at every deterministic time. For
each fixed terminal time the probability of hitting a face at that
time or at any of the finitely many clocks is zero. Averaging over
the independent time \eqref{eq:mixture} and applying $Q^{-1}$ gives
$\pi_\delta P_\delta=\pi_\delta$. By \eqref{eq:gridratio},
$0<R_\delta<\infty$ pointwise. Hence $\mu\ll\pi_\delta$, and
invariance implies
\[
 \pi_\delta(A)=0\ \Longrightarrow\
 P_\delta(x,A)=0\ \text{for }\pi_\delta\text{-a.e. }x
 \ \Longrightarrow\ (\mu P_\delta)(A)=0 .
\]
Inductively $\mu P_\delta^n\ll\pi_\delta$ for every $n$. Each
new phase law after the full draw is therefore absolutely continuous
with respect to $\widehat\omega$, so the exceptional paths have
probability zero over all iterations.

For (ii), let $\widetilde P_\delta$ denote the kernel in the $q$
coordinates. If $a\in L^2(\pi_\delta)$ and $\pi_\delta a=0$, then
$\omega(a\circ Q^{-1})=0$. Under Assumption~\ref{ass:grid},
Lemma~\ref{le:neumann} gives
\begin{equation}\label{eq:grid-gap}
 \|P_\delta a\|_{\pi_\delta}
 =\left\|\widetilde P_\delta\left(a\circ Q^{-1}\right)\right\|_\omega
 \le\theta_{\rm U}\left\|a\circ Q^{-1}\right\|_\omega
 =\theta_{\rm U}\|a\|_{\pi_\delta}.
\end{equation}
Invariance gives $P_\delta^*1=1$, and $P_\delta1=1$ gives
$\langle P_\delta^*g,1\rangle_{\pi_\delta}=\langle g,1\rangle_{\pi_\delta}$.
For $g\in L^2_0(\pi_\delta)$, let
$\mathcal B_0=\{a\in L^2_0(\pi_\delta):\|a\|_{\pi_\delta}\le1\}$.
By the Cauchy--Schwarz inequality and \eqref{eq:grid-gap},
\begin{equation}\label{eq:grid-adjoint}
 \|P_\delta^*g\|_{\pi_\delta}
 =\sup_{a\in\mathcal B_0}|\langle P_\delta^*g,a\rangle_{\pi_\delta}|
 =\sup_{a\in\mathcal B_0}|\langle g,P_\delta a\rangle_{\pi_\delta}|
 \le\theta_{\rm U}\|g\|_{\pi_\delta}.
\end{equation}

Write $F_n=\dd(\mu P_\delta^n)/\dd\pi_\delta$ and
$a_n=\|F_n-1\|_{\pi_\delta}$. For $a_0<\infty$, testing against
bounded functions gives $F_{n+1}=P_\delta^*F_n$. Iterating
\eqref{eq:grid-adjoint} from $F_0-1$ yields
\begin{equation}\label{eq:grid-contraction}
 a_n=\left\|(P_\delta^*)^n(F_0-1)\right\|_{\pi_\delta}
 \le\theta_{\rm U}^n a_0,\qquad E_n=\|R_\delta F_n-1\|_\pi .
\end{equation}
When $M_\delta<\infty$ the triangle inequality and
\eqref{eq:gridratio} give
\[
 E_n\le\|R_\delta(F_n-1)\|_\pi+b_\delta,\qquad
 \|R_\delta(F_n-1)\|_\pi^2
 =\int_\X R_\delta(F_n-1)^2\,\dd\pi_\delta\le M_\delta a_n^2 .
\]
This proves \eqref{eq:bias-upper}. For $\eta<\infty$,
\eqref{eq:gridnormalizer} gives
\begin{equation}\label{eq:initial-grid-bound}
 a_0^2=\int_\X \frac{F^2}{R_\delta}\,\dd\pi-1
 \le e^\eta\|F\|_\pi^2-1,\qquad M_\delta\le e^\eta .
\end{equation}
Inserting these bounds in \eqref{eq:bias-upper} gives \eqref{eq:bias}.

Now assume $H_\delta,b_\delta<\infty$. The adjoint is positive and
preserves constants, so $0\le F_n\le H_\delta$. Thus $E_n<\infty$,
and \eqref{eq:warmL2} under $\pi_\delta$ gives $a_0^2\le H_\delta-1$.
The pointwise identity
\[
 R_\delta F_n-1
 =\sqrt{R_\delta}(F_n-1)
   +(R_\delta-1)\frac{\sqrt{R_\delta}F_n+1}{\sqrt{R_\delta}+1}
\]
gives $E_n\le a_n+H_\delta b_\delta$ by the triangle inequality
in $L^2(\pi)$, since $H_\delta\ge1$. Applying \eqref{eq:grid-contraction}
proves \eqref{eq:bias-integrated}.

For (iii), part (i) gives $\mu P_\delta^n\ll\pi_\delta\ll\pi$.
If $E_n<\infty$, then $\dd(\mu P_\delta^n)/\dd\pi=R_\delta F_n\in L^2(\pi)$.
Applying Lemma~\ref{le:transport} to the densities $R_\delta F_n$ and $1$
yields 
\[
\mathcal W_{2,B}\left(\mu P_\delta^n,\pi\right)\le
2S_B\|R_\delta F_n-1\|_\pi=2S_B E_n,
\]
proving \eqref{eq:gridW}.
\end{proof}

\section{Iteration complexity}\label{sec:accel}
Fix the dimension $d$ and consider families satisfying \eqref{eq:relative}
with $\kappa=M/m\ge16$. All uniform bounds below are over the admissible
values of $\kappa$ in the family under consideration.
For a sequence of position laws $(\mu_n)_{n\ge0}$
we measure iteration complexity by
\[
 n_B(\eps):=\inf\left\{n\in\{0,1,\ldots\}:
                 \mathcal W_{2,B}(\mu_n,\pi)\le\eps\right\},
 \qquad \inf\varnothing=\infty .
\]
One iteration is one MLA update \eqref{eq:mla} or one trajectory
of Algorithm~\ref{alg:umla} including all refreshments and face crossings.
For UMLA with $r\asymp\sqrt\kappa$ and $h=2$, the trajectory duration
satisfies $\tau\le T<3r+2=\mathcal O(\sqrt\kappa)$.

\subsection{General iteration bounds}\label{sec:iteration-bounds}
Corollary~\ref{cor:complexity} converts the contraction estimates in
Theorems~\ref{th:exact} and~\ref{th:mesh} into bounds on the diffusion
time and the number of iterations of the exact position chain and UMLA.
For UMLA, the following assumption controls the contraction factor,
the interpolation bias and the dependence on the initial law in
Theorem~\ref{th:mesh}\textup{(ii)}.

\begin{assumption}[Uniform bounds for UMLA]\label{ass:meshscale}
Let $r\ge4$ with $r\asymp\sqrt\kappa$. There exist constants $C,\delta_0>0$,
independent of $\kappa$ and $\delta$, such that for every
admissible $\kappa\ge16$ and $0<\delta\le\delta_0$,
\begin{equation}\label{eq:meshscale}
 C_0\le C,\qquad b_\delta\le C\delta^2,\qquad
 \min\{M_\delta+a_0,H_\delta\}\le C ,
\end{equation}
where $C_0$ is the constant in Assumption~\ref{ass:grid}.
\end{assumption}

\begin{remark}[Verifying Assumption~\ref{ass:meshscale}]
The bound on $C_0$ keeps the contraction factor $\theta_{\rm U}$
in Theorem~\ref{th:mesh}\textup{(ii)} uniformly below one.
For the other two bounds in \eqref{eq:meshscale}, it suffices that
$\eta\le A\delta^2$ and $\|F\|_\pi\le A$ with $A$ independent of
$\kappa,\delta$. Indeed, \eqref{eq:gridnormalizer} and
\eqref{eq:initial-grid-bound} give
\[
 b_\delta\le A e^{A\delta_0^2}\delta^2,\qquad
 M_\delta+a_0\le e^{A\delta_0^2}+\sqrt{e^{A\delta_0^2}A^2-1}.
\]
Proposition~\ref{pr:design} constructs a grid with
$\eta\le2d^2\delta^2$ and a uniform bound on $C_0$ when $\Lambda$ is
uniformly bounded and the curvature constant $c$ in that proposition
is bounded away from zero.
\end{remark}

The following bounds separate the effect of the distance factor $S_B$
from the choice of mesh width and iteration count.

\begin{corollary}[Iteration bounds at prescribed accuracy]\label{cor:complexity}
Fix $B\in\{G,I_d\}$ and $\eps>0$. Suppose $H_f\succ0$ and
$S_B\le C\sqrt\kappa$ for $\kappa\ge16$.

\begin{claims}
\item \emph{Exact dynamics.} Under the hypotheses of Theorem~\ref{th:exact},
let $m\asymp\kappa^{-1}$ and let $\Lambda_0$ and $\|F\|_\pi$ be
bounded independently of $\kappa$. Then
\begin{equation}\label{eq:exactscale}
 \mathcal W_{2,B}(\nu_t,\pi)\le C\sqrt\kappa e^{-ct/\sqrt\kappa},
 \qquad
 \mathcal W_{2,B}\left(\mu P^n,\pi\right)\le C\sqrt\kappa e^{-cn}.
\end{equation}
The diffusion attains error at most $\eps$ in
$\mathcal O_\eps(\sqrt\kappa\log\kappa)$ physical time, and the
exact position chain in $\mathcal O_\eps(\log\kappa)$ iterations.

\item \emph{UMLA error.}
Under the hypotheses of Theorem~\ref{th:mesh}\textup{(ii)--(iii)}
and Assumption~\ref{ass:meshscale}, use the time scale $r$ from that
assumption and take $h=2$.
Then for $\kappa\ge16$, $0<\delta\le\delta_0$ and every $n\ge0$,
\begin{equation}\label{eq:balance}
 \mathcal W_{2,B}(\mu P_\delta^n,\pi)
 \le C S_B\left(e^{-cn}+\delta^2\right).
\end{equation}
Here $c,C>0$ are independent of $\kappa,\delta,n$.

\item \emph{UMLA iteration complexity.}
Under the hypotheses of (ii), error at most $\eps$ follows from
\begin{equation}\label{eq:tolerance}
 \delta\le\min\!\left\{\delta_0,\sqrt{\frac{\eps}{2CS_B}}\right\},
 \qquad
 n\ge c^{-1}\max\!\left\{0,\log\frac{2CS_B}{\eps}\right\}.
\end{equation}
In particular, for $S_B=\mathcal O(\sqrt\kappa)$ it suffices to take
\begin{equation}\label{eq:choose}
 n=\lceil C_\eps\log\kappa\rceil,\qquad
 \delta=c_\eps\kappa^{-1/4}
\end{equation}
with $c_\eps$ small and $C_\eps$ large. If $S_B=\mathcal O(1)$,
both $n$ and $\delta$ can be chosen independently of $\kappa$.
\end{claims}
\end{corollary}

\begin{proof}
For (i), choose $\Lambda_0$ in \eqref{eq:directD} to bound $\Lambda$
uniformly over all members of the family with $\kappa\ge16$. This fixes
$D$, $C_D$ and $c_D$ in \eqref{eq:cont} and the contraction factor
$\theta(D)=\sqrt{1-[8(D+1)^2]^{-1}}<1$ in \eqref{eq:exact}.
Since $m\asymp\kappa^{-1}$, choose $a>0$ with $r=1/\sqrt m\le a\sqrt\kappa$.
Then for $c=\min\{c_D/a,-\log\theta(D)\}>0$,
\[
 e^{-c_Dt/r}\le e^{-ct/\sqrt\kappa},\qquad
 \theta(D)^n\le e^{-cn},\qquad
 2S_B C_D\|F-1\|_\pi\le C\sqrt\kappa .
\]
Substituting \eqref{eq:cont} and \eqref{eq:exact} into \eqref{eq:exactW}
gives \eqref{eq:exactscale} and hence the stated orders.

For (ii), substituting the bound on $C_0$ from
Assumption~\ref{ass:meshscale} into the formula for $\theta_{\rm U}$
in Theorem~\ref{th:mesh}\textup{(ii)} gives
$\theta_{\rm U}\le\theta_*<1$ independently of $\kappa,\delta$.
Thus $\theta_{\rm U}^n\le e^{-cn}$ with $c=-\log\theta_*>0$.
By \eqref{eq:bias-upper} and \eqref{eq:bias-integrated}, for $C\ge1$,
\[
 E_n\le
 \begin{cases}
 C^{3/2}e^{-cn}+b_\delta &\text{if } M_\delta+a_0\le C,\\
 \sqrt{C-1}e^{-cn}+C b_\delta &\text{if } H_\delta\le C .
 \end{cases}
\]
In either case \eqref{eq:meshscale} and \eqref{eq:gridW} prove
\eqref{eq:balance}.

For (iii), \eqref{eq:tolerance} makes each term on the right of
\eqref{eq:balance} at most $\eps/2$. If $S_B\le C_1\sqrt\kappa$,
then
\[
 \log_+(2CS_B/\eps)\le\frac12\log\kappa+\log_+(2CC_1/\eps).
\]
Since $\kappa\ge16$, \eqref{eq:choose} satisfies \eqref{eq:tolerance} with
\[
 c_\eps=\min\!\left\{\delta_0,\sqrt{\frac{\eps}{2CC_1}}\right\},
 \qquad C_\eps=\frac1c\left(\frac12+
                 \frac{\log_+(2CC_1/\eps)}{\log16}\right).
\]
For uniformly bounded $S_B$, replace $S_B$ in \eqref{eq:tolerance}
by its uniform upper bound.
\end{proof}

For the separable chart \eqref{eq:chart-sep}, bounds on the second
derivatives of the rescaled potential guide the choice of a grid
for Corollary~\ref{cor:complexity}\textup{(ii)--(iii)}.
With $R$ as in \eqref{eq:regular}, let $y=R^{-1}q$,
$\bar U(y)=U(Ry)$ and $R^{-1}\mathcal Q=\prod_{j=1}^d J_j$. Define
\[
 \mathcal M(q)=(G(x))^{-1/2}H_f(x)(G(x))^{-1/2},\qquad x=Q^{-1}(q).
\]
Suppose $\mathcal M\succeq cR^{-2}$ with $c>0$, $\Lambda<\infty$
and $U$ has compact sublevels. For each $1\le j\le d$ and compact
interval $I\subset J_j$, assume
\begin{equation}\label{eq:strip}
 A_j(I)=\sup_{y\in R^{-1}\mathcal Q,\ y_j\in I,1\le i\le d}
 \left|\partial^2_{y_i y_j}\bar U(y)\right|<\infty .
\end{equation}
Under these conditions Proposition~\ref{pr:design} constructs a grid
with $\eta=\mathcal O(\delta^2)$ and $C_0=\mathcal O(1)$ for fixed
$d$ and bounded $c^{-1},\Lambda$.

\subsection{Comparison of MLA and UMLA}\label{sec:comparison}
We compare the number of iterations that MLA and UMLA need to reach
the same Wasserstein accuracy from the same initial law.
Corollary~\ref{cor:complexity} gives upper bounds for UMLA.
To obtain lower bounds for MLA, we track the motion of a slow coordinate.

\subsubsection{Coupled targets under diagonal scaling}\label{sec:diagonal-scaling}
We first consider coupled targets that become uniformly strongly
log-concave after diagonal scaling. We measure accuracy in both
$\WE$ and $\WG$ and also compare the corresponding diffusion times.

\begin{assumption}[Uniform bounds under diagonal scaling]\label{ass:scaling}
Let $\X=\R^d$. Fix constants $0<a_-\le a_+$, $0<g_-\le g_+$ and
$L_0\ge0$ independent of $\kappa$.
\begin{claims}
\item \emph{Scaling.}
Let $R=\operatorname{diag}(r_1,\ldots,r_d)$ with
\[
 \min_{1\le i\le d}r_i=1,\qquad
 \max_{1\le i\le d}r_i=\sqrt{\frac{a_-g_-}{a_+g_+}\,\kappa}\ge4 .
\]
Translate the minimizer of $f$ to zero. For $z=R^{-1}x$ let
$\mathcal F(z)=f(Rz)$ and $\mathcal G(z)=G(Rz)$, so
$\nabla\mathcal F(0)=0$.
\item \emph{Curvature and metric bounds.}
For every $z\in\R^d$,
\begin{equation}\label{eq:scaled}
 a_- I_d\preceq \nabla^2\mathcal F(z)\preceq a_+ I_d,\qquad
 g_- I_d\preceq \mathcal G(z)\preceq g_+ I_d .
\end{equation}
\item \emph{Metric derivatives.}
For every $z\in\R^d$,
\begin{equation}\label{eq:metricder}
 \|\partial_{z_i}\mathcal G(z)\|_{\rm F}\le L_0
          \qquad(1\le i\le d).
\end{equation}
\end{claims}
\end{assumption}

For example, let $A_0\succ0$ be a fixed matrix with a nonzero
off-diagonal entry and take
\[
 f(x)=\frac12\left(R^{-1}x\right)^\top A_0\left(R^{-1}x\right)+\chi\left(R^{-1}x\right),
\]
where $\chi\in C_c^2(\R^d)$ is fixed, $\nabla\chi(0)=0$, and
$L_\chi=\sup_{z\in\R^d}\|\nabla^2\chi(z)\|_{\rm op}<\lambda_{\min}(A_0)$.
Then $\nabla^2\mathcal F=A_0+\nabla^2\chi$, so the curvature bounds
in \eqref{eq:scaled} hold with
$a_-=\lambda_{\min}(A_0)-L_\chi>0$ and
$a_+=\lambda_{\max}(A_0)+L_\chi$. The lower bound and
$\nabla\mathcal F(0)=0$ give the minimizer at zero and
$\mathcal F(z)\ge\mathcal F(0)+a_-|z|^2/2$, ensuring $Z<\infty$.
This family includes correlated Gaussian targets when $\chi=0$ and
nonquadratic coupled targets when $\chi\ne0$.

For the mirror, let $G_0\succ0$ be fixed and take
$\phi(x)=x^\top G_0x/2+\psi(R^{-1}x)$ with a fixed $\psi\in C_c^4(\R^d)$
satisfying $L_\psi=\sup_{z\in\R^d}\|\nabla^2\psi(z)\|_{\rm op}<\lambda_{\min}(G_0)$.
Since $\mathcal G(z)=G_0+R^{-1}\nabla^2\psi(z)R^{-1}$ and
$\|R^{-1}\|_{\rm op}=1$, the bounds in \eqref{eq:scaled}--\eqref{eq:metricder}
hold with
\[
 g_-=\lambda_{\min}(G_0)-L_\psi,\qquad g_+=\lambda_{\max}(G_0)+L_\psi,
 \qquad L_0=\max_{1\le i\le d}\sup_{z\in\R^d}\left\|\partial_{z_i}\nabla^2\psi(z)\right\|_{\rm F} .
\]
All these bounds are independent of $\kappa$.

To see how the scales determine \eqref{eq:relative}, choose $i,k$ with
$r_i=1$ and $r_k=\max_{1\le j\le d}r_j$. Since
$r_k^{-2}I_d\preceq R^{-2}\preceq I_d$, \eqref{eq:scaled} gives
\begin{equation}\label{eq:densecurv}
 \frac{a_-}{g_+r_k^2}G\preceq a_-R^{-2}\preceq
 H_f(x)=R^{-1}\nabla^2\mathcal F(R^{-1}x)R^{-1}
 \preceq a_+R^{-2}\preceq\frac{a_+}{g_-}G .
\end{equation}
Thus the bounds we use throughout this subsection are
\[
 m=\frac{a_-}{g_+r_k^2}=\frac{a_+}{g_-\kappa},\qquad
 M=\frac{a_+}{g_-},\qquad \frac{M}{m}=\kappa .
\]
By \eqref{eq:densecurv} and \eqref{eq:scaled},
$(H_f)_{ii}/G_{ii}\ge a_-/g_+$ and
$(H_f)_{kk}/G_{kk}\le a_+/(g_-r_k^2)$. Their ratio bounds the sharp
relative condition number from below, so it lies in
\[
 \left[\frac{a_-g_-}{a_+g_+}r_k^2,\ \kappa\right]
 =\left[\left(\frac{a_-g_-}{a_+g_+}\right)^2\kappa,\ \kappa\right].
\]
For metric variation, the chain rule gives
$D_vG(x)=\sum_{i=1}^d(R^{-1}v)_i\partial_{z_i}\mathcal G(z)$.
Using \eqref{eq:metricder}, $G\succeq g_-I_d$, $H_f\succeq a_-R^{-2}$
and the Cauchy--Schwarz inequality yields
\[
 \|\mathcal T_x(v)\|_{\rm F}
 \le\frac{L_0}{g_-}\sum_{i=1}^d\left|\left(R^{-1}v\right)_i\right|
 \le\frac{\sqrt d\,L_0}{g_-\sqrt{a_-}}\sqrt{v^\top H_f(x)v}.
\]
Consequently, \eqref{eq:variation} gives
$\Lambda\le\sqrt d\,L_0/(g_-\sqrt{a_-})$ independently of $\kappa$.

In Theorem~\ref{th:dense}, the diffusion comparison and the
$\Omega(\kappa)$ lower bound for MLA in part~\textup{(iv)} allow
$G$ to vary with position. For constant $G$, part~\textup{(ii)}
gives an $\mathcal O(\log\kappa)$ iteration bound for UMLA.

\begin{theorem}[Comparison under diagonal scaling]\label{th:dense}
Suppose Assumptions~\ref{ass:basic} and~\ref{ass:scaling} hold with $d$ fixed.
Choose $e=e_k$ with $r_k=\max_{1\le j\le d}r_j$.
For all methods initialize $z=R^{-1}x$ uniformly on the unit ball
centered at $-D_0e$,
where
\[
 D_0=\left(2+g_+\left(1+\sqrt{d/a_-}\right)\right)/g_- .
\]
Fix $\eps>0$. In \textup{(i)} and \textup{(ii)} we require the
position law $\nu$ to satisfy $\max\{\WE(\nu,\pi),\WG(\nu,\pi)\}\le\eps$.
Let $\mu_t^{\rm od}$ denote the position law of
\eqref{eq:od} at time $t$ and $\mu_n$ the law after $n$ updates
of \eqref{eq:mla}.
\begin{claims}
\item\label{it:dense-exact} \emph{Underdamped diffusion and exact flights.}
Use $m=a_+/(g_-\kappa)$ in
Theorem~\ref{th:exact} with conditional Gaussian momentum.
The diffusion reaches this accuracy in $\mathcal O(\sqrt\kappa\log\kappa)$
physical time. For the exact position chain, $\mathcal O(\log\kappa)$
iterations suffice, with total flight time at most
$\mathcal O(\sqrt\kappa\log\kappa)$ almost surely.

\item\label{it:dense-umla} \emph{UMLA.}
For constant $G$, choose an orthogonal matrix $O$ such that
$O^\top G^{-1/2}R^{-2}G^{-1/2}O=\operatorname{diag}(\lambda_1,\ldots,\lambda_d)$,
where $r_i^{-2}<r_j^{-2}$ implies $\lambda_i\le\lambda_j$.
Set $q=O^\top G^{1/2}x$ and use a uniform mesh
of width $\delta$ in $R^{-1}q$. Take $r=r_k$ and $h=2$
in \eqref{eq:mixture}.
With \eqref{eq:choose}, UMLA reaches this accuracy in
$\mathcal O(\log\kappa)$ iterations.

\item\label{it:dense-od} \emph{Overdamped mirror diffusion.}
There exist $c_1,c_2>0$ independent of $\kappa$ such that
\begin{equation}\label{eq:dense-lower}
 \min\left\{\WE\left(\mu_t^{\rm od},\pi\right),\WG\left(\mu_t^{\rm od},\pi\right)\right\}
 \ge c_2\sqrt\kappa,\qquad 0\le t\le c_1\kappa .
\end{equation}

\item\label{it:dense-mla} \emph{Mirror Langevin algorithm.}
Let $0<\alpha_j\le\bar\alpha<2g_-/a_+$ with $\bar\alpha$
independent of $\kappa$. There exist $c_1,c_2>0$ independent of
$\kappa$ such that
\begin{equation}\label{eq:dense-mla-lower}
 \min\{\WE(\mu_n,\pi),\WG(\mu_n,\pi)\}
 \ge c_2\sqrt\kappa
 \qquad\text{if}\quad \sum_{j=1}^n\alpha_j\le c_1\kappa .
\end{equation}
\end{claims}
Thus at fixed accuracy in either distance, MLA requires
$\Omega(\kappa)$ iterations and the overdamped diffusion requires
$\Omega(\kappa)$ units of time. The constants may depend on $d$,
the bounds in Assumption~\ref{ass:scaling}, $\eps$ and the step cap in (iv).
\end{theorem}

The proof is given in Appendix~\ref{proof:dense}.

\subsubsection{Interacting models with explicit mirror maps}\label{sec:interacting-models}
We next construct five families in which the mirror is separable
and the target couples the slow and fast coordinates.

\begin{example}[Five interacting models with explicit mirror maps]\label{ex:models}
Fix $d\ge2$ and $\kappa\ge208/3$. Let each coordinate be fast or slow,
with at least one of each. The corresponding scales are
\begin{equation}\label{eq:model-scales}
 r_i=1\quad\text{(fast)},\qquad
 r_i=\sqrt{3\kappa/13}\ge4\quad\text{(slow)} .
\end{equation}
The interaction weights $\eta_{ij}\ge0$ satisfy
$\sum_{1\le i<j\le d}\eta_{ij}=1/5$, and the graph of positive
weights is connected.

Let $B=2\max_{1\le i\le d}r_i^2=6\kappa/13$ and $H=16B=96\kappa/13$.
In the scalar formulas let $r=r_i$, $\ell=r^{-2}$,
$a=1+B\ell$, $w=x(1-x)$, $t=x/r^2$ and
$j(x)=x\log x+(1-x)\log(1-x)$. For the Beta family define
\begin{equation}\label{eq:beta}
 z=\log(x/(1-x)),\quad
 D(z)=1-2w,\quad x=(1+e^{-z})^{-1},\qquad
 A(z)=\int_0^z\sqrt{D(s)}\,\dd s.
\end{equation}
Each family uses one row of Table~\ref{tab:models} on $\X=J^d$,
with $\phi(x)=\sum_{i=1}^d\phi_i(x_i)$ and
$h_i=g_i''=r_i^{-2}\phi_i''$. Potentials are specified up to constants.
The weights couple the coordinates through the potential
\begin{equation}\label{eq:coupled}
 \mathcal I(x)=\sum_{1\le i<j\le d}\eta_{ij} b_i(x_i)b_j(x_j),\qquad
 f(x)=\sum_{i=1}^d g_i(x_i)-\log(1+\mathcal I(x)).
\end{equation}
For Gaussian, Beta and binary entropy take
$b_i(x)=\tanh(\sqrt{h_i(x_*)}(x-x_*))$ with $x_*=0,1/2,1/2$,
respectively. Take $b_i(x)=x/(1+x)$ for Gamma and
$b_i(x)=t/(1+t)$ for orthant entropy. Let $\pi_0$ be the product
of the normalized laws proportional to $e^{-g_i(x_i)}\dd x_i$.
\end{example}

\begin{table}[ht]
\centering\small
\caption{Ingredients of the interacting models in \eqref{eq:coupled}.}
\label{tab:models}
\begin{tabular}{@{}lllll@{}}\toprule
Family & $J$ & $\phi_i(x)$ & $g_i(x)$ & $Q(x)$\\ \midrule
Gaussian & $\R$ & $x^2/2$ & $\ell x^2/2$ & $x$\\
Gamma & $(0,\infty)$ & $-B\log x$ & $x-(a-1)\log x$ & $\sqrt B\log(x/a)$\\
Beta & $(0,1)$ & $-B\log w$ & $-(a-1)\log w$ & $\sqrt B A(z)$\\
Orthant entropy & $(0,\infty)$ & $x(\log x-1)$ & $t(\log(t/32)-1)$ & $2\sqrt x-2r\sqrt{32}$\\
Binary entropy & $(0,1)$ & $Hj(x)$ & $H\ell j(x)$ & $\sqrt H\arcsin(2x-1)$\\
\bottomrule\end{tabular}
\end{table}

The following estimates relate the coordinate scales in
Example~\ref{ex:models} to the constants in Corollary~\ref{cor:complexity}.
They also identify the two models for which the Euclidean error
bound is uniform in $\kappa$.

\begin{lemma}[Density, curvature and metric bounds for the interacting models]\label{le:models}
For the five families in Example~\ref{ex:models}, let
$D(x)=\operatorname{diag}(h_1(x_1),\ldots,h_d(x_d))$.
\begin{claims}
\item \emph{Density and interaction.}
\begin{equation}\label{eq:interaction-density}
 \frac23\le\frac{\dd\pi}{\dd\pi_0}
 =\frac{1+\mathcal I}{1+\pi_0\mathcal I}\le\frac32 .
\end{equation}
For every edge $i<j$ with $\eta_{ij}>0$, the mixed derivative
$\partial_{ij}f$ is nonzero at the common center for Gaussian,
Beta and binary entropy. For Gamma and orthant entropy it has
a nonzero limit as all coordinates decrease to zero.

\item \emph{Relative curvature.} All five models satisfy
\eqref{eq:relative} with $m=13/(8\kappa)$ and $M=13/8$. For every $x\in\X$,
\begin{equation}\label{eq:mat}
 \frac{13}{8\kappa}G\preceq\frac38 D\preceq H_f
 \preceq\frac{13}8 D\preceq\frac{13}8 G .
\end{equation}
The sharp relative condition number belongs to
$[(3/13)^2\kappa,\kappa]$.

\item \emph{Wasserstein bounds.}
For all five models, $S_G\le\sqrt{8\kappa/13}$.
For Gaussian, Beta and binary entropy, $S_{I_d}\le S_G$.
On the cube we have the sharper estimates
\begin{equation}\label{eq:cubeS}
 S_{I_d}\le1/\sqrt6\quad\text{for Beta},\qquad
 S_{I_d}\le1/\sqrt{48}\quad\text{for binary entropy}.
\end{equation}
\item \emph{Charts and metric variation.}
The maps in Table~\ref{tab:models} satisfy Assumption~\ref{ass:chart}.
The Gaussian, Gamma and Beta mirrors satisfy
Assumptions~\ref{ass:legendre} and~\ref{ass:metric}.
We may take $K=\Lambda=0$ for Gaussian. For Gamma and Beta,
$K=2/\sqrt B$ suffices and $\Lambda\le4/\sqrt3$.
For both entropy mirrors, Assumption~\ref{ass:metric} fails and
$\Lambda=\kappa_Z=\infty$.
\end{claims}
\end{lemma}
\begin{proof}
For (i), the one-dimensional factors in Table~\ref{tab:models}
are integrable. The Gaussian and Gamma factors have Gaussian and
exponential tails, respectively, and the Gamma factor is proportional
to $x^{a-1}$ up to a bounded positive factor near zero, with $a>0$.
The two factors on $(0,1)$ are bounded. For orthant entropy,
$t(\log(t/32)-1)\to0$ as $t\downarrow0$ and
$t(\log(t/32)-1)\ge t$ for $t\ge32e^2$, with $\dd x=r^2\dd t$.
Thus $\pi_0$ is well defined. Since $|b_i|\le1$, \eqref{eq:coupled} gives
$|\mathcal I|\le\sum_{1\le i<j\le d}\eta_{ij}=1/5$.
Normalizing $e^{-f}$ in \eqref{eq:coupled} gives
\eqref{eq:interaction-density}, since both $1+\mathcal I$ and
$1+\pi_0\mathcal I$ lie in $[4/5,6/5]$. In particular the
normalizing constant is positive and finite. All five choices have
smooth $f,\phi$ and $\phi_i''>0$ on $J$, verifying
Assumption~\ref{ass:basic}. Differentiating \eqref{eq:coupled} for $i<j$ gives
\begin{equation}\label{eq:mix-partial}
 \partial_{ij}f
 =-\frac{\eta_{ij}b_i'b_j'}{1+\mathcal I}
   +\frac{\partial_i\mathcal I\,\partial_j\mathcal I}{(1+\mathcal I)^2}.
\end{equation}
Let $x^\circ=(x_*,\ldots,x_*)$ for Gaussian, Beta and binary
entropy, and $x^\circ=0$ for the two half-line models. In the latter
case take limits from within $\X$. By Example~\ref{ex:models},
\[
 \lim_{s\to x_i^\circ}b_i(s)=0,\qquad
 c_i:=\lim_{s\to x_i^\circ}b_i'(s)=
 \begin{cases}
 \sqrt{h_i(x_*)}, & \text{Gaussian, Beta and binary entropy},\\
 1, & \text{Gamma},\\
 r_i^{-2}, & \text{orthant entropy}.
 \end{cases}
\]
Indeed, the two half-line derivatives are $(1+s)^{-2}$ and
$r_i^{-2}(1+s/r_i^2)^{-2}$, respectively.
With $\eta_{ji}=\eta_{ij}$ for $i<j$, \eqref{eq:coupled} gives
\[
 \mathcal I(x)\longrightarrow0,\qquad
 \partial_i\mathcal I(x)=b_i'(x_i)
 \sum_{1\le k\le d,k\ne i}\eta_{ik}b_k(x_k)
 \longrightarrow0\qquad(x\to x^\circ).
\]
Thus \eqref{eq:mix-partial} yields
$\lim_{x\to x^\circ}\partial_{ij}f(x)=-\eta_{ij}c_i c_j<0$
for every edge with $\eta_{ij}>0$. At an interior center this
limit equals $\partial_{ij}f(x^\circ)$.

For (ii), applying the Hessian estimate in
Lemma~\ref{le:model-derivatives}\textup{(ii)} gives
\[
 \left\|D^{-1/2}(H_f-D)D^{-1/2}\right\|_{\rm op}\le\frac58
 \quad\Longrightarrow\quad
 \frac38 I_d\preceq D^{-1/2}H_fD^{-1/2}\preceq\frac{13}8 I_d .
\]
Since $D_{ii}=G_{ii}/r_i^2$, \eqref{eq:model-scales} gives
$(13/(3\kappa))G\preceq D\preceq G$. This proves \eqref{eq:mat}
and gives $M/m=(13/8)/(13/(8\kappa))=\kappa$.
For a fast coordinate $i$ and a slow coordinate $j$,
\[
 \frac{e_i^\top H_f e_i}{e_i^\top G e_i}\ge\frac38,\qquad
 \frac{e_j^\top H_f e_j}{e_j^\top G e_j}\le\frac{13}{8r_j^2}.
\]
Their ratio gives the lower bound $3r_j^2/13=(3/13)^2\kappa$ on the
sharp relative condition number. The outer bounds in \eqref{eq:mat}
give the upper bound $\kappa$.

For (iii), \eqref{eq:mat} and \eqref{eq:S} give $S_G^2\le8\kappa/13$.
Table~\ref{tab:models} gives $G\succeq I_d$ for Gaussian, Beta
and binary entropy, and hence $S_{I_d}\le S_G$.
Since $B/r_i^2\ge2$ and $H/r_i^2\ge32$, Table~\ref{tab:models} gives
\begin{align*}
 \text{Beta:}\qquad h_i(x)&=\frac{B}{r_i^2}
 \left(\frac1{x^2}+\frac1{(1-x)^2}\right)\ge16,\\
 \text{Binary entropy:}\qquad h_i(x)&=\frac{H}{r_i^2 x(1-x)}
 \ge128 .
\end{align*}
Both expressions attain their minimum over $0<x<1$ at $x=1/2$.
Thus \eqref{eq:mat} gives $H_f\succeq6I_d$ for Beta and
$H_f\succeq48I_d$ for binary entropy, proving \eqref{eq:cubeS}.

For (iv), differentiation of the last column of Table~\ref{tab:models}
gives $Q_i'=\sqrt{\phi_i''}>0$. In particular, for Beta,
\[
 Q_i'(x)=\frac{\sqrt B\,\sqrt{1-2x(1-x)}}{x(1-x)}
 =\sqrt{B\left(\frac1{x^2}+\frac1{(1-x)^2}\right)} .
\]
Hence $Q$ has rectangular image and $(DQ)^\top DQ=G$.
The Gaussian mirror is quadratic on $\R^d$. The Gamma and Beta
mirrors are $B$ times logarithmic barriers with divergent gradients
at the finite boundary. Unscaled logarithmic barriers satisfy
\eqref{eq:metricK} with $K=2$, as verified in Appendix~\ref{app:geometry}.
Scaling the mirror by $B$ preserves $\mathcal T_x(v)$ and scales
$|v|_x$ by $\sqrt B$. Thus, using also \eqref{eq:mat},
\[
 \|\mathcal T_x(v)\|_{\rm F}\le \left(2/\sqrt B\right)|v|_x,\qquad
 \Lambda\le\frac{2}{\sqrt{Bm}}
 =\frac{2}{\sqrt{(6\kappa/13)(13/(8\kappa))}}=\frac4{\sqrt3}.
\]
For the two entropy mirrors,
\[
 \frac{\|\mathcal T_x(e_i)\|_{\rm F}}{|e_i|_x}
 =\frac{|\phi_i^{(3)}|}{(\phi_i'')^{3/2}}
 =\begin{cases}
 x_i^{-1/2} & \text{for orthant entropy},\\[2pt]
 |1-2x_i|/\sqrt{H x_i(1-x_i)} & \text{for binary entropy} .
 \end{cases}
\]
Both ratios diverge as $x_i\downarrow0$. Thus \eqref{eq:metricK}
fails, \eqref{eq:Zmetric} forces $\kappa_Z=\infty$, and
$H_f\preceq(13/8)G$ in \eqref{eq:mat} forces $\Lambda=\infty$.
\end{proof}

\paragraph{Initialization and grid choice}
All methods start from the same position law $\mu$. For UMLA we
also specify the time scale and refreshment interval by
\begin{equation}\label{eq:start}
 u_i=Q_i(x_i)/r_i\ \text{drawn independently from}\
 \operatorname{Unif}[-1.6,-1],\qquad r_{\rm clock}=\sqrt{3\kappa/13},\quad h=2 .
\end{equation}
Here $r_{\rm clock}=\max_{1\le i\le d}r_i$ is the $r$ in \eqref{eq:ou}
and \eqref{eq:mixture}.

For $0<\delta\le1$, let the grid in $u_i$ have knots
$z_{i,j}=\Psi_i(j\delta)$, $j\in\mathbb Z$. The corresponding
knots in $q_i$ are $r_i z_{i,j}$. For each coordinate, let
$R=\sqrt B/r_i$ for Gamma, $R=\sqrt H/r_i$ for binary entropy
and $D_*=2\sqrt{32}$ for orthant entropy. The increasing maps
$\Psi_i$ from $\R$ onto $Q_i(J)/r_i$ are given by
\begin{equation}\label{eq:grid}
\begin{array}{lcc}
 \toprule
 \text{Model}&s\le0&s\ge0\\ \midrule
 \text{Gaussian and Beta}&s&s\\
 \text{Gamma}&s&2R\log(1+s/(2R))\\
 \text{Orthant entropy}&D_*(e^{s/D_*}-1)&
       2D_*(\sqrt{1+s/D_*}-1)\\
 \text{Binary entropy}&\multicolumn{2}{c}{R\arctan(\sinh(s/R))}\\
 \bottomrule
\end{array}
\end{equation}

The grid is uniform in $u_i$ for Gaussian and Beta. It refines
the right tail for Gamma and both ends of the chart for the two
entropy models. The estimates in Appendix~\ref{app:models} allow us
to verify Assumption~\ref{ass:meshscale} for all five families,
including the two cases with $\Lambda=\infty$.

\begin{theorem}[UMLA iteration complexity for the joint position law]\label{th:full}
For the models in \eqref{eq:coupled}, use \eqref{eq:start},
the grid \eqref{eq:grid} and the UMLA kernel $P_\delta$ with
observation law \eqref{eq:mixture}. Fix $d$ and $\eps>0$.
\begin{claims}
\item \emph{Fixed intrinsic accuracy.}
The mesh and iteration count in \eqref{eq:choose} give
$\WG(\mu P_\delta^n,\pi)\le\eps$ in
$\mathcal O(\log\kappa)$ iterations for all five models.
The same choice gives $\WE(\mu P_\delta^n,\pi)\le\eps$
simultaneously for Gaussian, Beta and binary entropy.
\item \emph{Fixed Euclidean accuracy on the cube.}
For Beta and binary entropy, $\WE(\mu P_\delta^n,\pi)\le\eps$
in $\mathcal O(1)$ iterations. One may take a sufficiently small
constant $\delta$ or use the mesh in \eqref{eq:choose}.
\item \emph{Scaled intrinsic accuracy.}
For all five models, $\WG(\mu P_\delta^n,\pi)\le\lambda\sqrt\kappa$
in $\mathcal O(1)$ iterations with constant mesh parameter for
each fixed $\lambda>0$.
\end{claims}
The constants may depend on $d$ and the prescribed tolerance
parameter, independently of $\kappa$.
\end{theorem}
\begin{proof}
Since $\dd u_i=\sqrt{G_{ii}}\,\dd x_i/r_i$, the density of $u_i$
under $\pi_0$ is proportional to
$r_i e^{-g_i(x_i)}/\sqrt{G_{ii}(x_i)}$. After normalization this is
$p_i$ in Lemma~\ref{le:shape}, which satisfies
$p_i\ge c>0$ on $[-1.6,-1]$ uniformly in $\kappa$. On the support of \eqref{eq:start}, the product
structure of $\pi_0$ and \eqref{eq:interaction-density} give
\[
 F(x)=\frac{\dd\mu}{\dd\pi}(x)
 \le \frac{3(0.6)^{-d}}{2\prod_{i=1}^d p_i(u_i)}
 \le \frac32(0.6c)^{-d}=:H_0 .
\]
Thus $\|F\|_\pi^2\le H_0$ by \eqref{eq:warmL2}.
Lemma~\ref{le:models}\textup{(iv)} verifies Assumption~\ref{ass:chart}.
Lemma~\ref{le:shape} gives Assumption~\ref{ass:interpolant}\ref{it:grid-compact}
and $\eta=2\|V-U\|_\infty\le C_d\delta^2$. Hence
Lemma~\ref{le:grid-law}\textup{(iii)} gives
Assumption~\ref{ass:interpolant}\ref{it:grid-normalization}.
For sufficiently small $\delta$, Lemma~\ref{le:joint} verifies the
Neumann criterion \eqref{eq:regular} for Assumption~\ref{ass:grid}
with $C_0$ independent of $\kappa,\delta$. Since
$1\le r_i\le r_{\rm clock}\asymp\sqrt\kappa$ by \eqref{eq:model-scales},
Lemma~\ref{le:box-field} gives \eqref{eq:grid-field} for this clock.
By \eqref{eq:gridnormalizer} and \eqref{eq:initial-grid-bound},
these bounds on $C_0$, $\eta$ and $\|F\|_\pi$ verify
Assumption~\ref{ass:meshscale}.

Lemma~\ref{le:models}\textup{(iii)} and \eqref{eq:choose} give (i).
On the cube, \eqref{eq:cubeS} and
\eqref{eq:tolerance} give (ii). For (iii), \eqref{eq:balance} yields
\[
 \frac{\WG(\mu P_\delta^n,\pi)}{\sqrt\kappa}
 \le C_d\left(e^{-cn}+\delta^2\right).
\]
Choosing $n$ large enough and $\delta$ small enough makes the
right side at most $\lambda$, independently of $\kappa$.
\end{proof}

For Gamma and orthant entropy, \eqref{eq:mat} implies convexity of
$f$, so $\E_\pi[|X|^4]<\infty$ by Lemma~\ref{le:coercivity}.
Coupling the common part of $\mu P_\delta^n$ and $\pi$ identically and
their residuals independently, and using the Cauchy--Schwarz inequality,
gives
\begin{align*}
 \WE^2(\mu P_\delta^n,\pi)
 \le 2\int_\X |x|^2\left|\frac{\dd(\mu P_\delta^n)}{\dd\pi}(x)-1\right|\dd\pi(x)
 \le 2\left(\E_\pi[|X|^4]\right)^{1/2}E_n .
\end{align*}
At fixed $\kappa$, the right-hand side tends to zero as $n\to\infty$
and $\delta\to0$ by \eqref{eq:bias}.

For MLA, finiteness of the two distances depends on the mirror map.

\begin{proposition}[Domain and moments of MLA iterates]\label{pr:mla}
Consider MLA \eqref{eq:mla} for the models in \eqref{eq:coupled}
with initial law \eqref{eq:start}.
\begin{claims}
\item\label{it:mla-finite} \emph{Gaussian, Beta and binary entropy.}
At every finite step $n$, both $X_n$ and $Q(X_n)$ have finite
second moments.
\item\label{it:mla-gamma} \emph{Gamma.}
For each coordinate $i$, the first update leaves the dual interval
$\mathcal Y_i=\phi_i'(J)=(-\infty,0)$ with positive probability.
Even conditional on $Y_1\in\mathcal Y$, the coordinate
$X_{1,i}=-B/Y_{1,i}$ has infinite second moment.
\item\label{it:mla-orthant} \emph{Orthant entropy.}
For every $n\ge2$, both $X_n$ and $Q(X_n)$ have infinite second moments.
\end{claims}
\end{proposition}

The proof is given in Appendix~\ref{proof:mla}.

We next compare the bounds of Theorem~\ref{th:full} with the
number of MLA steps needed to move a slow coordinate.

\begin{theorem}[Iteration complexity of MLA and UMLA]\label{th:lower}
Fix $d$ and consider the Gaussian, Beta and binary entropy models
in \eqref{eq:coupled} with initial law \eqref{eq:start}.
Suppose the deterministic MLA steps satisfy $0<\alpha_j\le A$
for some $A$ independent of $\kappa$. Use UMLA as in
Theorem~\ref{th:full}. There exist $c_*,\eps_0>0$ independent of
$\kappa$ and the step sequence such that the following bounds hold.
The UMLA bounds are for fixed $\eps$ or $\lambda$ as $\kappa\to\infty$.
\begin{claims}
\item \emph{Fixed intrinsic accuracy.}
For $0<\eps<0.54\sqrt{3\kappa/13}$,
\[
 n_G^{\mathrm{MLA}}(\eps)>c_*\kappa/A,\qquad
 n_G^{\mathrm{UMLA}}(\eps)=\mathcal O(\log\kappa).
\]
\item \emph{Scaled intrinsic accuracy.}
For $0<\lambda<0.54\sqrt{3/13}$,
\[
 n_G^{\mathrm{MLA}}(\lambda\sqrt\kappa)>c_*\kappa/A,\qquad
 n_G^{\mathrm{UMLA}}(\lambda\sqrt\kappa)=\mathcal O(1).
\]
\item \emph{Fixed Euclidean accuracy.}
For $0<\eps<\eps_0$,
\[
 n_{I_d}^{\mathrm{MLA}}(\eps)>c_*\kappa/A,\qquad
 n_{I_d}^{\mathrm{UMLA}}(\eps)=
 \begin{cases}
  \mathcal O(\log\kappa) & \text{for Gaussian},\\
  \mathcal O(1) & \text{for Beta and binary entropy}.
 \end{cases}
\]
\end{claims}
Thus MLA requires $\Omega(\kappa)$ iterations in all three cases.
\end{theorem}

\begin{proof}
Fix a slow coordinate $i$. By \eqref{eq:model-scales} and \eqref{eq:start},
$r_i=\sqrt{3\kappa/13}$ and $u_i(x)=Q_i(x_i)/r_i$.
By Lemma~\ref{le:slow}, the law
$\mu_n$ of the MLA iterate satisfies $\mu_n(u_i>-0.9)\le0.04$
whenever $\sum_{j=1}^n\alpha_j\le c_*\kappa$.

The simultaneous reflection $x_j\mapsto 2x_*-x_j$ for $1\le j\le d$
preserves $\pi_0$ and reverses the signs of all $b_j$ and $u_j$
by Table~\ref{tab:models} and the oddness of $A$ in \eqref{eq:beta}.
Thus \eqref{eq:interaction-density} gives invariance of $\pi$ under
$u\mapsto-u$. Since $\pi(u_i=0)=0$, we have $\pi(u_i\ge0)=1/2$. For any $\nu$ satisfying
$\nu(u_i>-0.9)\le0.04$ and any $\xi\in\Pi(\nu,\pi)$,
\[
 \xi\left(u_i(x)\le-0.9,\ u_i(y)\ge0\right)
 \ge \pi(u_i\ge0)-\nu(u_i>-0.9)\ge0.46 .
\]
On this event $|Q_i(x_i)-Q_i(y_i)|\ge0.9r_i$ and
$|x_i-y_i|\ge\Delta_x:=Q_i^{-1}(0)-Q_i^{-1}(-0.9r_i)$
by monotonicity of $Q_i$. Taking the infimum over couplings in
\eqref{eq:wass} and using \eqref{eq:iso} yields
\begin{equation}\label{eq:lower}
 \WG(\nu,\pi)\ge0.9\sqrt{0.46}\,r_i\ge0.54\sqrt{3\kappa/13},\qquad
 \WE(\nu,\pi)\ge\sqrt{0.46}\,\Delta_x\ge0.6\,\Delta_x .
\end{equation}
For Gaussian, Beta and binary entropy, respectively,
Table~\ref{tab:models}, $B=2r_i^2$, $H=32r_i^2$ and
$|A(z)|\le|z|$ in \eqref{eq:beta} give
\[
 \Delta_x=0.9r_i,\qquad
 \Delta_x\ge\frac12\tanh(0.9/(2\sqrt2)),\qquad
 \Delta_x=\frac12\sin(0.9/\sqrt{32}).
\]
Thus $\eps_0:=0.6\inf\Delta_x>0$, with the infimum over the
three models and $\kappa\ge208/3$.

For every integer $0\le n\le c_*\kappa/A$,
$\sum_{j=1}^n\alpha_j\le nA\le c_*\kappa$. Thus Lemma~\ref{le:slow}
lets us apply \eqref{eq:lower} to $\nu=\mu_n$ throughout this range.
We apply the definition of $n_B$ in Section~\ref{sec:accel} to each tolerance.

\emph{(i) Fixed intrinsic accuracy.}
For $\eps<0.54\sqrt{3\kappa/13}$ we obtain
$n_G^{\mathrm{MLA}}(\eps)>c_*\kappa/A$.
For each fixed $\eps>0$ this condition holds for all sufficiently
large $\kappa$, and Theorem~\ref{th:full}\textup{(i)} gives
$n_G^{\mathrm{UMLA}}(\eps)=\mathcal O(\log\kappa)$.

\emph{(ii) Scaled intrinsic accuracy.}
Since $\lambda<0.54\sqrt{3/13}$, the tolerance
$\lambda\sqrt\kappa$ lies below $0.54\sqrt{3\kappa/13}$.
Hence $n_G^{\mathrm{MLA}}(\lambda\sqrt\kappa)>c_*\kappa/A$.
For fixed $\lambda>0$, Theorem~\ref{th:full}\textup{(iii)} gives
$n_G^{\mathrm{UMLA}}(\lambda\sqrt\kappa)=\mathcal O(1)$.

\emph{(iii) Fixed Euclidean accuracy.}
For $0<\eps<\eps_0$ we obtain $n_{I_d}^{\mathrm{MLA}}(\eps)>c_*\kappa/A$.
For Gaussian, Theorem~\ref{th:full}\textup{(i)} gives
$n_{I_d}^{\mathrm{UMLA}}(\eps)=\mathcal O(\log\kappa)$.
For Beta and binary entropy, Theorem~\ref{th:full}\textup{(ii)}
gives $n_{I_d}^{\mathrm{UMLA}}(\eps)=\mathcal O(1)$.
\end{proof}

For Gaussian and Beta, Lemma~\ref{le:slow} also controls the
overdamped diffusion, so \eqref{eq:lower} applies in continuous time.

\begin{corollary}[Diffusion times]\label{cor:diffusion}
Fix $d$ and consider the Gaussian and Beta models in \eqref{eq:coupled}.
Start both diffusions from the position law \eqref{eq:start}.
Fix a sufficiently small $\eps>0$ and measure the error of the
position law in either $\WG$ or $\WE$.
\begin{claims}
\item\label{it:diffusion-od} \emph{Overdamped diffusion.}
The diffusion \eqref{eq:od} requires $\Omega(\kappa)$ time to
reach error at most $\eps$.
\item\label{it:diffusion-ud} \emph{Underdamped diffusion.}
In \eqref{eq:sde}, take $P_0\mid X_0\sim\mathcal N(0,G(X_0))$
and $\gamma=\frac12\sqrt{13/(8\kappa)}$.
The diffusion reaches error at most $\eps$ in
$\mathcal O(\sqrt\kappa\log\kappa)$ time.
\end{claims}
\end{corollary}

\begin{proof}
For part~\ref{it:diffusion-od}, fix a slow coordinate $i$.
By Lemma~\ref{le:slow}, the law $\mu_t^{\rm od}$ of \eqref{eq:od}
satisfies $\mu_t^{\rm od}(u_i>-0.9)\le0.04$ for $0\le t\le c_*\kappa$.
With $\eps_0$ as in the proof of Theorem~\ref{th:lower},
\eqref{eq:lower} gives
\[
 \min\left\{\WG\left(\mu_t^{\rm od},\pi\right),\WE\left(\mu_t^{\rm od},\pi\right)\right\}
 \ge\min\left\{0.54\sqrt{3\kappa/13},\eps_0\right\}>\eps,
\]
throughout this interval for $0<\eps<\min\{1,\eps_0\}$, since $\sqrt{3\kappa/13}\ge4$.

For part~\ref{it:diffusion-ud}, let $\nu_t$ be the position law of
\eqref{eq:sde}. Parts~\textup{(ii)} and~\textup{(iv)} of
Lemma~\ref{le:models} verify Assumptions~\ref{ass:relative}--\ref{ass:metric}
with $m=13/(8\kappa)$ and give $\Lambda\le4/\sqrt3$.
The proof of Theorem~\ref{th:full} gives $\|F\|_\pi^2\le H_0$.
Since $S_{I_d}\le S_G\le1/\sqrt m$ by Lemma~\ref{le:models}\textup{(iii)},
the first bound in \eqref{eq:exactscale} gives
\[
 \max\{\WG(\nu_t,\pi),\WE(\nu_t,\pi)\}
 \le C\sqrt\kappa\,e^{-ct/\sqrt\kappa}.
\]
Thus $t=c^{-1}\sqrt\kappa\log_+(C\sqrt\kappa/\eps)$ suffices.
\end{proof}

\section{Numerical Experiments}\label{sec:exp}
By \eqref{eq:iso}, both distances use squared Euclidean cost after
the coordinate changes $T_{I_d}(x)=x$ for $\WE$ and $T_G(x)=Q(x)$
for $\WG$. In the first three experiments, let $C_n$ consist of the
observation times through iteration $n$ for UMLA and be constant for MLA. Write
\[
 \mu_n^{C_n}=\mathcal L(T_B(X_n)\mid C_n)
   =\bigotimes_{\ell=1}^{N_b}\mu_{n,\ell}^{C_n},\qquad
 \nu=(T_B)_\#\pi=\bigotimes_{\ell=1}^{N_b}\nu_\ell .
\]
We use $N_b=1$ joint block in dimension two. In dimension $100$ the
initial and target laws are products and the chart is coordinatewise.
For additive $U$ the simplex interpolant is the sum of the scalar
interpolants, since this sum is affine on each simplex and matches
the vertex values. Thus, conditional on the times, the independent
Gaussian draws preserve independence across the $N_b=100$ scalar blocks.

Projecting any coupling onto the blocks gives a lower bound by the
sum of the block costs, attained by a product of optimal couplings.
Let $C_b(\R^d)$ denote the bounded continuous real-valued functions on $\R^d$ and let
\[
 \mathcal A_d=\left\{(a,b)\in C_b(\R^d)^2:
 a(z)+b(z')\le |z-z'|^2\ \text{for all }z,z'\in\R^d\right\}.
\]
Since $\E[\mu_n^{C_n}a]=\E[a(T_B(X_n))]$, the Kantorovich
duality theorem \cite[Theorem~5.10(i)]{Villani} gives
\begin{align*}
 \mathcal W_{2,B}^2(\mathcal L(X_n),\pi)
 =\sup_{(a,b)\in\mathcal A_d}\E\left[\mu_n^{C_n}a+\nu b\right]
 \le\E\left[\WE^2\left(\mu_n^{C_n},\nu\right)\right]
 =\E\left[\sum_{\ell=1}^{N_b}
       \WE^2\left(\mu_{n,\ell}^{C_n},\nu_\ell\right)\right]=:D_{n,B}^2 .
\end{align*}
For MLA, $C_n$ is constant and equality holds.

For each block and time sequence we partition $16{,}384$ samples and
the target law into $K=256$ equal-mass cells. With sample centroids
$a_{m,\ell,j}$ and target centroids $b_{\ell,j}$, we estimate $D_{n,B}$ by
\[
 \widehat D_{n,B}=
 \left(\frac1{MK}\sum_{m=1}^M\sum_{\ell=1}^{N_b}
     \min_{\sigma\in\mathfrak S_K}
     \sum_{j=1}^K \left|a_{m,\ell,j}-b_{\ell,\sigma(j)}\right|^2\right)^{1/2}.
\]
Here $\mathfrak S_K$ is the set of permutations of the $K$ cells.
The population quantity $D_{n,B}$ bounds the true distance.
The centroid estimate $\widehat D_{n,B}$ also depends on sampling,
quadrature and cell widths, so its crossings are empirical.
We use $M=64$ time sequences for UMLA, stratified independently at each
iteration, and $M=1$ for MLA. Curves show the mean $\overline D_n$ of
four independent batches and shading gives their range. With $J$ the
last recorded iteration, we report
\[
 n_*=\inf\left\{n\in\{0,\ldots,J\}:\max_{n\le j\le J}\overline D_j<\eps\right\},
 \qquad \inf\varnothing=\infty .
\]

\subsection{Coupled targets in two dimensions}\label{sec:exp-coupled}
We compare MLA and UMLA on the Gaussian, Beta and binary entropy
models of Theorem~\ref{th:lower}. In \eqref{eq:coupled} we set
$d=2$, $\eta_{12}=1/5$, $r_2=1$ and $r_1^2\in\{16,32,64,128\}$.
By \eqref{eq:model-scales}, the relative condition number is
$\kappa=13r_1^2/3$ in each row of Table~\ref{tab:cross}.
Since each $b_i$ is odd about the center of its symmetric base law,
$\pi_0 b_i=0$ for $i=1,2$. Integrating $1+\eta_{12}b_1b_2$ against
either base marginal therefore leaves the other unchanged. We match
the joint law to capture the dependence.
We split the slow coordinate into $32$ quantile strips and the fast
coordinate into eight conditional quantile bins per strip.
We compute the target centroids by midpoint quadrature with $2^{16}$
nodes per marginal quantile axis and weights $1+\eta_{12}b_1b_2$.
For binary entropy we invert the marginal distribution function by
linear interpolation after trapezoidal integration on $2^{17}$ subintervals.

Both methods share initial positions from \eqref{eq:start}. We record
$10r_1^2$ MLA steps with $\alpha=0.8$ and $12$ UMLA trajectories with
$r=r_1$, $h=2$ and $\delta=0.65/\sqrt{r_1}$. We use the
grid \eqref{eq:grid} with the lower-left to upper-right diagonal in
each cell. For a harmonic mode with curvature $r^{-2}$ and friction
$1/(2r)$, the mean position from $z(0)=1$, $z'(0)=0$ is
\[
 z(rs)=e^{-s/4}\left(\cos\frac{\sqrt{15}s}{4}
             +\frac1{\sqrt{15}}\sin\frac{\sqrt{15}s}{4}\right).
\]
Its first zero at $s=4(\pi-\arctan\sqrt{15})/\sqrt{15}\approx1.88$
motivated the window $[1.5r,2.1r]$
in \eqref{eq:mixture}. We chose the window and its weight $7/8$
after exploratory runs.

\begin{table}[htp]
\centering
\caption{Empirical crossing iterations $n_*$ for MLA / UMLA.
The intrinsic tolerance is $0.50$. \mbox{Euclidean} tolerances are
$0.50$, $0.030$ and $0.012$ in column order.}
\label{tab:cross}
\smallskip
\small
\setlength{\tabcolsep}{4.5pt}
\begin{tabular}{@{}c c ccc ccc@{}}
\toprule
&&\multicolumn{3}{c}{$\WG$}&\multicolumn{3}{c}{$\WE$}\\
\cmidrule(lr){3-5}\cmidrule(l){6-8}
$r_1^2$ & $\kappa$ & Gaussian & Beta & Binary entropy & Gaussian & Beta & Binary entropy\\
\midrule
16  & $208/3$  & 51 / 2  & 48 / 2  & 51 / 2  & 51 / 2  & 41 / 2  & 48 / 2\\
32  & $416/3$  & 119 / 2 & 105 / 2 & 117 / 2 & 119 / 2 & 77 / 2  & 95 / 2\\
64  & $832/3$  & 261 / 3 & 255 / 3 & 252 / 3 & 261 / 3 & 152 / 2 & 181 / 2\\
128 & $1664/3$ & 579 / 3 & 585 / 3 & 576 / 3 & 579 / 3 & 302 / 2 & 356 / 2\\
\bottomrule
\end{tabular}
\end{table}

\begin{figure}[p]
\centering
\includegraphics[width=0.95\linewidth]{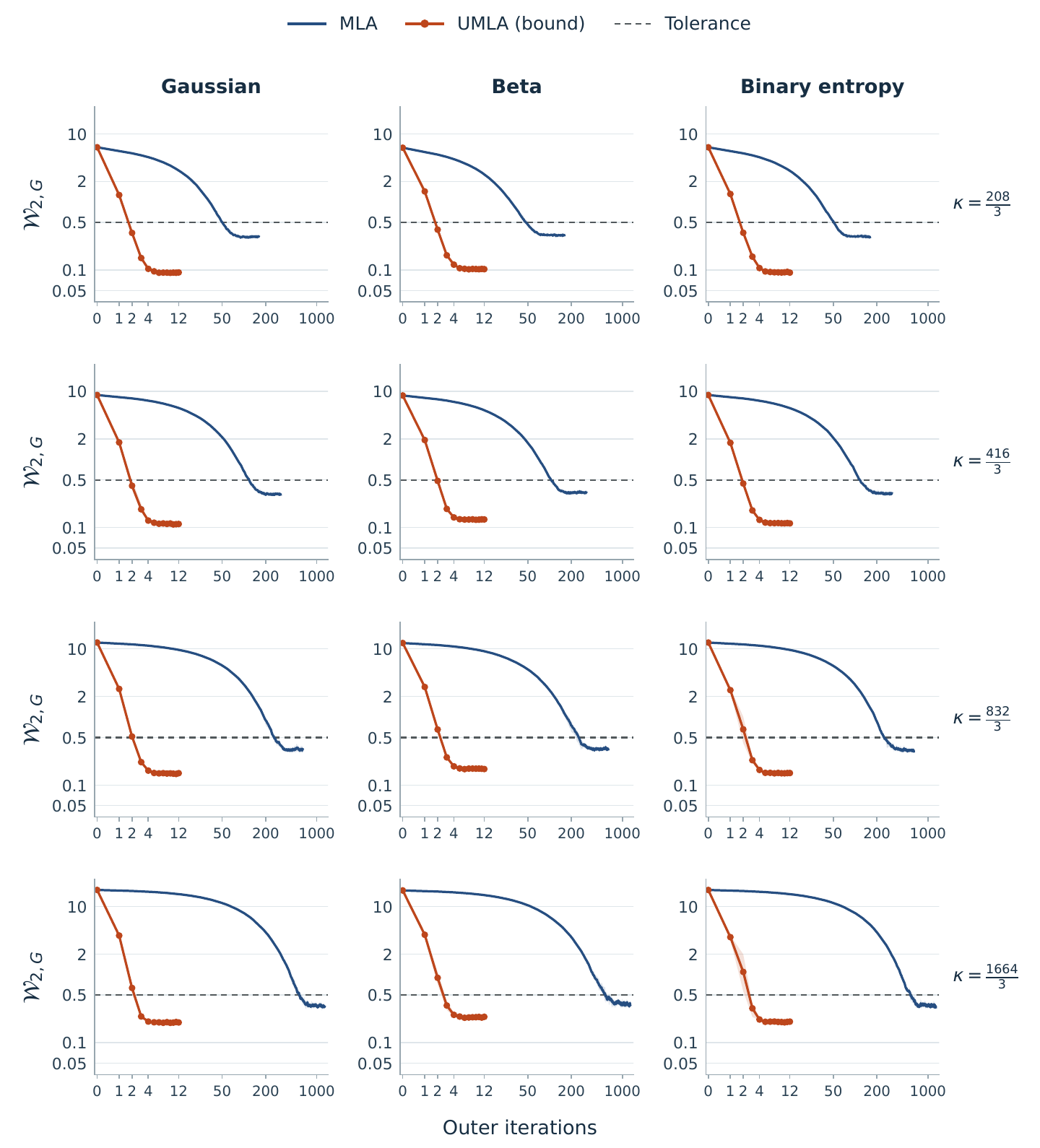}
\caption{Intrinsic estimates $\overline D_n$ for $\WG$ versus outer iterations.
Blue denotes MLA and red denotes UMLA. The dashed line marks $0.50$.
Ticks give $n$ on a $\log(1+n)$ scale. The vertical axis is logarithmic.}
\label{fig:iterationsG}
\end{figure}

\begin{figure}[p]
\centering
\includegraphics[width=0.95\linewidth]{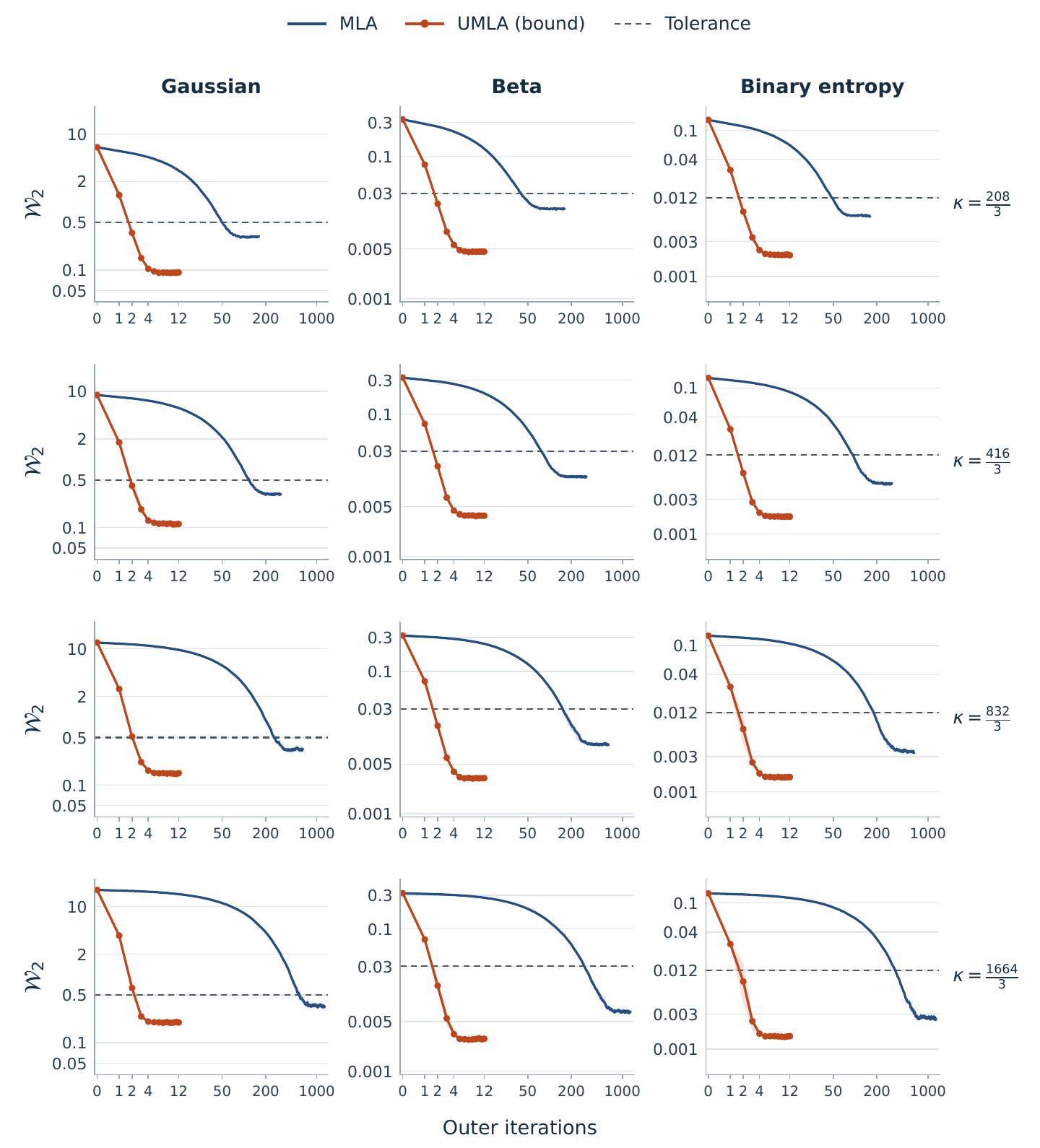}
\caption{Euclidean estimates $\overline D_n$ for $\WE$ on the same
paths and with the same plotting conventions as Figure~\ref{fig:iterationsG}.
The dashed lines mark $0.50$, $0.030$ and $0.012$ from left to
right. Each column has its own logarithmic vertical scale.}
\label{fig:iterationsX}
\end{figure}

At $\kappa=1664/3$, Figure~\ref{fig:iterationsG} gives intrinsic UMLA
estimates of $0.243$, $0.351$ and $0.319$ after three iterations,
in column order. After two iterations, the Euclidean estimates for Beta
and binary entropy are $0.0160$ and $0.0084$ (Figure~\ref{fig:iterationsX}).
Four new batches reproduced $20$ of the $24$ UMLA
counts in Table~\ref{tab:cross}. The remaining counts differed by one iteration.


\subsection{An ill-conditioned Gaussian in 100 dimensions}\label{sec:exp-gaussian}
We use the Gaussian example of Chewi et al.\ \cite[Supplement, Appendix~E.1]{Chewi}.
Let $\pi=\mathcal N(0,\Sigma)$ with $\Sigma=\operatorname{diag}(1,\ldots,100)$.
Since $H_f=\Sigma^{-1}$, the sharp relative condition number in
\eqref{eq:relative} is $100$ for $G=I_d$ and $1$ for the Newton
metric $G=\Sigma^{-1}$. Both methods start with
independent $z_i=x_i/\sqrt i\sim\operatorname{Unif}[-1.6,-1]$.
We use $r=10$ for $G=I_d$ and $r=1$ for $G=\Sigma^{-1}$.
We record $2{,}600$ and $1{,}000$ MLA steps, respectively.

In both $100$-dimensional experiments we record $16$ UMLA trajectories
with \eqref{eq:mixture}, $h=2$ and grid spacing $\delta=0.65\cdot100^{-1/4}$
in $z$. We fix the MLA step sizes from preliminary runs for each
distance. For both methods we use randomized Sobol points to sample
each scalar transition, pairing the previous ranks with Gaussian
innovations. We match the $256$ quantile cells in increasing order.
The UMLA coordinates share the same time sequence within each term
of the average over $m$.

\begin{table}[!ht]
\centering
\caption{Gaussian crossing iterations $n_*$ at $\eps=0.50$.}
\label{tab:gaussian100}
\small
\setlength{\tabcolsep}{10pt}
\begin{tabular}{@{}l cc cc@{}}\toprule
&\multicolumn{2}{c}{$\WG$}&\multicolumn{2}{c}{$\WE$}\\
\cmidrule(lr){2-3}\cmidrule(l){4-5}
Metric & $\alpha$ & MLA / UMLA & $\alpha$ & MLA / UMLA\\
\midrule
$I_d$ & $0.70$ & 729 / 10 & $0.70$ & 729 / 10\\
$\Sigma^{-1}$ & $0.15$ & 24 / 3 & $0.025$ & 241 / 5\\
\bottomrule
\end{tabular}
\end{table}

\begin{figure}[!htbp]
\centering
\includegraphics[width=\linewidth]{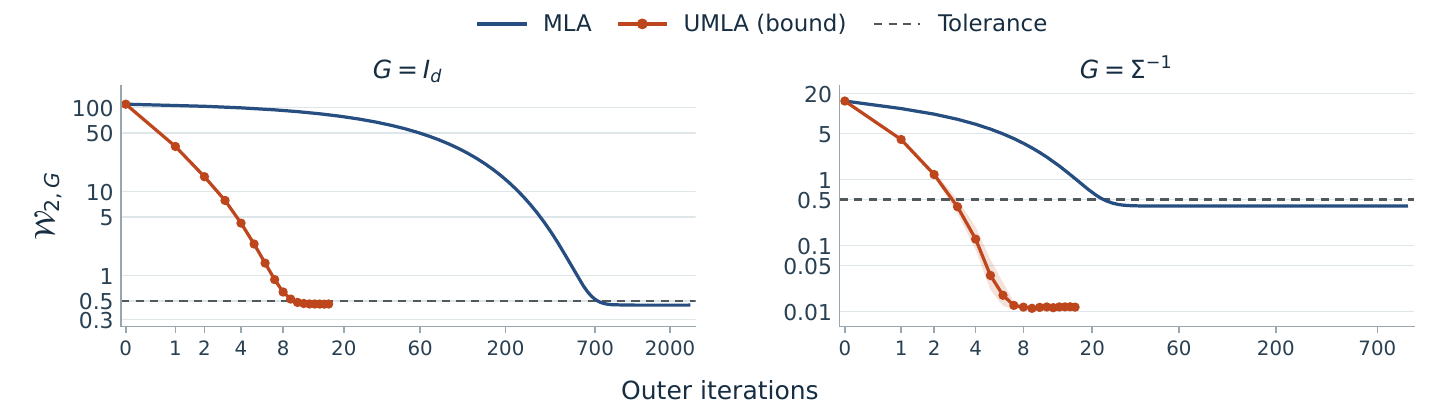}
\caption{Intrinsic estimates for $\WG$ on the Gaussian target.}
\label{fig:gaussianG}
\medskip
\includegraphics[width=\linewidth]{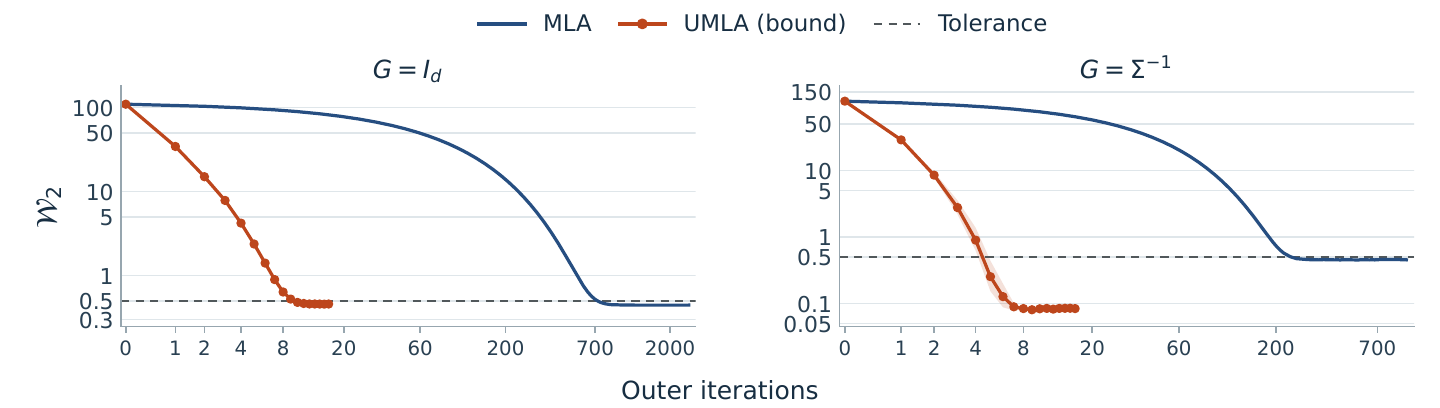}
\caption{Euclidean estimates for $\WE$ on the Gaussian target. For $G=I_d$ the two distances coincide.}
\label{fig:gaussianX}
\end{figure}

Table~\ref{tab:gaussian100} and Figures~\ref{fig:gaussianG}
and~\ref{fig:gaussianX} compare the two metrics. At Euclidean tolerance
$0.50$, MLA takes $729$ iterations with $G=I_d$ and $241$ with
$G=\Sigma^{-1}$. The corresponding UMLA counts are $10$ and $5$.

\subsection{Uniform sampling on a 100-dimensional box}\label{sec:exp-box}
For the polytope setting of Srinivasan et al.\ \cite[Section~4.1]{Srinivasan},
we take $\pi$ uniform on $\X=\prod_{i=1}^{100}(-b_i,b_i)$ with
$b_1=\cdots=b_{99}=1$ and $b_{100}=4/100^2=1/2500$.
Here $f=0$, so Assumption~\ref{ass:relative} fails. We use the
logarithmic barrier
\[
 \phi(x)=-\sum_{i=1}^{100}\log\left(1-x_i^2/b_i^2\right),\qquad
 z_i=Q_i(x_i)=\int_0^{x_i}\frac{\sqrt{2(b_i^2+s^2)}}{b_i^2-s^2}\,\dd s .
\]
Both methods start with independent $z_i\sim\operatorname{Unif}[-1.6,-1]$.
We use $r=1$ and the mesh and observation law of
Section~\ref{sec:exp-gaussian}. We record $400$ MLA steps.
The normalized coordinates $x_i/b_i$ have identical conditional laws,
so we compute their common transport cost once per time sequence
and rescale it for each coordinate.

\begin{table}[!ht]
\centering
\caption{Crossing iterations $n_*$ for the box at $\eps=0.50$.}
\label{tab:box100}
\small
\setlength{\tabcolsep}{10pt}
\begin{tabular}{@{}lccc@{}}\toprule
Distance & $\alpha$ & MLA & UMLA\\
\midrule
$\WG$ & $0.07$ & 104 & 4\\
$\WE$ & $0.13$ & 30 & 2\\
\bottomrule
\end{tabular}
\end{table}

\begin{figure}[!ht]
\centering
\begin{minipage}[t]{.485\linewidth}
\centering
\includegraphics[width=\linewidth]{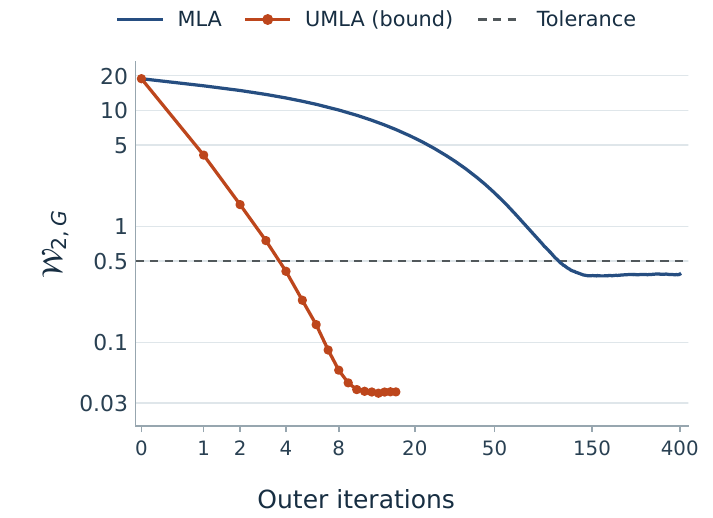}
\caption{Intrinsic estimates for $\WG$ on the uniform box with $\alpha=0.07$ for MLA.}
\label{fig:boxG}
\end{minipage}\hfill
\begin{minipage}[t]{.485\linewidth}
\centering
\includegraphics[width=\linewidth]{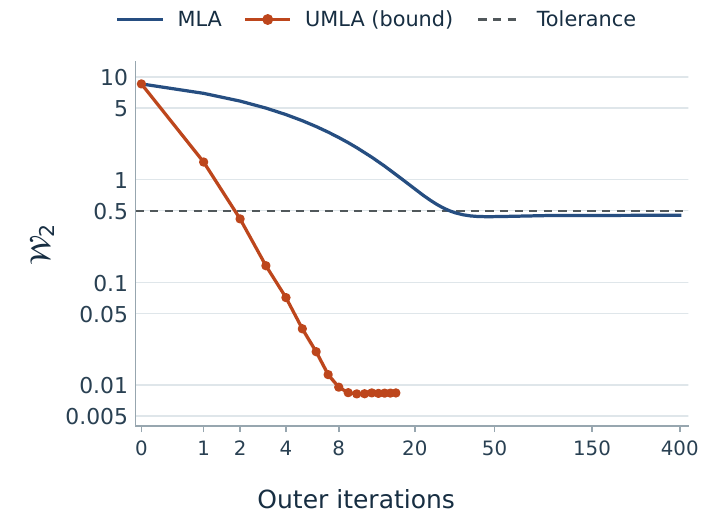}
\caption{Euclidean estimates for $\WE$ on the uniform box with $\alpha=0.13$ for MLA.}
\label{fig:boxX}
\end{minipage}
\end{figure}

\subsection{Bayesian logistic regression on breast cancer data}\label{sec:exp-breast-cancer}
We use the Wisconsin Diagnostic Breast Cancer data from the UCI
Machine Learning Repository \cite{WDBC}, also considered by Yao
et al.\ \cite[Section~4.3]{YATZ}. We center and scale each of the $30$
features to unit empirical variance (divisor $569$), retaining the full
feature vectors $z_i\in\R^{30}$. Using all $569$ observations with
labels $\ell_i\in\{-1,1\}$ (malignant is $1$), we fit a logistic
regression with zero intercept and coefficient vector
$x\in\X=(-2,2)^{30}$. The independent prior densities are proportional to
$(1-x_j^2/4)^2$ on $(-2,2)$. The negative log-posterior and mirror are
\begin{align*}
 f(x)&=\sum_{i=1}^{569}\log\left(1+e^{-\ell_i z_i^\top x}\right)
           -2\sum_{j=1}^{30}\log\left(1-x_j^2/4\right),\\
 \phi(x)&=-128\sum_{j=1}^{30}\log\left(1-x_j^2/4\right).
\end{align*}
For $p_i=\left(1+e^{-\ell_i z_i^\top x}\right)^{-1}$, differentiation gives
\[
 H_f(x)=\sum_{i=1}^{569}p_i(1-p_i)\,z_i z_i^\top+G(x)/64
 \succeq G(x)/64 .
\]

We use the curvature-aligned initialization \eqref{eq:curvature-init}
for both methods. For the minimizer $\widehat x$ of $f$, write
$G_\star=G(\widehat x)$. The mirror is separable, so
$J_\star=G_\star^{1/2}$ and
\[
 C_q=G_\star^{1/2}H_f(\widehat x)^{-1}G_\star^{1/2}.
\]
We order the eigenvalues in $D_q$ increasingly and orient each
column of $O_\star$ so that its entry of largest absolute value is
positive. We share the same initial positions for both methods,
with independent $\eta_j\sim\operatorname{Unif}[-1.6,-1]$,
$j=1,\ldots,30$, in \eqref{eq:curvature-init}. The expected local
quadratic displacement is $\E[|\eta|^2/2]=25.8$.

We record $720$ MLA steps with $\alpha=0.4$ and $12$ UMLA trajectories
with $r=6$, $h=2$ and the observation law \eqref{eq:mixture}. The
observation times are independent across particles and outer
iterations. For the lattice in Section~\ref{sec:discrete}, we set
$s_j^2=(C_q)_{jj}$ and use knots $q_{\star,j}+0.06s_j k$,
$k\in\mathbb Z$. We evaluate the vertices of the current simplex
as needed. Adjacent simplices share $30$ vertices, and the logistic
predictors at the new vertex can be updated using one covariate
column. The computed coordinate grids have $|k|\le1500$, which contain
all simulated flights. MLA uses the full posterior gradient.

For this nonproduct posterior the product transport decomposition used
above is unavailable. The finite-sample error of joint empirical
transport in dimension $30$ is also substantial at our sample size.
Specifically, using $20$ pairs of reference resamples of size $512$
from the two groups of reference chains described below, the medians of
the joint empirical $\WG$ and $\WE$ obtained by optimal assignment are
$30.17$ and $2.703$, respectively. We therefore estimate transport
along orthogonal directions. Let $\mu_n^B=\mathcal L(T_B(X_n))$ and
$\nu^B=(T_B)_\#\pi$ for $B=G,I_d$. We use four orthonormal bases
$(v_{b,j})_{j=1}^{30}$, $b=1,\ldots,4$, consisting of the standard
coordinate basis and three fixed random orthonormal bases. For
$\mathsf p_{b,j}(y)=v_{b,j}^\top y$, define
\[
 P_{n,B}^2=\frac14\sum_{b=1}^4\sum_{j=1}^{30}
 \mathcal W_2^2\left((\mathsf p_{b,j})_\#\mu_n^B,
                         (\mathsf p_{b,j})_\#\nu^B\right).
\]
For any coupling $\Gamma$ of $\mu_n^B$ and $\nu^B$, orthonormality gives
\[
 P_{n,B}^2
 \le\frac14\sum_{b=1}^4\sum_{j=1}^{30}
 \int|v_{b,j}^\top(y-y')|^2\,\Gamma(\dd y,\dd y')
 =\int|y-y'|^2\,\Gamma(\dd y,\dd y').
\]
Taking the infimum over $\Gamma$ yields
$P_{n,B}\le\mathcal W_{2,B}(\mathcal L(X_n),\pi)$ by \eqref{eq:iso}.

We generate reference draws by Metropolis-adjusted Hamiltonian Monte
Carlo in the unconstrained coordinates
$a_j=2\operatorname{arctanh}(x_j/2)$, $j=1,\ldots,30$.
For $x_j(a)=2\tanh(a_j/2)$, the transformed density is proportional to
\[
 \exp\left(
 -\sum_{i=1}^{569}\log\left(1+e^{-\ell_i z_i^\top x(a)}\right)
 +3\sum_{j=1}^{30}\log\left(1-x_j(a)^2/4\right)
 \right).
\]
Let $\widehat a_j=2\operatorname{arctanh}(\widehat x_j/2)$ and
$D_a=\operatorname{diag}(1-\widehat x_j^2/4)$. We perform the leapfrog
updates in $L^{-1}(a-\widehat a)$ with identity mass, where $L$ is
the Cholesky factor of $D_a^{-1}H_f(\widehat x)^{-1}D_a^{-1}$,
using a uniformly sampled number of leapfrog steps from $5$ to $12$. The
step size is adapted toward acceptance $0.8$ during $500$ warmup
iterations. Each of $24$ chains provides $1500$ retained draws. The
reference acceptance rate is $0.797$ and the maximum split
$\widehat R$ across the intrinsic and primal coordinates is
$1.0013$. We use the draws from $12$ chains to estimate the projected
target quantiles by linear interpolation of the empirical quantiles,
and the remaining $12$ chains to assess the error from finite sample
sizes.

For each of four batches of $N=512$ particles, let
$a_{b,j,k}$, $k=1,\ldots,N$, be the ordered values of the projected
particles, and let $\widehat F_{b,j}^{-1}$ denote the corresponding
reference quantile estimate. We estimate $P_{n,B}$ in each batch by
\[
 \widehat P_{n,B}
 =\left(\frac1{4N}\sum_{b=1}^4\sum_{j=1}^{30}\sum_{k=1}^N
 \left|a_{b,j,k}-\widehat F_{b,j}^{-1}\left(
 \frac{k-1/2}{N}\right)\right|^2\right)^{1/2}.
\]
Both the reference quantiles and the sample order statistics enter
this empirical estimate. For each of $64$ repetitions we draw
four independent samples of size $N$ with replacement from the
held-out reference draws and compute the mean of the four estimates.
The tolerances are the $90$th percentiles of these reference means.
Table~\ref{tab:breast-cancer} reports $n_*$ using the mean over
the four sampling batches in place of $\overline D_n$.

\begin{table}[!ht]
\centering
\caption{Empirical crossing iterations $n_*$ for projected transport
on the $30$-dimensional breast cancer posterior with $\alpha=0.4$ for MLA.}
\label{tab:breast-cancer}
\small
\setlength{\tabcolsep}{10pt}
\begin{tabular}{@{}lccc@{}}\toprule
Estimate & Tolerance & MLA & UMLA\\
\midrule
$\widehat P_G$ & $2.8943$ & 478 & 4\\
$\widehat P_{I_d}$ & $0.2402$ & 463 & 4\\
\bottomrule
\end{tabular}
\end{table}

\begin{figure}[!ht]
\centering
\begin{minipage}[t]{.485\linewidth}
\centering
\includegraphics[width=\linewidth]{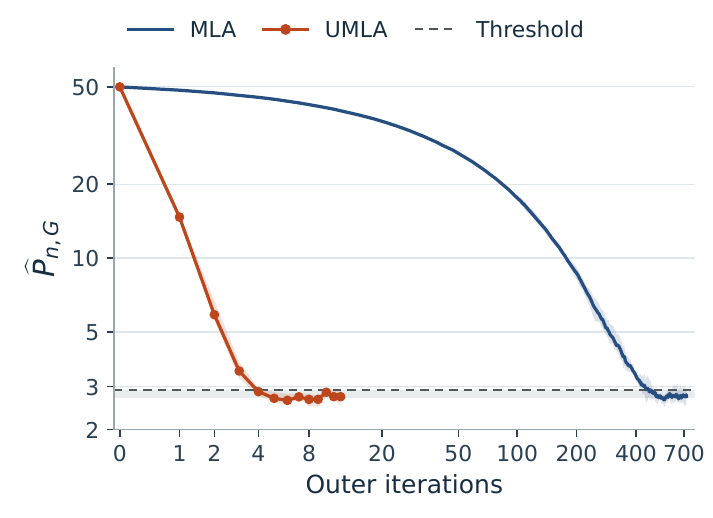}
\caption{Projected intrinsic transport estimates on the breast cancer posterior.}
\label{fig:breastG}
\end{minipage}\hfill
\begin{minipage}[t]{.485\linewidth}
\centering
\includegraphics[width=\linewidth]{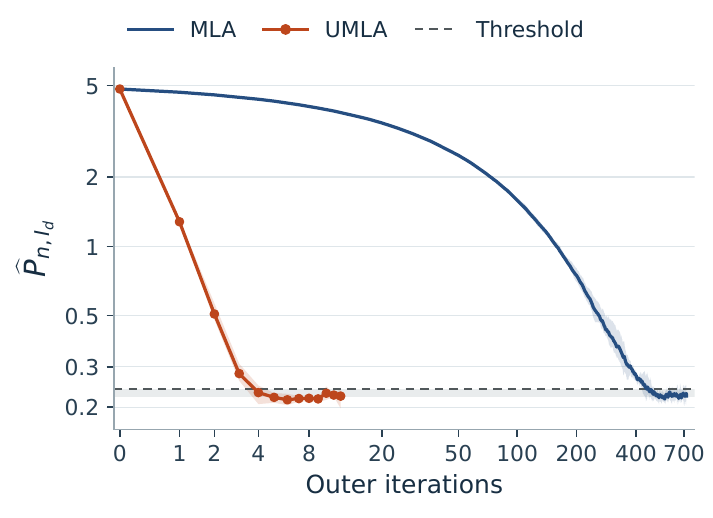}
\caption{Projected Euclidean transport estimates on the same posterior.}
\label{fig:breastX}
\end{minipage}
\end{figure}

After four UMLA iterations, the mean intrinsic and Euclidean projected
estimates are $2.8559$ and $0.2316$, respectively.
Figures~\ref{fig:breastG} and~\ref{fig:breastX} show the mean over the
four batches and their ranges up to the recorded horizons. The
horizontal shaded bands are the $10$th--$90$th percentiles of the
reference means.

\section{Conclusion}\label{sec:conclusion}
At fixed dimension, UMLA reaches fixed intrinsic accuracy in
$\mathcal O(\log\kappa)$ iterations for all five coupled models.
For Gaussian, Beta and binary entropy, MLA with uniformly bounded
deterministic scalar step sizes requires $\Omega(\kappa)$ iterations
from the same initial laws. For the Beta and binary entropy models on
the unit cube, the uniform bounds on $S_{I_d}$ in \eqref{eq:cubeS} give
an $\mathcal O(1)$ iteration bound for UMLA at fixed Euclidean accuracy.

In all four experiments, UMLA meets the empirical intrinsic and Euclidean
transport tolerances in fewer outer iterations than MLA. On the
$100$-dimensional Gaussian and box targets, the UMLA estimates
fall below $0.50$ in $2$--$10$ outer iterations, compared with
$24$--$729$ for the estimated MLA distances. On the $30$-dimensional
Bayesian logistic regression posterior from the UCI breast cancer data,
the projected intrinsic and Euclidean estimates reach their
reference-based tolerances in $4$ and $4$ UMLA
iterations, compared with $478$ and $463$ for MLA.

For the uniform box, $f=0$ and Assumption~\ref{ass:relative} fails.
The observed reduction in iteration counts raises the question of
whether similar bounds hold without a positive lower bound on relative
curvature. Two further open problems are to quantify how the observation
window affects contraction and to extend UMLA to metrics without a
global isometric chart.

\section*{Acknowledgement}
Yingli Wang gratefully acknowledges financial support from the Shanghai
``Super Postdoctoral'' Incentive Program.

\section*{AI Usage}
The authors used OpenAI Codex to explore mathematical proof strategies,
refine the language of the manuscript, and assist with the numerical
experiments. The authors take full responsibility for the content of
this paper.

\bibliographystyle{alpha}
\bibliography{bibtex}

\appendix

\section{Proofs}
\subsection{Geometry and boundary control}\label{app:geometry}

\begin{proof}[Proof of Proposition~\ref{pr:variation}]
\phantomsection\label{proof:variation}
Under Assumption~\ref{ass:basic}, for $x,x'\in\X$ with $w=x-x'\ne0$,
\[
 \langle\Delta\nabla\phi,w\rangle
 =\int_0^1 w^\top G(x'+tw)w\,\dd t>0 .
\]
Thus both quotients in \eqref{eq:dualconstants} are well defined.
Fix $x\in\X$ and let $v\ne0$. Evaluating the first quotient at
$x+tv,x$ and letting $t\to0$ gives
\[
 m_Z\le
 \lim_{t\to0}
 \frac{\langle\nabla f(x+tv)-\nabla f(x),\nabla\phi(x+tv)-\nabla\phi(x)\rangle}
      {|\nabla\phi(x+tv)-\nabla\phi(x)|^2}
 =\frac{\langle H_f(x)v,G(x)v\rangle}{|G(x)v|^2}.
\]
Let $u$ be an eigenvector of $G^{-1/2}H_fG^{-1/2}$ at $x$ for its
smallest eigenvalue $\lambda$. Taking $v=G^{-1/2}u$ gives
$H_fv=\lambda Gv$, and hence $m_Z\le\lambda$. Since
$H_f(x)\succeq\lambda G(x)$, taking the infimum over $x\in\X$
proves the first inequality in \eqref{eq:Zmetric}.

The second inequality in \eqref{eq:Zmetric} is immediate for
$\kappa_Z=+\infty$. For finite $\kappa_Z$, work in an orthonormal
eigenbasis of $G(x)$.
Let $G(x)=\operatorname{diag}(\lambda_1,\ldots,\lambda_d)$,
$s_i=\lambda_i^{-1/2}$ and
$T_{ijk}=s_i s_j s_k\,\partial_{ijk}\phi(x)$.
Let $S=G^{1/2}$. On the open cone of positive definite symmetric
matrices the squaring map has derivative $U\mapsto SU+US$ at $S$.
In this basis $(SU+US)_{ij}=(\sqrt{\lambda_i}+\sqrt{\lambda_j})U_{ij}$,
so the derivative is invertible on the space of symmetric matrices.
The inverse function theorem \cite[Theorem~8.3]{Munkres} gives a
smooth local inverse, which is the positive definite square root
by uniqueness. Differentiating $S^2=G$ in the $k$-th basis
direction gives
\[
 S\partial_k S+(\partial_k S)S=\partial_kG,\qquad
 \frac{(\partial_k S)_{ij}}{\lambda_k}
 =\frac{\partial_{ijk}\phi}{\lambda_k(\sqrt{\lambda_i}
               +\sqrt{\lambda_j})}
 =T_{ijk}\frac{s_k}{s_i+s_j}.
\]
Evaluating the second quotient in \eqref{eq:dualconstants} at
$x+te_k,x$ and using $G(x)e_k=\lambda_k e_k$ gives
\[
 \frac{\sqrt2\|\partial_k S\|_{\rm F}}{\lambda_k}
 =\lim_{t\to0}\frac{\sqrt2\|S(x+te_k)-S(x)\|_{\rm F}}
 {|\nabla\phi(x+te_k)-\nabla\phi(x)|}\le\kappa_Z .
\]
Square this inequality, divide by $2$ and sum over
$1\le k\le d$ to obtain
\begin{equation}\label{eq:Ztensor}
 \sum_{i,j,k=1}^d T_{ijk}^2\frac{s_k^2}{(s_i+s_j)^2}
 \le \frac{d\kappa_Z^2}{2}.
\end{equation}
Two applications of the Cauchy--Schwarz inequality give
\[
 \sum_{\rm cyc}\frac{s_k}{s_i+s_j}
 \ge \frac{(s_i+s_j+s_k)^2}{2(s_i s_j+s_j s_k+s_k s_i)}
 \ge\frac32,\qquad
 \sum_{\rm cyc}\frac{s_k^2}{(s_i+s_j)^2}
 \ge\frac13\left(\sum_{\rm cyc}\frac{s_k}{s_i+s_j}\right)^2
 \ge\frac34 .
\]
Since $T_{ijk}=T_{jki}=T_{kij}$, relabeling the indices in
\eqref{eq:Ztensor} gives
\begin{align}
 \frac14\sum_{i,j,k=1}^d T_{ijk}^2
 &\le\frac13\sum_{i,j,k=1}^d T_{ijk}^2
 \left(\frac{s_k^2}{(s_i+s_j)^2}
       +\frac{s_i^2}{(s_j+s_k)^2}
       +\frac{s_j^2}{(s_k+s_i)^2}\right)\notag\\
 &=\sum_{i,j,k=1}^d T_{ijk}^2\frac{s_k^2}{(s_i+s_j)^2}
 \le\frac{d\kappa_Z^2}{2}.\label{eq:Zaverage}
\end{align}
Let $u=G^{1/2}v$. By \eqref{eq:variation}, the Cauchy--Schwarz
inequality in $k$ and \eqref{eq:Zaverage},
\[
 \|\mathcal T_x(v)\|_{\rm F}^2
 =\sum_{i,j=1}^d\left(\sum_{k=1}^d T_{ijk}u_k\right)^2
 \le\left(\sum_{i,j,k=1}^d T_{ijk}^2\right)|u|^2
 \le 2d\kappa_Z^2 v^\top Gv .
\]
Dividing by $|v|_x^2$ for $v\ne0$ and taking the supremum proves
the second inequality in \eqref{eq:Zmetric}.

Finally, dividing the smaller of the bounds in \eqref{eq:metricK}
and \eqref{eq:Zmetric} by $\sqrt{v^\top H_f v}\ge\sqrt m\,|v|_x$
and taking the supremum gives \eqref{eq:Zlambda}.
\end{proof}

The Gamma and Beta mirrors are scaled logarithmic barriers.
For $\phi=-\sum_{\ell=1}^N\log(b_\ell-a_\ell^\top x)$ with $G\succ0$,
let $B$ have rows $a_\ell^\top/(b_\ell-a_\ell^\top x)$.
Then $G=B^\top B$, $D_vG=2B^\top\operatorname{diag}(Bv)B$
and $Q=BG^{-1/2}$ satisfies $Q^\top Q=I_d$. Hence
\begin{equation}\label{eq:logbarrier}
 \|\mathcal T_x(v)\|_{\rm F}
 =2\left\|Q^\top\operatorname{diag}(Bv)Q\right\|_{\rm F}
 \le 2|Bv|=2\sqrt{v^\top Gv}.
\end{equation}
Under Assumption~\ref{ass:relative} this yields $\Lambda\le2/\sqrt m$.
For instance, the Dirichlet examples in \cite[Appendix~E]{Zhang}
have $f=2\phi+\mathrm{const}$ for the simplex logarithmic
barrier, so $\Lambda\le\sqrt2$.

The next lemma gives a lower bound on $f$ at infinity and
ensures that the fourth moment in \eqref{eq:exactE} is finite.

\begin{lemma}[Linear lower bound and fourth moment]\label{le:coercivity}
Suppose Assumption~\ref{ass:basic} holds and $f$ is convex.
There are constants $c>0$ and $C<\infty$ depending on the target
such that
\begin{equation}\label{eq:linearcoercivity}
 f(x)\ge c|x|-C\qquad(x\in\X).
\end{equation}
In particular, $\E_\pi[|X|^4]<\infty$.
\end{lemma}
\begin{proof}
Fix $x_0\in\X$. By continuity, the convex set
$E=\{x\in\X:f(x)\le f(x_0)+1\}$ contains a ball $B(x_0,\rho)$
with $\rho>0$. For $y\in E\setminus\{x_0\}$, the cone with vertex
$y$ and base $B(x_0,\rho)\cap(x_0+(y-x_0)^\perp)$ lies in $E$.
Writing $\omega_{d-1}$ for the volume of the unit ball in
$\R^{d-1}$, with $\omega_0=1$, we obtain
\[
 \frac{\omega_{d-1}\rho^{d-1}}{d}|y-x_0|
 \le\operatorname{vol}(E)
 \le e^{f(x_0)+1}\int_E e^{-f(x)}\,\dd x
 \le e^{f(x_0)+1}Z .
\]
Choose $R>0$ such that $E\subset B(x_0,R)$.
For $x\in\X$ with $|x-x_0|\ge R$, let $t=R/|x-x_0|$.
Since $x_0+t(x-x_0)\in\X\setminus E$, convexity gives
\[
 1\le f(x_0+t(x-x_0))-f(x_0)\le t(f(x)-f(x_0)).
\]
For $x\in\X$ with $|x-x_0|<R$, the tangent plane at $x_0$ gives
$f(x)\ge f(x_0)-R|\nabla f(x_0)|$. In both cases,
\[
 f(x)\ge f(x_0)+\frac{|x|-|x_0|}{R}-1-R|\nabla f(x_0)|,
\]
which proves \eqref{eq:linearcoercivity} with $c=1/R$. Hence
\[
 \E_\pi[|X|^4]=\frac1Z\int_\X |x|^4e^{-f(x)}\,\dd x
 \le\frac{e^C}{Z}\int_{\R^d}|x|^4e^{-c|x|}\,\dd x<\infty .
\]
This completes the proof.
\end{proof}

To control $\log\det G$ we estimate the Bregman divergence of
$\phi$ along short segments in the metric $G$.

\begin{lemma}[Compact Hamiltonian sublevels and cutoff functions]\label{le:proper}
Under Assumptions~\ref{ass:basic}--\ref{ass:metric}, the Hamiltonian
\eqref{eq:ham} has compact sublevels.
There are $C_c^2(\X)$ functions $0\le\chi_j\le1$ converging
pointwise to one such that
\begin{equation}\label{eq:cutoffs}
 \sup_{x\in\X}\nabla\chi_j^\top G^{-1}\nabla\chi_j\to0 .
\end{equation}
\end{lemma}

\begin{proof}
\textbf{Step 1. Local metric bounds and short segments.}
Let $r_0=1/(1+K)$. By \eqref{eq:variation} and \eqref{eq:metricK},
\[
 \left|u^\top D_vG\,u\right|\le\|\mathcal T_x(v)\|_{\rm F}|u|_x^2
 \le K|v|_x|u|_x^2.
\]
For $v,u\ne0$ and $x_t=x+tv$ in $\X$, differentiation gives
\[
 \left|\frac{\dd}{\dd t}|v|_{x_t}^{-1}\right|\le K/2,
 \qquad
 \left|\frac{\dd}{\dd t}\log|u|_{x_t}^2\right|
 \le K|v|_{x_t}.
\]
If $0<|v|_x\le r_0$, then
$|v|_{x_t}^{-1}\ge |v|_x^{-1}-Kt/2\ge (2|v|_x)^{-1}$
up to time one or the first exit. Integrating the logarithmic
derivative yields
\[
G(x_t)\preceq e^{2K r_0}G(x)\preceq e^2G(x).
\]
Thus $\nabla\phi(x_t)=\nabla\phi(x)+\int_0^t G(x_s)v\,\dd s$
stays bounded on this interval. Assumption~\ref{ass:legendre}
excludes a finite boundary hit, so
\begin{equation}\label{eq:shortsegment}
 |v|_x\le r_0\quad\Longrightarrow\quad
 x+tv\in\X,\qquad |v|_{x+tv}\le2|v|_x
 \quad(0\le t\le1).
\end{equation}

\textbf{Step 2. Compactness of the sublevels of $f$.}
Fix $x_0\in\X$. For $y\in\partial\X$ and $x_t=x_0+t(y-x_0)$,
$0\le t<1$, \eqref{eq:shortsegment} gives
$(1-t)|y-x_0|_{x_t}\ge r_0$.
By \eqref{eq:lowercurv} and two integrations, we get
\begin{align*}
 \frac{\dd^2}{\dd t^2} f(x_t)\ge m r_0^2/(1-t)^2,
\end{align*}
and
\begin{align*}
 f(x_t)\ge f(x_0)+t\nabla f(x_0)^\top(y-x_0)
             +mr_0^2[-\log(1-t)-t]\longrightarrow\infty .
\end{align*}
If $y_j\to y$ with $f(y_j)\le A$, convexity and continuity at $x_t$
would give $f(x_t)\le (1-t)f(x_0)+tA$ for each $t<1$.
This contradicts $f(x_t)\to\infty$ as $t\uparrow1$.
Since \eqref{eq:lowercurv} implies convexity of $f$,
Lemma~\ref{le:coercivity} bounds every sublevel of $f$.
Each sublevel is therefore bounded and closed in $\R^d$, hence compact.
Let $x_*$ minimize $f$ and write $f_*=f(x_*)$.

\textbf{Step 3. Control of the inverse metric.}
Let $b(x)=\phi(x)-\phi(x_*)-\nabla\phi(x_*)^\top(x-x_*)$.
On a sphere of radius $\rho>0$ around $x_*$ contained in $\X$,
strict convexity gives $\beta=\min_{|x-x_*|=\rho}b(x)>0$.
Convexity along rays gives $b(x)\ge\beta|x-x_*|/\rho$ for
$|x-x_*|\ge\rho$. The tangent bound for $f-m\phi$ at $x_*$,
where $\nabla f(x_*)=0$, now yields
\begin{equation}\label{eq:bregman}
 c_2|x|-C_2\le b(x)\le (f(x)-f_*)/m .
\end{equation}
For any unit vector $u$, choose $v=\pm r_0(G(x))^{-1/2}u$ with
$\nabla b(x)^\top v\le0$. Since $\nabla^2 b=G$ and $|v|_x=r_0$,
Taylor's formula and \eqref{eq:shortsegment} give
\begin{align*}
 b(x+v)-b(x)&=\nabla b(x)^\top v+
       \int_0^1(1-t)|v|_{x+tv}^2\,\dd t\le2r_0^2,\\
 r_0\left|(G(x))^{-1/2}u\right|&\le |x|+|x+v|
 \le c_2^{-1}\left(2b(x)+2C_2+2r_0^2\right),
\end{align*}
where the last inequality uses \eqref{eq:bregman} at both points.
Taking the supremum over $u$ and using \eqref{eq:bregman} again gives
\[
\left\|(G(x))^{-1/2}\right\|_{\rm op}\le C(1+f(x)-f_*),
\]
and
\begin{align}
 f(x)+\frac12\log\det G(x)
 \ge f(x)-d\log\left(C(1+f(x)-f_*)\right).
 \label{eq:effective-lower}
\end{align}

\textbf{Step 4. Compactness of Hamiltonian sublevels.}
Let
\[
V_0(x)=\mathcal H(x,0)=f(x)+\frac12\log\det G(x).
\]
The right-hand side of \eqref{eq:effective-lower} tends to infinity
as $f(x)\to\infty$. Hence for each $s\in\R$ there is $A_s<\infty$
such that
\[
 \mathcal K_s:=\{x\in\X:V_0(x)\le s\}\subseteq\{x\in\X:f(x)\le A_s\}.
\]
By continuity of $V_0$, $\mathcal K_s$ is closed in the compact
sublevel from Step~2. When $\mathcal K_s\ne\varnothing$, let
\[
 M_s:=\max_{x\in\mathcal K_s}\lambda_{\max}(G(x)),\qquad
 m_s:=\min_{x\in\mathcal K_s}V_0(x).
\]
If $\mathcal H(x,p)\le s$, then $x\in\mathcal K_s$ and
\eqref{eq:ham} gives
\[
 \frac{|p|^2}{M_s}\le p^\top(G(x))^{-1}p
 =2\left(\mathcal H(x,p)-V_0(x)\right)\le 2(s-m_s).
\]
Hence $\{\mathcal H\le s\}$ is a closed subset of the compact set
$\mathcal K_s\times\{p\in\R^d:|p|\le\sqrt{2M_s(s-m_s)}\}$.

\textbf{Step 5. Construction of compactly supported cutoff functions.}
Let $R(x)=1+|x|^2+\operatorname{tr}G+
\operatorname{tr}G^{-1}$. By \eqref{eq:shortsegment},
$\operatorname{dist}(x,\partial\X)\ge r_0/\sqrt{\lambda_{\max}(G)}$
at finite distance from the boundary. Thus $R$ is proper.
The derivative bounds
\[
 \left|D_v\operatorname{tr}G^{\pm1}\right|\le K|v|_x\operatorname{tr}G^{\pm1},
 \qquad 2\left|x^\top v\right|\le \left(|x|^2+\operatorname{tr}G^{-1}\right)|v|_x
\]
follow from \eqref{eq:metricK} and
$D_vG^{-1}=-G^{-1}(D_vG)G^{-1}$. Therefore
\[
|D_v\log R|\le(1+K)|v|_x.
\]
Take
$\chi_j=\chi((\log R)/j)$ for a smooth $0\le\chi\le1$
equal to one on $[0,1]$ and zero on $[2,\infty)$.
Duality of the norms induced by $G$ and $G^{-1}$ gives
\[
 \sup_{x\in\X}\nabla\chi_j^\top G^{-1}\nabla\chi_j
 =\sup_{x\in\X,\,v\ne0}\frac{|D_v\chi_j(x)|^2}{|v|_x^2}
 \le\frac{(1+K)^2\|\chi'\|_\infty^2}{j^2}.
\]
This completes the proof.
\end{proof}

\subsection{Transport from a density estimate}\label{app:transport}

A weighted integration by parts identity controls the vector
fields used in the transport estimate, the exact dynamics and
the isometric chart.

\begin{lemma}[Weighted integration by parts for vector fields]\label{le:weighted-ibp}
Let $\Omega$ be a bounded smooth domain or the interior of a bounded
box, with outward unit normal $\boldsymbol n$. Let $f$ be $C^2$ on
a neighborhood of $\overline\Omega$. Use the weight
$\dd\pi=p_\pi\,\dd x$ of \eqref{eqn:pi} with any $Z>0$.
For $w\in C^2(\overline\Omega;\R^d)$ let
$a=p_\pi^{-1}\operatorname{div}(p_\pi w)=\operatorname{div}w-\nabla f\cdot w$.
\begin{claims}
\item \emph{Vector fields.} We have
\begin{equation}\label{eq:vector}
\begin{aligned}
 \int_\Omega a^2\,\dd\pi
 =\int_{\partial\Omega}p_\pi(a w-Dw\,w)^\top\boldsymbol n\,\dd S
 +\int_\Omega\left(\operatorname{tr}((Dw)^2)+w^\top H_f w\right)\,\dd\pi .
\end{aligned}
\end{equation}
\item \emph{Boundary conditions.}
The boundary integral in \eqref{eq:vector} vanishes if $w$ has
compact support in $\Omega$, or if $\Omega$ is a box and
$w\cdot\boldsymbol n=0$ on each face.
\item \emph{Gradient fields.}
If $w=\nabla u$ satisfies either condition in \textup{(ii)}, then
\begin{equation}\label{eq:gradient-ibp}
 \int_\Omega(\Delta u-\nabla f\cdot\nabla u)^2\,\dd\pi
 =\int_\Omega\left(\|\nabla^2u\|_{\rm F}^2+
                         \nabla u^\top H_f\nabla u\right)\,\dd\pi .
\end{equation}
\end{claims}
\end{lemma}

\begin{proof}
For (i), integration by parts in $p_\pi a=\operatorname{div}(p_\pi w)$
gives
\begin{equation}\label{eq:ibp-first}
 \int_\Omega a^2\,\dd\pi
 =\int_{\partial\Omega}a p_\pi w^\top\boldsymbol n\,\dd S
       -\int_\Omega w\cdot\nabla a\,\dd\pi .
\end{equation}
Since
\[
 p_\pi\partial_i a=\sum_{j=1}^d
 \left[\partial_j(p_\pi\partial_i w_j)-p_\pi(\partial_{ij}f)w_j\right],
\]
integrating the derivatives in $x_j$ gives
\begin{align*}
 -\int_\Omega w\cdot\nabla a\,\dd\pi
 =-\sum_{i,j=1}^d\int_{\partial\Omega}
              p_\pi w_i(\partial_iw_j)n_j\,\dd S
+\int_\Omega\left(\sum_{i,j=1}^d
             (\partial_jw_i)(\partial_iw_j)+w^\top H_fw\right)\dd\pi .
\end{align*}
Here $\sum_{i=1}^d w_i\partial_iw_j=(Dw\,w)_j$ and the sum
in the volume integral is $\operatorname{tr}((Dw)^2)$.
Substitution into \eqref{eq:ibp-first} proves \eqref{eq:vector}.

For (ii), a compactly supported field vanishes near the boundary.
On a face normal to $e_i$, tangency gives $w_i=0$, so all
tangential derivatives $\partial_j w_i$ with $j\ne i$ vanish
there. Thus
$(Dw\,w)_i=\sum_{j=1}^d w_j\partial_j w_i=0$.

For (iii), $Dw=\nabla^2u$ is symmetric, and hence
$\operatorname{tr}((Dw)^2)=\|\nabla^2u\|_{\rm F}^2$.
Applying (ii) in \eqref{eq:vector} gives \eqref{eq:gradient-ibp}.
\end{proof}

We first solve a Neumann problem on boxes. A convex penalty then
gives a variance bound on compact convex subsets of $\X$, from which
we construct the vector fields for transport.

\begin{lemma}[Transport on convex domains]\label{le:transport}
Let $\X$ be open and convex, $f\in C^2(\X)$ with $H_f\succ0$,
and let $\pi$ be as in \eqref{eqn:pi}. If $F,H\in L^2(\pi)$ are
probability densities relative to $\pi$ and $H\ge b>0$, then
\begin{equation}\label{eq:transport}
 \mathcal W_{2,B}(F\pi,H\pi)\le2S_B b^{-1/2}\|F-H\|_\pi
 \qquad(S_B<\infty).
\end{equation}
\end{lemma}

\begin{proof}
\textbf{Step 1. Neumann solutions on boxes.}
In this step $K=\prod_{i=1}^d K_i$ is any closed bounded box with
positive side lengths, and $f$ can be any $W^{1,\infty}(K)$ potential,
including the interpolant $V$ on boxes inside $\mathcal Q$.
Let $\nu$ be the law on $K$ with density
\[
 p_K(x)=\frac{e^{-f(x)}}{\int_K e^{-f(y)}\,\dd y},\qquad
 0<m_K:=\min_{x\in K}p_K(x)\le M_K:=\max_{x\in K}p_K(x)<\infty .
\]
Here we use the Lipschitz representative of $f$.
Let $L_f u=\Delta u-\nabla f\cdot\nabla u$. For centered
$g\in L^2(\nu)$ solve
\begin{equation}\label{eq:poisson}
 L_f u=g,\qquad \partial_{\boldsymbol n}u=0\text{ on }\partial K,\qquad
 \nu u=0 .
\end{equation}
Let $\ell_i$ be the side lengths and $\ell_*=\max_{1\le i\le d}\ell_i$.
For $k\in\mathbb N_0^d$ let $\xi_{k,i}=\pi k_i/\ell_i$ and let $v_k$
be the orthonormal product cosine coefficients in $L^2(K,\dd x)$.
For $v\in H^1(K)$, even reflection and Parseval's identity give
\[
\sum_{k\in\mathbb N_0^d}|\xi_k|^2|v_k|^2=\int_K|\nabla v|^2\,\dd x.
\]
Let $\bar v_K=\operatorname{vol}(K)^{-1}\int_K v\,\dd x$.
Using $\bar v_K$ as a trial constant, Parseval's identity and
$|\xi_k|\ge\pi/\ell_*$ for $k\ne0$, we obtain
\begin{align}
 \|v-\nu v\|_\nu^2
 &\le\int_K|v-\bar v_K|^2\,\dd\nu
 \le M_K\sum_{k\in\mathbb N_0^d\setminus\{0\}}|v_k|^2\notag\\
 &\le M_K\frac{\ell_*^2}{\pi^2}\int_K|\nabla v|^2\,\dd x
 \le\frac{M_K}{m_K}\frac{\ell_*^2}{\pi^2}\|\nabla v\|_\nu^2 .
 \label{eq:box-poincare}
\end{align}
By \eqref{eq:box-poincare}, $\|\nabla v\|_\nu$ is an equivalent Hilbert norm on centered
$H^1(K)$ and $v\mapsto-\int_K gv\,\dd\nu$ is bounded there.
The Riesz representation theorem and $\nu g=0$ give a unique centered $u$ with
\begin{equation}\label{eq:box-weak}
 \int_K\nabla u\cdot\nabla v\,\dd\nu=-\int_K gv\,\dd\nu
 \qquad(v\in H^1(K)).
\end{equation}
For $\psi\in H^1(K)$ we have $\psi/p_K\in H^1(K)$ because
$1/p_K\in W^{1,\infty}(K)$. Testing \eqref{eq:box-weak} with
$v=\psi/p_K$ and using $\nabla(1/p_K)=\nabla f/p_K$ yields
\[
 \int_K\nabla u\cdot\nabla\psi\,\dd x=-\int_K w\psi\,\dd x,
 \qquad w=g+\nabla f\cdot\nabla u\in L^2(K).
\]
For a normalized cosine mode $e_k$,
$\int_{\partial K}u\,\partial_{\boldsymbol n}e_k\,\dd S=0$
and $\Delta e_k=-|\xi_k|^2e_k$, so testing with $e_k$ gives
$-|\xi_k|^2u_k=w_k$.
Let $u^{(n)}$ retain the modes $|k|_\infty\le n$.
Orthogonality of the differentiated modes gives
\[
 \left\|\nabla^2\left(u^{(n)}-u^{(m)}\right)\right\|_{L^2(K)}^2
 =\sum_{m<|k|_\infty\le n}|\xi_k|^4|u_k|^2
 \le\sum_{|k|_\infty>m}|w_k|^2\longrightarrow0 .
\]
Thus $u^{(n)}\to u$ in $H^2(K)$ and $\Delta u=w$ in $L^2(K)$,
so $L_fu=g$.
On a face $S$ normal to $e_i$, the fundamental theorem of calculus
along the $i$-th coordinate and the Cauchy--Schwarz inequality give
\[
 \|v\|_{L^2(S)}^2\le 2\ell_i^{-1}\|v\|_{L^2(K)}^2
                +2\ell_i\|\partial_i v\|_{L^2(K)}^2 .
\]
This extends the face trace continuously from smooth functions to
$H^1(K)$. Applying it to $\partial_i u^{(n)}$ gives
$\partial_{\boldsymbol n}u=0$. Conversely, for any $H^2$ Neumann
function $u$, integration by parts gives \eqref{eq:box-weak} with
$g=L_fu$, since $\int_{\partial K}v p_K\partial_{\boldsymbol n}u\,\dd S=0$.
Taking $v=1$ gives $\nu g=0$, so the cosine approximation applies
to $u-\nu u$ and hence to $u$.

For $f$ of class $C^2$ near $K$, apply \eqref{eq:gradient-ibp}
to the cosine sums $u^{(n)}$, whose gradients are tangent to the
faces. Since $\nabla f,H_f$ are bounded on $K$, passing to the
$H^2$ limit in \eqref{eq:gradient-ibp} and using $L_fu=g$ from
\eqref{eq:poisson} gives
\begin{equation}\label{eq:bochner}
 \|g\|_\nu^2=\int_K\left(\left\|\nabla^2u\right\|_{\rm F}^2+
                    \nabla u^\top H_f\nabla u\right)\dd\nu .
\end{equation}

\textbf{Step 2. Variance and flux on convex subsets.}
Return to the potential in the lemma. Let $C\subset\X$ be compact
and convex with nonempty interior, and write $\nu_C=\pi(\cdot\mid C)$.
For $\psi\in C_c^\infty(\R^d)$ we show
\begin{equation}\label{eq:convex-variance}
 \operatorname{Var}_{\nu_C}(\psi)
 \le\int_C\nabla\psi^\top H_f^{-1}\nabla\psi\,\dd\nu_C .
\end{equation}
Take a compact convex neighborhood $D$ of $C$ inside $\X$ and a
box $K$ containing $D$ in its interior. Multiplication by a smooth
cutoff equal to one near $C$ lets us assume
$\operatorname{supp}\psi\subset\operatorname{int}D$.
The convex Lipschitz function
\[
 \bar f(x)=\sup_{y\in D}\left\{f(y)+\nabla f(y)^\top(x-y)\right\}
\]
equals $f$ on $D$ by convexity. For a smooth probability density
$\eta_\epsilon$ supported on $|x|\le\epsilon$, let
\[
 f_n=\left(\bar f+n\operatorname{dist}(\cdot,C)\right)*\eta_{n^{-2}},\qquad
 \nu_n(\dd x)=\frac{e^{-f_n(x)}\ind_K(x)\,\dd x}
                        {\int_K e^{-f_n(y)}\,\dd y}.
\]
The distance to $C$ is convex and $1$-Lipschitz. Thus $f_n$ is
smooth and convex, and
\[
\left\|f_n-\bar f-n\operatorname{dist}(\cdot,C)\right\|_\infty
\le \left(\sup_{y\in D}|\nabla f(y)|+n\right)n^{-2}.
\]
Dominated convergence on $K$ gives $\nu_n\to\nu_C$ in total
variation. On $\operatorname{supp}\nabla\psi$,
\[
 \nabla^2 f_n\succeq\nabla^2\left(\bar f*\eta_{n^{-2}}\right)
 \succeq (1-o(1))H_f ,
\]
since the middle matrix converges uniformly to $H_f$ there and
$H_f$ has a positive minimum eigenvalue on $D$.
Let $u_n$ solve \eqref{eq:poisson} for $f_n$ and
$g_n=\psi-\nu_n\psi$. Apply the Cauchy--Schwarz inequality in
\eqref{eq:box-weak} to $H_f^{1/2}\nabla u_n$ and
$H_f^{-1/2}\nabla\psi$ on $\operatorname{supp}\nabla\psi$.
Using $\nabla^2 f_n\succeq0$ on $K$ and \eqref{eq:bochner} gives
\begin{align*}
 \|g_n\|_{\nu_n}^4
 &=\left|\int_K\nabla u_n\cdot\nabla\psi\,\dd\nu_n\right|^2\\
 &\le (1+o(1))\int_K\nabla u_n^\top\nabla^2 f_n\nabla u_n\,\dd\nu_n
               \int_D\nabla\psi^\top H_f^{-1}\nabla\psi\,\dd\nu_n\\
 &\le (1+o(1))\|g_n\|_{\nu_n}^2
               \int_D\nabla\psi^\top H_f^{-1}\nabla\psi\,\dd\nu_n .
\end{align*}
Cancel $\|g_n\|_{\nu_n}^2$ when it is positive and let $n\to\infty$
to obtain \eqref{eq:convex-variance}.

Let $a=F-H$ and $a_C=a-\nu_C a$. By the Cauchy--Schwarz inequality
applied to $a_C$ and $\psi-\nu_C\psi$, and by \eqref{eq:convex-variance},
\[
 |\nu_C(a_C\psi)|\le\|a_C\|_{\nu_C}
        \left\|H_f^{-1/2}\nabla\psi\right\|_{\nu_C}.
\]
On the $L^2(\nu_C;\R^d)$ closure of these weighted gradients,
the Riesz representation theorem gives a vector $z_C$ representing
$H_f^{-1/2}\nabla\psi\mapsto-\nu_C(a_C\psi)$ with
$\|z_C\|_{\nu_C}\le\|a_C\|_{\nu_C}$.
Exhaust $\X$ by increasing compact convex sets $C_j$ with nonempty
interior, for instance $\{|x|\le j,\ \operatorname{dist}(x,\X^c)\ge1/j\}$
for large $j$ (distance to the empty set is infinite).
Let $a_j=a_{C_j}$ and $w_j=H_f^{-1/2}z_{C_j}$ on $C_j$, both zero
elsewhere. For every $\psi\in C_c^\infty(\R^d)$ the representation gives
\[
 -\int_\X w_j\cdot\nabla\psi\,\dd\pi
 =\pi(C_j)\nu_{C_j}(a_{C_j}\psi)=\int_\X a_j\psi\,\dd\pi .
\]
Since $\pi(C_j)\|z_{C_j}\|_{\nu_{C_j}}^2\le\|a_j\|_\pi^2$, we obtain
\begin{equation}\label{eq:flux-criterion}
 \operatorname{div}(p_\pi w_j)=p_\pi a_j\quad\text{on }\R^d,\qquad
 \int_\X w_j^\top H_f w_j\,\dd\pi\le\|a_j\|_\pi^2 ,
\end{equation}
where both products are extended by zero and the divergence is
distributional. Since $\pi a=0$, we have $\pi a_j=0$ and
\[
 \|a_j-a\|_\pi^2=\pi(C_j)|\nu_{C_j}a|^2+
 \int_{\X\setminus C_j}|a|^2\,\dd\pi\longrightarrow0 .
\]

\textbf{Step 3. Construction of the density and flux.}
Let $e_j=a_j-a$. Since $\pi e_j=0$ and $\|e_j\|_\pi\to0$,
\[
 c_j:=1+\int_\X(e_j)_+\,\dd\pi
 =1+\int_\X(e_j)_-\,\dd\pi
 \le 1+\|e_j\|_\pi\longrightarrow1 .
\]
Define
\[
 F_j=(F+(e_j)_+)/c_j,\qquad H_j=(H+(e_j)_-)/c_j .
\]
The two ratios integrate to one, $F_j-H_j=a_j/c_j$,
and $H_j\ge b/c_j$. For $0\le t\le1$ the density and flux,
extended by zero outside $\X$,
\[
 \rho_t=\left((1-t^2)F_j+t^2H_j\right)p_\pi,\qquad J_t=2t p_\pi w_j/c_j
\]
solve $\partial_t\rho_t+\operatorname{div}J_t=0$ on $\R^d$.
By $\rho_t\ge t^2bp_\pi/c_j$, $B\preceq S_B^2H_f$ from
\eqref{eq:S} and \eqref{eq:flux-criterion},
\begin{equation}\label{eq:action}
 \int_0^1\int_\X\frac{J_t^\top B J_t}{\rho_t}\dd x\,\dd t
 \le\frac4{bc_j}\int_\X w_j^\top B w_j\,\dd\pi
 \le\frac{4S_B^2}{bc_j}\|a_j\|_\pi^2 .
\end{equation}
The quotient is set to zero where both fields vanish.

\textbf{Step 4. Regularization and construction of couplings.}
For fixed $j$ use the smoothing densities of Step~2 and let $\gamma_d$
be the density of $\mathcal{N}(0,I_d)$. Set
\[
 \rho_t^\epsilon=(1-\epsilon)\rho_t*\eta_\epsilon+\epsilon\gamma_d,
 \qquad J_t^\epsilon=(1-\epsilon)J_t*\eta_\epsilon .
\]
For small $\epsilon>0$, $v_t^\epsilon=J_t^\epsilon/\rho_t^\epsilon$
is smooth with support in a fixed compact subset of $\X$.
Its flow $\Psi_t$ from time zero fixes points outside $\X$ and
maps $\X$ onto itself. Differentiating the determinant and using
the smoothed continuity equation gives
\[
 \frac{\dd}{\dd t}\left[\rho_t^\epsilon(\Psi_t)\det D\Psi_t\right]
 =\left(\partial_t\rho_t^\epsilon+\operatorname{div}J_t^\epsilon\right)(\Psi_t)
    \det D\Psi_t=0 .
\]
Thus $(\Psi_t)_\#(\rho_0^\epsilon\,\dd x)=\rho_t^\epsilon\,\dd x$.
Let $\lambda_{j,\epsilon}=(\mathrm{id},\Psi_1)_\#(\rho_0^\epsilon\,\dd x)$
and extend $c_B=d_B^2$ by zero outside $\X^2$. The Cauchy--Schwarz
inequality along $t\mapsto\Psi_t(x)$, followed by this change of
variables, gives
\[
 \int_{\R^{2d}}c_B\,\dd\lambda_{j,\epsilon}
 \le\int_0^1\int_\X
 \frac{(J_t^\epsilon)^\top B J_t^\epsilon}{\rho_t^\epsilon}
 \,\dd x\,\dd t .
\]
On the support of $J_t(y)$ we have
$B(x)\preceq(1+o(1))B(y)$ uniformly for $|x-y|\le\epsilon$
by compactness. The weighted Cauchy--Schwarz inequality gives
\[
 \frac{J_t^\epsilon(x)^\top B(x) J_t^\epsilon(x)}{\rho_t^\epsilon(x)}
 \le(1+o(1))\int_\X\eta_\epsilon(x-y)
       \frac{J_t(y)^\top B(y)J_t(y)}{\rho_t(y)}\,\dd y .
\]
Integrate in $x,t$ and use \eqref{eq:action}. Since convolution
approximates each endpoint in $L^1(\R^d)$, we can choose
$\epsilon_j$ such that $\lambda_j=\lambda_{j,\epsilon_j}$
satisfies
\begin{equation}\label{eq:approx-coupling}
 \int_{\R^{2d}}c_B\,\dd\lambda_j\le
 \frac{4S_B^2}{bc_j}\|a_j\|_\pi^2+\frac1j,\qquad
 \sum_{t\in\{0,1\}}\left\|\rho_t^{\epsilon_j}-\rho_t\right\|_{L^1(\R^d)}
 \le\frac1j .
\end{equation}
By the definitions of $F_j,H_j$ and $c_j$,
\[
 \|F_j-F\|_{L^1(\pi)}+\|H_j-H\|_{L^1(\pi)}
 \le 4(c_j-1)/c_j\longrightarrow0 .
\]
Hence \eqref{eq:approx-coupling} gives total variation convergence
of the marginals to $F\pi,H\pi$.

\textbf{Step 5. Passage to the limit.}
The marginals $\mu_j,\nu_j$ are tight by total variation convergence.
Since $\lambda_j((K_1\times K_2)^c)\le\mu_j(K_1^c)+\nu_j(K_2^c)$
for compact $K_1,K_2$, Prokhorov's theorem gives a subsequence
converging weakly to some $\lambda\in\Pi(F\pi,H\pi)$
\cite[discussion preceding Lemma~4.3 and Lemma~4.4]{Villani}.
On every closed ball $K\subset\X$, straight segments give
\[
d_B(x,y)\le\left(\sup_{z\in K}\|B(z)\|_{\rm op}\right)^{1/2}|x-y|,\qquad\text{for $x,y\in K$.}
\]
Thus $d_B^2$
is continuous on $\X^2$ by the triangle inequality, and its
nonnegative extension by zero is lower semicontinuous on $\R^{2d}$.
Along this subsequence, \cite[Lemma~4.3]{Villani} and
\eqref{eq:approx-coupling} give
\[
 \mathcal W_{2,B}^2(F\pi,H\pi)
 \le\int_{\R^{2d}} c_B\,\dd\lambda
 \le\liminf_{j\rightarrow\infty}\int_{\R^{2d}} c_B\,\dd\lambda_j
 \le\frac{4S_B^2}{b}\|F-H\|_\pi^2 ,
\]
since $a_j\to F-H$ in $L^2(\pi)$ and $c_j\to1$.
\end{proof}

For $H=1$, couple the common part of $F\pi$ and $\pi$ identically
and the residuals independently. Applying
$|x-y|^2\le2|x|^2+2|y|^2$ and the Cauchy--Schwarz inequality gives
\begin{equation}\label{eq:fourth}
 \WE^2(F\pi,\pi)
 \le2\int_{\X}|x|^2|F-1|\dd\pi
 \le2\left(\E_\pi[|X|^4]\right)^{1/2}\|F-1\|_\pi .
\end{equation}
The fourth moment is finite by Lemma~\ref{le:coercivity} since
$H_f\succ0$ implies convexity of $f$.

\subsection{Contraction of the exact dynamics and a lower bound}\label{app:kinetic}

The following estimate applies to both exact and grid flights.
Suppose that the flights and the updates \eqref{eq:ou} separately
preserve a phase law $\widehat\nu$ with position marginal $\nu$.
For $r,h>0$ let $\beta=e^{-h/(2r)}$, $L=\lceil3r/h\rceil$ and $T=Lh$.
Let $P$ draw the conditional momentum under $\widehat\nu$, refresh
at $jh$ for $1\le j<L$ and return the position at the independent
time $\tau$ in \eqref{eq:time}. Since a refreshment fixes the position,
the value at $\tau=jh$ is unambiguous.

\begin{lemma}[Contraction by time averaging]\label{le:time}
Start the phase process from $\widehat\nu$ and run it through $T$.
Suppose there are constants $B_0\ge0$ and $D\ge1$ such that for
each $a$ in a dense subset of the centered space $L^2_0(\nu)$
there exist $W,Y\in L^2(\widehat\nu)$ with
\begin{equation}\label{eq:test}
 \E[W\mid x]=0,\quad \E[Y\mid x]=a(x),\quad
 \|W\|_{\widehat\nu}\le B_0 r\|a\|_\nu,\quad
 \|Y\|_{\widehat\nu}\le D\|a\|_\nu .
\end{equation}
Assume $W$ is linear in momentum and let $\psi(u)=1-u/T$.
On each clock interval $[s,t]$ assume that almost surely
\begin{equation}\label{eq:time-interval}
 \psi(t)W_{t-}-\psi(s)W_s
 =\int_s^t\left(\psi'(u)W_u+\psi(u)Y_u\right)\,\dd u ,
\end{equation}
where $W_s$ and $W_{t-}$ are evaluated at the phase states just
after any refreshment at $s$ and just before any refreshment at $t$,
respectively.
Then
\begin{equation}\label{eq:gap}
 \|Pa\|_\nu\le\theta\|a\|_\nu\quad(\nu a=0),\qquad
 \theta=\sqrt{1-[8(D+B_0)^2]^{-1}} .
\end{equation}
\end{lemma}
\begin{proof}
Fix $a$ in the dense subset and let $g=Pa$,
$\Delta_t=g(x_0)-a(x_t)$ and $D_t=\E[|\Delta_t|^2]$.
The phase law at each deterministic time, including both sides of
each refreshment, is $\widehat\nu$. Since
$g(x_0)=\E[a(x_\tau)\mid x_0]$, the conditional variance identity
and \eqref{eq:time} give
\begin{equation}\label{eq:time-error}
 \mathcal E:=\|a\|_\nu^2-\|Pa\|_\nu^2
 =\E\left[|\Delta_\tau|^2\right]
 =\frac1{2T}\int_0^T D_t\,\dd t+\frac1{2L}\sum_{j=1}^L D_{jh}.
\end{equation}
Summing \eqref{eq:time-interval} over $[(j-1)h,jh]$ for $1\le j\le L$
with $W_T=W_{T-}$ gives
\begin{equation}\label{eq:time-jumps}
 \int_0^T\psi(t)Y_t\,\dd t
 =\psi(T)W_T-\psi(0)W_0+\frac1T\int_0^T W_t\,\dd t
 +\sum_{j=1}^{L-1}\psi(jh)\left(W_{jh-}-W_{jh}\right).
\end{equation}
Let $g_0=g(x_0)$ and let $\mathcal F_{jh-}$ denote the history
just before the refreshment at $jh$. Since the phase law is
$\widehat\nu$ at each $t\in[0,T]$, the Cauchy--Schwarz inequality
and \eqref{eq:test} give
\begin{equation}\label{eq:time-moments}
\begin{aligned}
 \E\left[|g_0 W_t|\right]&\le\|g\|_\nu\|W\|_{\widehat\nu}
              \le B_0 r\|g\|_\nu\|a\|_\nu,\\
 \E\left[|g_0 Y_t|\right]&\le\|g\|_\nu\|Y\|_{\widehat\nu}
              \le D\|g\|_\nu\|a\|_\nu .
\end{aligned}
\end{equation}
The first estimate also holds for $W_{jh-}$. Since $\psi(T)=0$
and $\E[g_0W_0]=\E[g_0\E[W_0\mid x_0]]=0$, multiplying
\eqref{eq:time-jumps} by $g_0/T$ and taking expectations gives
\begin{equation}\label{eq:time-products}
 \frac1T\E\left[g_0\int_0^T\psi(t)Y_t\,\dd t\right]
 =\frac1{T^2}\E\left[g_0\int_0^T W_t\,\dd t\right]
 +\frac1T\sum_{j=1}^{L-1}\psi(jh)
      \E\left[g_0\left(W_{jh-}-W_{jh}\right)\right].
\end{equation}
By linearity of $W$ in momentum and independence of the centered
innovation in \eqref{eq:ou}, for $1\le j<L$,
\[
 \E\left[g_0\left(W_{jh-}-W_{jh}\right)\right]
 =\E\left[g_0\left(W_{jh-}-\E[W_{jh}\mid\mathcal F_{jh-}]\right)\right]
 =(1-\beta)\E\left[g_0W_{jh-}\right].
\]
Substituting this jump expectation into \eqref{eq:time-products}
and applying Fubini's theorem by \eqref{eq:time-moments} yields
\begin{align}
 \frac1T\int_0^T\psi(t)\E\left[g\left(x_0\right)Y_t\right]\dd t
 =\frac1{T^2}\int_0^T\E[g(x_0)W_t]\dd t
 +\frac{1-\beta}T
       \sum_{j=1}^{L-1}\psi(jh)\E[g(x_0)W_{jh-}].\label{eq:average}
\end{align}
By \eqref{eq:test}, $\E[a(x_t)W_t]=0$ and
$\E[a(x_t)Y_t]=\|a\|_\nu^2$. Thus the Cauchy--Schwarz inequality gives
\begin{equation}\label{eq:time-obs}
\begin{aligned}
 \left|\E[g(x_0)W_t]\right|
 &=\left|\E[\Delta_t W_t]\right|
 \le B_0r\sqrt{D_t}\,\|a\|_\nu,\\
 \left|\E[g(x_0)Y_t]-\|a\|_\nu^2\right|
 &=\left|\E[\Delta_t Y_t]\right|
 \le D\sqrt{D_t}\,\|a\|_\nu .
\end{aligned}
\end{equation}
The first bound also holds for $W_{jh-}$ since $x_{jh-}=x_{jh}$.
A second application of the Cauchy--Schwarz inequality and
\eqref{eq:time-error} gives
\[
 \max\left\{\frac1T\int_0^T\sqrt{D_t}\,\dd t,
             \frac1L\sum_{j=1}^L\sqrt{D_{jh}}\right\}
 \le\sqrt{2\mathcal E}.
\]
Since $0\le\psi\le1$ and $T^{-1}\int_0^T\psi(t)\,\dd t=1/2$,
substituting \eqref{eq:time-obs} and the pre-refreshment bound
into \eqref{eq:average} yields
\begin{align*}
 \frac12\|a\|_\nu^2
 &\le \left(D+\frac{B_0r}{T}\right)
       \frac{\|a\|_\nu}{T}\int_0^T\sqrt{D_t}\,\dd t
   +\frac{B_0r(1-\beta)}{T}\|a\|_\nu\sum_{j=1}^{L-1}\sqrt{D_{jh}}\\
 &\le \left(D+\frac{B_0r}{T}+\frac{B_0r(1-\beta)}h\right)
       \sqrt{2\mathcal E}\,\|a\|_\nu
 \le (D+B_0)\sqrt{2\mathcal E}\,\|a\|_\nu .
\end{align*}
Here $T=Lh\ge3r$ and $1-\beta=1-e^{-h/(2r)}\le h/(2r)$.
By \eqref{eq:time-error} it follows that
\[
\|a\|_\nu^2-\|Pa\|_\nu^2\ge\|a\|_\nu^2/[8(D+B_0)^2].
\]
Jensen's inequality and invariance give $\|Pv\|_\nu\le\|v\|_\nu$
for $v\in L^2(\nu)$, so \eqref{eq:gap} follows by density.
\end{proof}

\begin{proof}[Proof of Theorem~\ref{th:exact}]
\phantomsection\label{proof:exact}

\textbf{Step 1. Hamiltonian test fields.}
By Lemma~\ref{le:proper}, the energy sublevels are compact and
the cutoffs in \eqref{eq:cutoffs} exist.

For $u\in C_c^\infty(\X)$ let
\[
 w=G^{-1}\nabla u,\qquad a=\mathcal Lu
   =\operatorname{div} w-\nabla f\cdot w .
\]
Choose a smooth bounded domain $\Omega$ with
$\operatorname{supp}u\subset\Omega$, $\overline\Omega\subset\X$, and outward
normal $\boldsymbol n$.
Since $p_\pi a=\operatorname{div}(p_\pi w)$,
\[
\pi a=\int_{\partial\Omega}p_\pi w^\top\boldsymbol n\,\dd S=0.
\]
The boundary term in \eqref{eq:vector} also vanishes since
$w=0$ near $\partial\Omega$.
Differentiating $Gw=\nabla u$ and using
$\partial_jG_{ik}=\partial_kG_{ij}$ yields
\[
 GDw=\nabla^2u-D_wG,\qquad
 C=G^{1/2}DwG^{-1/2}
   =G^{-1/2}\left(\nabla^2u-D_wG\right)G^{-1/2}=C^\top .
\]
Thus $\operatorname{tr}((Dw)^2)=\|C\|_{\rm F}^2$ and
\eqref{eq:vector} becomes
\begin{equation}\label{eq:coercive}
 \int_\X\left(\|C\|_{\rm F}^2+w^\top H_f w\right)\dd\pi
 =\|a\|_\pi^2 .
\end{equation}

Use $W=p^\top w$ and $Y=\mathcal A W$. Given $x$, write
$p=G^{1/2}\xi$ with $\xi\sim \mathcal{N}(0,I_d)$. Direct substitution
in \eqref{eq:hamflow} gives
\[
 Y=a+\xi^\top J\xi-\operatorname{tr}J,\qquad
 J=C+\frac12G^{-1/2}(D_wG)G^{-1/2}.
\]
Indeed $p^\top Dw\,v=\xi^\top C\xi$ and
$\operatorname{tr}C=\operatorname{div}w$. Hence
$\E[W\mid x]=0$ and $\E[Y\mid x]=a(x)$.
Applying \eqref{eq:gaussian-quadratic} conditionally on $x$ and
using \eqref{eq:variation} and \eqref{eq:coercive} gives
\begin{align*}
 \|J\|_\pi&\le\|C\|_\pi+\frac12\Lambda\left\|H_f^{1/2}w\right\|_\pi
             \le (1+\Lambda/2)\|a\|_\pi,\\
 \|W\|_{\widehat\pi}^2&=\left\|G^{1/2}w\right\|_\pi^2\le m^{-1}\|a\|_\pi^2,\\
 \|Y\|_{\widehat\pi}^2&=\|a\|_\pi^2+2\|J\|_\pi^2\le D^2\|a\|_\pi^2 .
\end{align*}
The last two bounds use \eqref{eq:lowercurv} and \eqref{eq:directD}.

We verify the density requirement of Lemma~\ref{le:time}.
If $b\in L^2(\pi)$ is orthogonal to all $\mathcal Lu$, then for
$A=e^{-f}G^{-1}$,
\[
 0=Z\langle b,\mathcal Lu\rangle_\pi
 =\int_\X b\,\operatorname{div}(A\nabla u)\,\dd x
 \qquad(u\in C_c^\infty(\X)).
\]
Thus $\operatorname{div}(A\nabla b)=0$ in distributions.
To justify local testing, fix bounded open balls $B,B'$ with
$\overline B\subset B'$ and $\overline{B'}\subset\X$, and
let $b_\epsilon=b*\varrho_\epsilon$, where
$\varrho_\epsilon(z)=\epsilon^{-d}\varrho_1(z/\epsilon)$ is a smooth probability
density supported in $|z|\le\epsilon<\operatorname{dist}(B,\partial B')$.
For $x\in B$ the $i$-th component of
$\mathfrak R_\epsilon=A\nabla b_\epsilon-(A\nabla b)*\varrho_\epsilon$ is
\[
 \sum_{j=1}^d\int_\X b(y)\left[(A_{ij}(x)-A_{ij}(y))
       \partial_j\varrho_\epsilon(x-y)
       +(\partial_j A_{ij})(y)\varrho_\epsilon(x-y)\right]\dd y .
\]
By the mean value theorem on $B'$ and Young's convolution inequality,
\[
 \|\mathfrak R_\epsilon\|_{L^2(B)}
 \le C_{B'}\|b\|_{L^2(B')}
 \left(1+\int_{\R^d}|z|\,|\nabla\varrho_1(z)|\,\dd z\right).
\]
For $\zeta\in C_c^\infty(B)$ test
$\operatorname{div}(A\nabla b_\epsilon-\mathfrak R_\epsilon)=0$ with $\zeta^2b_\epsilon$.
Then
\[
 \int_B\zeta^2\nabla b_\epsilon^\top A\nabla b_\epsilon\,\dd x
 =\int_B\left[\zeta^2\mathfrak R_\epsilon\cdot\nabla b_\epsilon
 -2\zeta b_\epsilon(A\nabla b_\epsilon-\mathfrak R_\epsilon)\cdot\nabla\zeta\right]\,\dd x .
\]
Using $c_B I_d\preceq A\preceq C_B I_d$ on $B$ and
$2uv\le t u^2+v^2/t$ with $t>0$ small gives
\[
 \int_B\zeta^2|\nabla b_\epsilon|^2\dd x
 \le C_\zeta\int_{\operatorname{supp}\zeta}
                  \left(|b_\epsilon|^2+|\mathfrak R_\epsilon|^2\right)\dd x
 \le C_{\zeta,B'}\|b\|_{L^2(B')}^2 .
\]
On each smaller ball where $\zeta=1$, weak compactness in $L^2$
and $b_\epsilon\to b$ in $L^2(B)$ identify a weak subsequential limit
of $\nabla b_\epsilon$ with $\nabla b$. Hence $b\in H^1_{\rm loc}(\X)$.
Since $\chi_j^2 b$ has compact support in $\X$, approximation
in $H^1$ by smooth functions supported in a common compact subset
of $\X$ allows us to test $\operatorname{div}(A\nabla b)=0$
with $\chi_j^2 b$. Using $A=e^{-f}G^{-1}$ and dividing by $Z$ gives
\begin{align*}
 I_j:=\int_\X\chi_j^2\nabla b^\top G^{-1}\nabla b\,\dd\pi
 =-2\int_\X\chi_j b\,\nabla b^\top G^{-1}\nabla\chi_j\,\dd\pi
 \le 2I_j^{1/2}
 \left(\int_\X b^2\nabla\chi_j^\top G^{-1}\nabla\chi_j\,\dd\pi\right)^{1/2},
\end{align*}
by the Cauchy--Schwarz inequality. Hence, by \eqref{eq:cutoffs},
\[
 I_j\le 4\|b\|_\pi^2\sup_{x\in\X}
 \left(\nabla\chi_j(x)^\top (G(x))^{-1}\nabla\chi_j(x)\right)\longrightarrow0 .
\]
Since $\chi_j\to1$ pointwise, Fatou's lemma gives
\[
\int_\X\nabla b^\top G^{-1}\nabla b\,\dd\pi\le\liminf_{j\to\infty}I_j=0.
\]
Thus $\nabla b=0$ almost everywhere and $b$ is constant by connectedness
of $\X$. The range of $\mathcal L$ on $C_c^\infty(\X)$ is therefore
dense in centered $L^2(\pi)$.

\textbf{Step 2. Exact flights.}
Step~1 gives \eqref{eq:test} with $B_0=1$ since $r=1/\sqrt m$.
On a clock interval $[s,t]$, \eqref{eq:hamflow} and $Y=\mathcal A W$
give
\[
 \frac{\dd}{\dd u}\left(\psi(u)W_u\right)
 =\psi'(u)W_u+\psi(u)Y_u,\qquad s<u<t .
\]
Integration from the post-refreshment state at $s$ to the
pre-refreshment state at $t$ gives \eqref{eq:time-interval}.

By the invariance established after \eqref{eq:ou}, $\pi P=\pi$.
Together with $P1=1$, this implies that the adjoint $P^*$ fixes constants
and preserves $L^2_0(\pi)$. By Lemma~\ref{le:time} with $B_0=1$,
for $g\in L^2_0(\pi)$,
\begin{equation}\label{eq:adjoint-gap}
 \|P^*g\|_\pi
 =\sup_{a\in L^2_0(\pi),\|a\|_\pi=1}
       |\langle g,Pa\rangle_\pi|
 \le\theta\|g\|_\pi .
\end{equation}
Testing against bounded functions gives
$\dd(\mu P^n)/\dd\pi=(P^*)^n F$. Since $\pi(F-1)=0$, iterating
\eqref{eq:adjoint-gap} gives
\[
 \mathcal E_\pi(\mu P^n)
 =\left\|(P^*)^n(F-1)\right\|_\pi\le\theta^n\|F-1\|_\pi .
\]
This proves \eqref{eq:exact} in part~\ref{it:exact-flights}.

For part~\ref{it:exact-cost}, \eqref{eq:time} gives $0<\tau\le Lh$
almost surely. Since \eqref{eq:ou} refreshes the momentum at times
$jh<\tau$, each iteration uses $\lceil\tau/h\rceil\le L$ Hamiltonian
intervals. With $L=\lceil3r/h\rceil$ and $0<h\le r$, the elapsed
time satisfies $\tau\le Lh\le3r+h\le4r=4/\sqrt m$.

\textbf{Step 3. Diffusion and splitting limit.}
To prove part~\ref{it:exact-diffusion}, we first establish global existence
for \eqref{eq:sde} and invariance of $\widehat\pi$ for every $\gamma>0$.

\emph{Nonexplosion.}
Let $\mathcal Z=\X\times\R^d$ and write $Z_t=(X_t,P_t)$ for the
solution of \eqref{eq:sde} starting at $z=(x,p)\in\mathcal Z$.
Let $b_H=(\nabla_p\mathcal H,-\nabla_x\mathcal H)$ and
\[
 b(z)=b_H(z)-(0,\gamma p),\qquad
 \Sigma(z)=\sqrt{2\gamma}\begin{pmatrix}0\\(G(x))^{1/2}\end{pmatrix} .
\]
By Assumption~\ref{ass:basic}, $b$ and $\Sigma$ are
locally Lipschitz on $\mathcal Z$. Thus there is a unique strong
solution up to exit from compact subsets of $\mathcal Z$.
Let $E=1+\mathcal H-\min_{z\in\mathcal Z}\mathcal H(z)$,
$K_N=\{z\in\mathcal Z:E(z)\le N\}$ and
$\tau_N=\inf\{u\ge0:E(Z_u)\ge N\}$ for $N>E(z)$.
The sets $K_N$ are compact by Lemma~\ref{le:proper}.
Since $b_H\cdot\nabla E=0$ and $\nabla_p^2 E=G^{-1}$,
It\^o's formula applied to \eqref{eq:sde} gives
\begin{equation}\label{eq:stopped-energy}
 \dd E(Z_u)=\gamma\left(d-P_u^\top \left(G(X_u)\right)^{-1}P_u\right)\dd u
          +\sqrt{2\gamma}\,P_u^\top\left(G(X_u)\right)^{-1/2}\dd B_u .
\end{equation}
The stochastic integral stopped at $\tau_N$ is a square-integrable
martingale since
\[
 2\gamma\,\E_z\!\left[\int_0^{t\wedge\tau_N}
       P_u^\top\left(G(X_u)\right)^{-1}P_u\,\dd u\right]
 \le 2\gamma t\sup_{(x,p)\in K_N}p^\top (G(x))^{-1}p<\infty .
\]
Integrating \eqref{eq:stopped-energy} up to
$t\wedge\tau_N$ and using $E(Z_{\tau_N})=N$ on $\{\tau_N\le t\}$ gives
\begin{align}
 N\Prob_z(\tau_N\le t)
 &\le \E_z\left[E(Z_{t\wedge\tau_N})\right]\notag\\
 &= E(z)+\gamma d\,\E_z[t\wedge\tau_N]
 -\gamma\E_z\left[\int_0^{t\wedge\tau_N}P_u^\top\left(G(X_u)\right)^{-1}P_u\,\dd u\right]
 \notag\\
 &\le E(z)+\gamma dt .\label{eq:exit-energy}
\end{align}
Letting $N\to\infty$ in \eqref{eq:exit-energy} proves nonexplosion.

\emph{Coupling the splitting steps to the diffusion.}
Fix $t>0$, $s=t/n\le1$ and write $\Phi_s(y)=(x',p')$ for the
Hamiltonian flow from $y=(x,p)$. Let
\[
 d_s(y)=\frac{(x',e^{-\gamma s}p')-y}{s},\qquad
 A_s(y)=\sqrt{\frac{1-e^{-2\gamma s}}s}
       \begin{pmatrix}0\\\left(G(x')\right)^{1/2}\end{pmatrix}.
\]
Set $\widetilde Z_0=z$ and for $0\le k<n$, $0\le u\le s$ use
\begin{equation}\label{eq:split-map}
 \widetilde Z_{ks+u}=\widetilde Z_{ks}+u d_s(\widetilde Z_{ks})
     +A_s(\widetilde Z_{ks})(B_{ks+u}-B_{ks}).
\end{equation}
At $u=s$ this has the law of one Hamiltonian step followed by
\eqref{eq:ou} with $h=s$ and $\beta=e^{-\gamma s}$, since the Gaussian momentum noise has
conditional covariance $(1-e^{-2\gamma s})G(x')$.
The interpolated positions remain in $\X$ by convexity.
Write $\bar Z_k=\widetilde Z_{ks}$.
Energy conservation gives $\Phi_u(K_{2N})\subseteq K_{2N}$.
For $y\in K_{2N}$, boundedness and local Lipschitz continuity
of $b_H$ give $|\Phi_u(y)-y|\le C_Nu$ and
\[
 |\Phi_s(y)-y-sb_H(y)|\le
 \int_0^s |b_H(\Phi_u(y))-b_H(y)|\,\dd u\le C_Ns^2 .
\]
Using $e^{-\gamma s}=1-\gamma s+\mathcal O(s^2)$,
$\sqrt{(1-e^{-2\gamma s})/s}=\sqrt{2\gamma}+\mathcal O(s)$ and
local Lipschitz continuity of $G^{1/2}$, we obtain
\begin{equation}\label{eq:split-consistency}
 \sup_{y\in K_{2N}}\left(|d_s(y)-b(y)|+
                \|A_s(y)-\Sigma(y)\|_{\rm F}\right)\le C_N s
 \qquad(0<s\le1).
\end{equation}

Let $\zeta$ be the first exit of either path from
$\operatorname{int}K_{2N}$, with $\zeta=\infty$ if neither exits by $t$.
Write $\ell(v)=s\lfloor v/s\rfloor$.
For $0\le v<t$, let $l=\ell(v)$ and $Y=\widetilde Z_l$.
Replacing $\{v<\zeta\}$ by the larger event $\{l<\zeta\}$ before
conditioning at $l$ gives, by \eqref{eq:split-map} and \eqref{eq:split-consistency},
\begin{align}
 \E_z\!\left[\ind_{\{v<\zeta\}}\left|\widetilde Z_v-Y\right|^2\right]
 \le\E_z\!\left[\ind_{\{l<\zeta\}}\left((v-l)^2|d_s(Y)|^2+
             (v-l)\|A_s(Y)\|_{\rm F}^2\right)\right]\le C_Ns .
 \label{eq:split-increment}
\end{align}
Write $\Delta d_s(v):=d_s(\widetilde Z_{\ell(v)})-b(Z_v)$ and
$\Delta A_s(v):=A_s(\widetilde Z_{\ell(v)})-\Sigma(Z_v)$.
On $\{v<\zeta\}$, \eqref{eq:split-consistency} and Lipschitz continuity
of $b,\Sigma$ on $K_{2N}$ give
\begin{equation}\label{eq:split-coefficient}
 |\Delta d_s(v)|+\|\Delta A_s(v)\|_{\rm F}
 \le C_N\left(s+\left|\widetilde Z_v-\widetilde Z_{\ell(v)}\right|
                   +\left|\widetilde Z_v-Z_v\right|\right).
\end{equation}
Subtracting \eqref{eq:sde} from the sum of \eqref{eq:split-map}
over the successive intervals gives
\begin{equation}\label{eq:split-difference}
 e_u:=\widetilde Z_{u\wedge\zeta}-Z_{u\wedge\zeta}
 =\int_0^{u\wedge\zeta}\Delta d_s(v)\,\dd v+
  \int_0^{u\wedge\zeta}\Delta A_s(v)\,\dd B_v .
\end{equation}
Applying the Cauchy--Schwarz inequality, Doob's $L^2$ maximal
inequality and It\^o's isometry to \eqref{eq:split-difference},
then using \eqref{eq:split-coefficient} and \eqref{eq:split-increment},
we obtain for $0\le u\le t$
\begin{align*}
 D_e(u):=\E_z\left[\sup_{0\le v\le u}|e_v|^2\right]
 &\le C_t\int_0^u\E_z\!\left[\ind_{\{v<\zeta\}}\left(
 |\Delta d_s(v)|^2+\|\Delta A_s(v)\|_{\rm F}^2\right)\right]\dd v\\
 &\le C_{N,t}\int_0^u(s+D_e(v))\,\dd v .
\end{align*}
Gr\"onwall's inequality gives $D_e(t)\le C_{N,t}s$.
If $\tau_N>t$ and $\zeta\le t$, the stopped paths differ by at least
$d_N=\operatorname{dist}\left(K_N,\R^{2d}\setminus\operatorname{int}K_{2N}\right)>0$.
By \eqref{eq:exit-energy} and Markov's inequality,
\begin{equation}\label{eq:split-localization}
 \Prob_z\left(\sup_{0\le v\le t}\left|\widetilde Z_v-Z_v\right|>\eps\right)
 \le\frac{E(z)+\gamma dt}{N}+
       \frac{C_{N,t}s}{\min\{\eps,d_N\}^2}.
\end{equation}
Let $n\to\infty$ and then $N\to\infty$. This proves uniform
convergence in probability. If $0\le k_n<n$ and $k_ns\to v$,
path continuity gives $\bar Z_{k_n}\to Z_v$ in probability.
Continuity of the Hamiltonian flow at time zero then yields
\begin{equation}\label{eq:split-before}
 \Phi_s(\bar Z_{k_n})\longrightarrow Z_v
 \quad\text{in probability under }\Prob_z .
\end{equation}

Let $\mathsf P_t$ denote the phase semigroup of \eqref{eq:sde}.
Each splitting step preserves $\widehat\pi$. For $\varphi\in C_b(\mathcal Z)$,
\eqref{eq:split-localization} implies $\E_z\left[\varphi(\bar Z_n)\right]\to
\mathsf P_t\varphi(z)$. The dominated convergence theorem gives
\begin{equation}\label{eq:phase-invariance}
 \int_{\mathcal Z}\mathsf P_t\varphi\,\dd\widehat\pi
 =\lim_{n\to\infty}\int_{\mathcal Z}\E_z\left[\varphi(\bar Z_n)\right]\,\dd\widehat\pi(z)
 =\int_{\mathcal Z}\varphi\,\dd\widehat\pi .
\end{equation}
Since bounded continuous functions determine probability measures,
$\widehat\pi\mathsf P_t=\widehat\pi$.

\textbf{Step 4. Dissipation in momentum.}
Write $\langle\cdot,\cdot\rangle$ and $\|\cdot\|$ for the inner
product and norm on $\mathsf H=L^2(\widehat\pi)$. For $g\in\mathsf H$,
Jensen's inequality for the transition law and invariance
from \eqref{eq:phase-invariance} give
\begin{equation}\label{eq:phase-contraction}
 \|\mathsf P_tg\|^2
 =\int_{\mathcal Z}|\E_z[g(Z_t)]|^2\,\dd\widehat\pi(z)
 \le\int_{\mathcal Z}\mathsf P_t(|g|^2)\,\dd\widehat\pi
 =\|g\|^2 .
\end{equation}
For its adjoint $\mathsf P_t^*$, \eqref{eq:phase-contraction} gives
\[
 \|\mathsf P_t^*g\|
 =\sup_{a\in\mathsf H,\|a\|=1}|\langle g,\mathsf P_ta\rangle|
 \le\|g\|,\qquad
 \langle\mathsf P_t^*g,1\rangle=\langle g,\mathsf P_t1\rangle
 =\langle g,1\rangle .
\]
For $\varphi\in C_b(\mathcal Z)$, path continuity and the dominated
convergence theorem give $\|\mathsf P_t\varphi-\varphi\|\to0$ as
$t\downarrow0$. By \eqref{eq:phase-contraction},
\[
 \|\mathsf P_tg-g\|\le2\|g-\varphi\|+\|\mathsf P_t\varphi-\varphi\|,
\]
so density gives strong continuity at zero on $\mathsf H$.
Let $\Pi_x$ denote conditional expectation over momentum. For
centered $h_0\in\mathsf H$ let
\[
 h_t=\mathsf P_t^*h_0,\qquad a_t=\Pi_x h_t,\qquad b_t=h_t-a_t .
\]
By contraction of the adjoint,
\[
 \|h_t-h_0\|^2=\|h_t\|^2+\|h_0\|^2-2\langle h_0,\mathsf P_t h_0\rangle
 \le2\langle h_0,h_0-\mathsf P_t h_0\rangle\longrightarrow0 .
\]
The semigroup property gives strong continuity at every time.
We claim that for $0\le u\le t$,
\begin{equation}\label{eq:diss}
 \|h_t\|^2+2\gamma\int_u^t\|b_v\|^2\dd v\le\|h_u\|^2 .
\end{equation}

It suffices to prove \eqref{eq:diss} for $u=0$, since
$h_{u+v}=\mathsf P_v^*h_u$. Let $s=t/n$ and let $U_s h=h\circ\Phi_{-s}$
be the Hamiltonian update on densities. Invariance under $\Phi_s$
gives
\begin{equation}\label{eq:ham-isometry}
 \|U_sh\|^2=\int_{\mathcal Z}|h(\Phi_{-s}(z))|^2\,\dd\widehat\pi(z)
 =\|h\|^2.
\end{equation}
Condition on $x$ and write $\xi=G(x)^{-1/2}p$. In these coordinates
\eqref{eq:ou} acts by $R_sg(\xi)=\E[g(\xi')\mid\xi]$ with
$\xi'=\beta\xi+\sqrt{1-\beta^2}\,\zeta$, $\beta=e^{-\gamma s}$,
and $\xi,\zeta$ independent with law $\Gamma_d=\mathcal N(0,I_d)$.
The Gaussian pair $(\xi,\xi')$ is exchangeable (equal marginals
and cross-covariance $\beta I_d$), so $R_s$ is self-adjoint.
Let $\mathcal P_k$ be the polynomials in $\xi$ of degree at most $k$.
For $k\ge1$ and $g\in\mathcal P_k$, the formula for $\xi'$ gives
$R_sg-\beta^k g\in\mathcal P_{k-1}$. By self-adjointness,
$R_s$ preserves $\mathcal P_k\ominus\mathcal P_{k-1}$, so
$R_sg=\beta^k g$ on this subspace.

By \cite[Theorem~11.22]{ODonnell} with $n=d$ and $p=2$,
the multivariate polynomials are dense in $L^2(\Gamma_d)$.
For completeness, if $g\in L^2(\Gamma_d)$ is orthogonal to every
polynomial, then for $t\in\R^d$ the Cauchy--Schwarz inequality gives
\[
 \int_{\R^d}|g(\xi)|e^{|t||\xi|}\,\dd\Gamma_d(\xi)
 \le\|g\|_{\Gamma_d}\left(\int_{\R^d}e^{2|t||\xi|}\,\dd\Gamma_d(\xi)\right)^{1/2}
 <\infty .
\]
The dominated convergence theorem applied to the Taylor polynomials gives
\[
 \int_{\R^d}e^{\mathrm{i}t^\top\xi}g(\xi)\,\dd\Gamma_d(\xi)
 =\lim_{m\to\infty}\sum_{j=0}^m\frac{\mathrm{i}^j}{j!}
 \int_{\R^d}(t^\top\xi)^j g(\xi)\,\dd\Gamma_d(\xi)=0 .
\]
Uniqueness of the Fourier transform of the finite measure
$g\,\dd\Gamma_d$ gives $g=0$ almost everywhere.
Thus, for the orthogonal components
$g_k\in\mathcal P_k\ominus\mathcal P_{k-1}$ of $g-\Gamma_d g$,
\[
 \operatorname{Var}_{\Gamma_d}(R_sg)
 =\sum_{k=1}^\infty\beta^{2k}\|g_k\|_{\Gamma_d}^2
 \le e^{-2\gamma s}\operatorname{Var}_{\Gamma_d}(g).
\]
For $\pi$-almost every $x$ apply the bound to the function
$g(\xi)=h\left(x,(G(x))^{1/2}\xi\right)$ and then integrate in $x$.
Since $R_s$ preserves the conditional mean,
\begin{equation}\label{eq:refresh-diss}
 \|R_s h\|^2\le\|h\|^2-\left(1-e^{-2\gamma s}\right)\|(I-\Pi_x)h\|^2 .
\end{equation}
Let $h^{(n)}_0=h_0$, $h^{(n)}_{(j+1)s}=R_sU_s h^{(n)}_{js}$
and $k_v^{(n)}=U_s h^{(n)}_{js}$ for $js\le v<(j+1)s$, $0\le j<n$.
Applying \eqref{eq:refresh-diss} to $U_sh^{(n)}_{js}$, using
\eqref{eq:ham-isometry} and summing over $0\le j<n$ gives
\begin{equation}\label{eq:split-diss}
 \left\|h_t^{(n)}\right\|^2+
 \frac{1-e^{-2\gamma s}}s\int_0^t
   \left\|(I-\Pi_x)k_v^{(n)}\right\|^2\,\dd v\le\|h_0\|^2 .
\end{equation}
For $\varphi\in C_b(\mathcal Z)$ and $0\le v<t$, let $j=\lfloor v/s\rfloor$.
By \eqref{eq:split-before} and $h_0\in L^1(\widehat\pi)$, dominated
convergence gives
\begin{align*}
 \left\langle k_v^{(n)},\varphi\right\rangle
 =\int_{\mathcal Z} h_0(z)\E_z\left[\varphi\left(\Phi_s\left(\bar Z_j\right)\right)\right]\,\dd\widehat\pi(z)
 \longrightarrow\int_{\mathcal Z}h_0(z)\mathsf P_v\varphi(z)\,\dd\widehat\pi(z)
 =\langle h_v,\varphi\rangle .
\end{align*}
Using $\bar Z_n$ and \eqref{eq:split-localization} gives
$\left\langle h_t^{(n)},\varphi\right\rangle\to\langle h_t,\varphi\rangle$.
Both sequences have norms at most $\|h_0\|$ by \eqref{eq:ham-isometry}
and \eqref{eq:refresh-diss}. Density of $C_b(\mathcal Z)$ in
$\mathsf H$ therefore gives weak convergence in $\mathsf H$.
Since $(1-e^{-2\gamma s})/s\to2\gamma$, weak lower semicontinuity
of the norm and Fatou's lemma in \eqref{eq:split-diss} yield
\[
 \|h_t\|^2+2\gamma\int_0^t\|(I-\Pi_x)h_v\|^2\,\dd v
 \le\|h_0\|^2,
\]
which proves \eqref{eq:diss}.

\textbf{Step 5. Transfer to position.}
We use a modified quadratic energy in the spirit of \cite{DMS}.
On the dense range $a=\mathcal Lu$ constructed above define
$\mathsf T a=W=\mathcal A u$ and $\mathsf J a=Y$.
The bounds in Step~1 give well-defined bounded extensions to
$L^2_0(\pi)$ with
\begin{equation}\label{eq:lift}
 \Pi_x\mathsf T=0,\quad \Pi_x\mathsf J=I,\qquad
 \|\mathsf T a\|\le r\|a\|_\pi,\quad
 \|\mathsf J a\|\le D\|a\|_\pi .
\end{equation}
Let $\mathsf R$ be the orthogonal projection onto the closure
in $\mathsf H$ of $\{\mathcal A u:u\in C_c^\infty(\X)\}$.
This space lies in $\ker\Pi_x$. We show
\begin{equation}\label{eq:adjoint}
 \frac{\dd}{\dd t}\mathsf T^* h_t
       =(\mathsf J-\gamma\mathsf T)^*h_t,\qquad
 \frac{\dd}{\dd t}\mathsf T a_t=-\mathsf R b_t .
\end{equation}
For the first identity, It\^o's formula under the stationary law
gives
\[
 \dd W=(Y-\gamma W)\dd t+\sqrt{2\gamma}\,w^\top G^{1/2}\dd B_t.
\]
The stochastic integral is a square-integrable martingale since
stationarity and \eqref{eq:lift} give
\[
 2\gamma\int_0^t\E_{\widehat\pi}\left[w(X_s)^\top G(X_s)w(X_s)\right]\dd s
 =2\gamma t\|\mathsf T a\|^2\le 2\gamma t r^2\|a\|_\pi^2 .
\]
Its conditional mean given $(X_0,P_0)$ is zero. For the drift,
$\E_{\widehat\pi}|h_0(Z_0)(Y_s-\gamma W_s)|
 \le\|h_0\|(D+\gamma r)\|a\|_\pi$ by \eqref{eq:lift}.
Multiplication by $h_0(Z_0)$ and Fubini's theorem therefore give
\[
 \langle h_t-h_0,\mathsf T a\rangle
 =\int_0^t\langle h_v,(\mathsf J-\gamma\mathsf T)a\rangle\dd v .
\]
By density and \eqref{eq:lift} this holds for every $a\in L^2_0(\pi)$.
Strong continuity then gives the first identity.

For the second identity, let $u,v\in C_c^\infty(\X)$ and choose a smooth
bounded domain $\Omega$ containing both supports with $\overline\Omega\subset\X$.
Conditioning on $x$ and integrating by parts gives
\[
 \langle\mathcal A u,\mathcal A v\rangle
 =\int_\X\nabla u^\top G^{-1}\nabla v\,\dd\pi
 =\int_{\partial\Omega}v p_\pi\left(G^{-1}\nabla u\right)^\top\boldsymbol n\,\dd S
   -\langle\mathcal Lu,v\rangle_\pi .
\]
The boundary integral vanishes by compact support. Since
$\mathsf T\mathcal Lu=\mathcal A u$, density and \eqref{eq:lift} give
$\langle\mathsf T c,\mathcal A v\rangle=-\langle c,v\rangle_\pi$
for every $c\in L^2_0(\pi)$. Integrating
$\dd v(X_s)=\mathcal A v(X_s,P_s)\,\dd s$ against the initial
weight $h_0$ and using $\Pi_x\mathcal A v=0$, we obtain
\[
 \langle\mathsf T(a_t-a_0),\mathcal A v\rangle
 =-\langle a_t-a_0,v\rangle_\pi
 =-\int_0^t\langle b_s,\mathcal A v\rangle\dd s .
\]
Both $\mathsf T(a_t-a_0)$ and $-\int_0^t\mathsf R b_s\dd s$
belong to the range of the projection. This proves the second
identity of \eqref{eq:adjoint}.

Let $H_t=\langle h_t,\mathsf T a_t\rangle$. Since
\[
 H_{t+s}-H_t
 =\langle\mathsf T^*(h_{t+s}-h_t),a_t\rangle_\pi
   +\langle h_{t+s},\mathsf T(a_{t+s}-a_t)\rangle ,
\]
strong continuity of $h_t$, \eqref{eq:lift}, \eqref{eq:adjoint}
and $\gamma r=1/2$ give
\begin{align*}
 H_t'&=\langle h_t,(\mathsf J-\gamma\mathsf T)a_t\rangle
                    -\|\mathsf R b_t\|^2\\
 &\ge\|a_t\|_\pi^2-(D+1/2)\|a_t\|_\pi\|b_t\|-\|b_t\|^2
 \ge\frac12\|a_t\|_\pi^2-
       \left(1+\frac12(D+1/2)^2\right)\|b_t\|^2 .
\end{align*}
For $\mathsf E_t=\|h_t\|^2/2-(\sigma/r)H_t$,
$|H_t|=|\langle b_t,\mathsf T a_t\rangle|\le r\|a_t\|_\pi\|b_t\|$ implies
\[
(1-\sigma)\|h_t\|^2/2\le\mathsf E_t\le(1+\sigma)\|h_t\|^2/2.
\]
Since $\sigma=[4(1+(D+1/2)^2)]^{-1}$ satisfies
$\frac12-\sigma(1+(D+1/2)^2/2)\ge\sigma/2$, integrating the
lower bound on $H_t'$ and using \eqref{eq:diss} gives
\[
 \mathsf E_t-\mathsf E_u
 \le-\frac{\sigma}{2r}\int_u^t\|h_v\|^2\dd v
 \le-\frac{\sigma}{r(1+\sigma)}\int_u^t\mathsf E_v\dd v .
\]
In particular $\mathsf E$ decreases. Applying this inequality on
$n$ equal subintervals of $[0,t]$ gives
\[
\mathsf E_t\le(1+2c_D t/(rn))^{-n}\mathsf E_0.
\]
Let $n\to\infty$ and take square roots. For $h_0=F-1$ the initial
phase density relative to $\widehat\pi$ is $1+h_0$. By invariance,
the density at $t$ is $1+h_t$ and hence $\dd\nu_t/\dd\pi=1+a_t$.
Consequently
\[
\mathcal E_\pi(\nu_t)=\|a_t\|_\pi\le\|h_t\|\le
C_D e^{-c_Dt/r}\|F-1\|_\pi.
\]
This proves \eqref{eq:cont} in part~\ref{it:exact-diffusion}.

\textbf{Step 6. Wasserstein error bounds.}
For part~\ref{it:exact-wasserstein}, let $\nu=\nu_t$ or $\nu=\mu P^n$.
By \eqref{eq:cont} and \eqref{eq:exact}, the density
$F_\nu=\dd\nu/\dd\pi$ belongs to $L^2(\pi)$ in both cases.
Applying \eqref{eq:transport} with $F=F_\nu$ and $H=b=1$ gives
\eqref{eq:exactW} for $S_B<\infty$. Taking square roots in
\eqref{eq:fourth} with $F=F_\nu$ gives \eqref{eq:exactE}.
\end{proof}

The estimate on the momentum observable $W=p^\top G^{-1}\nabla u$
in Theorem~\ref{th:exact} also follows from a weighted Poincar\'e
inequality. Its constant determines the time scale in the following
extension.

\begin{lemma}[Contraction under a weighted Poincar\'e inequality]\label{le:weighted-contraction}
Suppose Assumptions~\ref{ass:basic} and~\ref{ass:metric} hold,
$f$ is convex and $\mathcal H$ has compact sublevels.
Suppose there exist $\chi_j\in C_c^2(\X)$ with $0\le\chi_j\le1$,
$\chi_j\to1$ pointwise and \eqref{eq:cutoffs}. Assume for some $r>0$
\begin{equation}\label{eq:intrinsic-poincare}
 \operatorname{Var}_\pi(u)\le r^2\left\|G^{-1/2}\nabla u\right\|_\pi^2
 \qquad (u\in C_c^\infty(\X)).
\end{equation}
Start with $X_0\sim\mu=F\pi$, $F\in L^2(\pi)$, and
$P_0\mid X_0\sim\mathcal N(0,G(X_0))$. Let $\gamma=1/(2r)$,
$0<h\le r$ and $D=\sqrt{1+2(1+Kr/2)^2}$. Use $C_D,c_D$ and
$\theta$ from Theorem~\ref{th:exact} with this value of $D$.
Then \eqref{eq:cont} and \eqref{eq:exact} hold with these constants.
Moreover, for every probability law $\nu\ll\pi$ with $\dd\nu/\dd\pi\in L^2(\pi)$,
\[
 \WG(\nu,\pi)\le2r\mathcal E_\pi(\nu).
\]
\end{lemma}
\begin{proof}
For $u\in C_c^\infty(\X)$ let $w=G^{-1}\nabla u$ and
$a=\mathcal Lu=p_\pi^{-1}\operatorname{div}(p_\pi w)$.
Choose a smooth bounded domain $\Omega$ containing $\operatorname{supp}u$
with $\overline\Omega\subset\X$.
Integration by parts gives
\begin{align*}
 \langle u-\pi u,a\rangle_\pi
 &=\int_{\partial\Omega}(u-\pi u)p_\pi w^\top\boldsymbol n\,\dd S
     -\int_\Omega\nabla u^\top w\,\dd\pi
 =-\left\|G^{1/2}w\right\|_\pi^2 ,
\end{align*}
since $w$ vanishes near $\partial\Omega$. By the Cauchy--Schwarz
inequality and \eqref{eq:intrinsic-poincare},
\[
 \left\|G^{1/2}w\right\|_\pi^2\le\|u-\pi u\|_\pi\|a\|_\pi
 \le r\left\|G^{1/2}w\right\|_\pi\|a\|_\pi .
\]
Thus, including the case $w=0$,
\begin{equation}\label{eq:weighted-w}
 \left\|G^{1/2}w\right\|_\pi\le r\|a\|_\pi .
\end{equation}

Let $C=G^{1/2}DwG^{-1/2}$ and $J=C+\mathcal T_x(w)/2$ as
in Step~1 of the proof of Theorem~\ref{th:exact}.
Convexity gives $H_f\succeq0$, so \eqref{eq:coercive} implies
$\|C\|_\pi\le\|a\|_\pi$. By \eqref{eq:metricK} and
\eqref{eq:weighted-w}, the observables $W=p^\top w$ and
$Y=\mathcal A W$ satisfy
\begin{align*}
 \|J\|_\pi &\le\|C\|_\pi+\frac12 K\left\|G^{1/2}w\right\|_\pi
             \le(1+Kr/2)\|a\|_\pi,\\
 \|W\|_{\widehat\pi}&=\left\|G^{1/2}w\right\|_\pi\le r\|a\|_\pi,\\
 \|Y\|_{\widehat\pi}^2&=\|a\|_\pi^2+2\|J\|_\pi^2\le D^2\|a\|_\pi^2.
\end{align*}
The cutoff argument in Step~1 of that proof uses \eqref{eq:cutoffs}
to show that $\mathcal L(C_c^\infty(\X))$ is dense in $L^2_0(\pi)$.
The conditional means and flight identity in \eqref{eq:test} and
Lemma~\ref{le:time} are unchanged. Compact energy sublevels ensure
global flights and allow the stopping argument in \eqref{eq:exit-energy}.
Thus Steps~3--5 of the proof of Theorem~\ref{th:exact} apply with
\eqref{eq:lift} for these $r,D$, proving \eqref{eq:cont}. Lemma~\ref{le:time}
with $B_0=1$ and \eqref{eq:adjoint-gap} give \eqref{eq:exact}.

For the transport bound let $a=\dd\nu/\dd\pi-1$. By density there are
$u_j\in C_c^\infty(\X)$ with $a_j=\mathcal Lu_j\to a$ in $L^2(\pi)$.
Since $w_j=G^{-1}\nabla u_j$ has compact support in $\X$,
$\operatorname{div}(p_\pi w_j)=p_\pi a_j$ also holds on $\R^d$ after
extension of both products by zero. Use the density and
flux of Step~3 of Lemma~\ref{le:transport} with
$F=\dd\nu/\dd\pi$, $H=b=1$ and $B=G$.
The first inequality in \eqref{eq:action} and \eqref{eq:weighted-w} give
\[
 \int_0^1\int_\X\frac{J_t^\top G J_t}{\rho_t}\,\dd x\,\dd t
 \le\frac4{c_j}\int_\X w_j^\top G w_j\,\dd\pi
 \le\frac{4r^2}{c_j}\|a_j\|_\pi^2 .
\]
Steps~4--5 of that proof now yield
$\WG^2(\nu,\pi)\le4r^2\|a\|_\pi^2$ since $c_j\to1$.
\end{proof}

\begin{example}[A convex potential with vanishing curvature at infinity]\label{ex:weighted}
On $\R$ take $\phi(x)=x^2/2$ and $f(x)=\sqrt{1+x^2}$. Since $G=1$,
Assumption~\ref{ass:metric} holds with $K=0$, while
Assumption~\ref{ass:relative} fails because $f''(x)=(1+x^2)^{-3/2}$
has infimum zero.
The Hamiltonian $f(x)+p^2/2$ has compact sublevels. For a smooth
compactly supported $0\le\chi\le1$ equal to one near zero,
$\chi_j(x)=\chi(x/j)$ satisfies
$\|\chi_j'\|_\infty\le j^{-1}\|\chi'\|_\infty$.

For $u\in C_c^\infty(\R)$ consider each choice of sign in
$g(t)=u(\pm t)-u(0)$. Then $g(0)=0$ and $g$ is bounded.
Integration by parts on $[0,A]$ gives
\[
 \int_0^A g^2e^{-t}\dd t=-\left[g^2 e^{-t}\right]_0^A+2\int_0^A gg'e^{-t}\dd t .
\]
Since $g(A)^2e^{-A}\to0$, the Cauchy--Schwarz inequality gives
\[
 \int_0^\infty g^2e^{-t}\dd t
 \le 2\left(\int_0^\infty g^2e^{-t}\dd t\right)^{1/2}
       \left(\int_0^\infty |g'|^2e^{-t}\dd t\right)^{1/2}.
\]
Squaring and summing over the two half-lines, we obtain
\begin{align*}
 \operatorname{Var}_\pi(u)
 &\le\|u-u(0)\|_\pi^2
 \le Z^{-1}\int_\R |u(x)-u(0)|^2 e^{-|x|}\,\dd x\\
 &\le4Z^{-1}\int_\R|u'(x)|^2 e^{-|x|}\,\dd x\le4e\|u'\|_\pi^2 ,
\end{align*}
where $|x|\le f(x)\le |x|+1$. Thus
Lemma~\ref{le:weighted-contraction} applies with $r=2\sqrt e$.
\end{example}

\begin{proof}[Proof of Proposition~\ref{pr:barrier}]
\phantomsection\label{proof:barrier}

\textbf{Step 1. Construction of the potential and metric.}
Let $\chi$ be smooth, even and nonnegative, equal to one
on $[-1/2,1/2]$ and zero outside $[-1,1]$.
For $N\ge1$, let $b_N(0)=b_N'(0)=0$ and define
\[
 f_N(x)=\phi_N(x)=\frac12|x|^2+\log\cosh(x_1+x_2)+b_N(x_1),
 \qquad b_N''(t)=N^2\chi(N^2t).
\]
With $a=(1,1)^\top$ we have
\begin{equation}\label{eq:barrier-metric}
 H_{f_N}(x)=G_N(x)=I_2+\operatorname{sech}^2(a^\top x)aa^\top
                +N^2\chi(N^2x_1)e_1e_1^\top .
\end{equation}
Since $b_N''$ is even and $b_N'(0)=0$, $b_N$ is even and hence
$f_N(-x)=f_N(x)$. By \eqref{eq:barrier-metric}, $m=M=1$,
$G_N\succeq I_2$ and $\partial_{12}f_N=\operatorname{sech}^2(a^\top x)>0$.
This proves part~\ref{it:barrier-geometry}.

For $C_\chi=\int_0^1\chi(s)\,\dd s$,
\[
 |b_N'(u)|=\left|\int_0^{N^2u}\chi(s)\,\dd s\right|\le C_\chi,
 \qquad 0\le b_N(u)\le C_\chi |u|.
\]
Since $0\le\log\cosh v\le|v|$, the normalizer $Z_N$ satisfies
\begin{equation}\label{eq:barrier-normalizer}
 0<Z_*:=\int_{\R^2}e^{-|x|^2/2-|a^\top x|-C_\chi|x_1|}\,\dd x
 \le Z_N\le\int_{\R^2}e^{-|x|^2/2}\,\dd x=2\pi .
\end{equation}
For each fixed $N$, \eqref{eq:barrier-metric} gives
\[
G_N\preceq\left(3+N^2\|\chi\|_\infty\right)I_2
\qquad\text{and}\qquad
\sup_{x\in\R^2}\|D_vG_N(x)\|_{\rm F}\le C_N|v|.
\]
Hence Assumption~\ref{ass:metric} holds with a constant depending on $N$.
The mirror on $\R^2$ satisfies Assumption~\ref{ass:legendre}.
Lemma~\ref{le:proper} gives
compact Hamiltonian sublevels, and Step~3 of the proof of
Theorem~\ref{th:exact} gives global existence and invariance
for the diffusion for every $\gamma>0$.

\textbf{Step 2. Stationary flux across the barrier.}
By symmetry, the initial phase law is
$\widehat\mu_0=2\ind_{\{x_1>0\}}\widehat\pi_N$ with
$\widehat\pi_N(\dd x,\dd p)=\pi_N(\dd x)\nu_{N,x}(\dd p)$.
Condition on the schedule and write the update times in $[0,s]$
as $0\le t_1<\cdots<t_m\le s$, with $m<\infty$ by local finiteness.
Let $\Phi_u$ be the Hamiltonian flow for $\mathcal H_N$ from
\eqref{eq:ham} with $f_N,G_N$, and let $F_u b=b\circ\Phi_u$.
By \eqref{eq:hamflow}, $\mathcal H_N\circ\Phi_u=\mathcal H_N$
and $\det D\Phi_u=1$ since the Hamiltonian vector field has
zero divergence. For any bounded Borel function $b$ on $\R^4$,
changing variables $z'=\Phi_u(z)$ gives
\[
 \widehat\pi_N F_u b
 =\frac1{2\pi Z_N}\int_{\R^4} b(\Phi_u(z))e^{-\mathcal H_N(z)}\,\dd z
 =\frac1{2\pi Z_N}\int_{\R^4} b(z')e^{-\mathcal H_N(z')}\,\dd z'
 =\widehat\pi_N b .
\]
For the update $\widehat R_j b(x,p)=
\int_{\R^2}b(x,p')R_{j,x}(p,\dd p')$, the hypothesis
$\nu_{N,x}R_{j,x}=\nu_{N,x}$ yields
\[
 \widehat\pi_N\widehat R_j b
 =\int_{\R^2}\int_{\R^2} b(x,p')(\nu_{N,x}R_{j,x})(\dd p')\,\pi_N(\dd x)
 =\widehat\pi_N b .
\]
Thus, with $t_0=0$ and the product in increasing order of $j$,
\[
 \widehat\pi_N K_{0,s}
 =\widehat\pi_N\left(\prod_{j=1}^m F_{t_j-t_{j-1}}\widehat R_j\right)
 F_{s-t_m}=\widehat\pi_N .
\]
For the diffusion the same invariance follows from Step~3 of the
proof of Theorem~\ref{th:exact}. Thus for either dynamics,
\begin{equation}\label{eq:barrier-domination}
 \widehat\mu_s=\widehat\mu_0 K_{0,s}
 \le 2\widehat\pi_N K_{0,s}=2\widehat\pi_N .
\end{equation}

Fix $0<\delta<1/(2N^2)$ and let $D_\delta=\{x:0<x_1<\delta\}$.
On $D_\delta$, \eqref{eq:barrier-metric} gives
$G_N\succeq I_2+N^2e_1e_1^\top$. Under $\widehat\pi_N$,
$V=(G_N(X)^{-1})P$ has conditional law $\mathcal N(0,G_N(X)^{-1})$.
Consequently, by \eqref{eq:barrier-normalizer},
\begin{align}
 \E_{\widehat\pi_N}[|V_1|\mid X=x]
 &=\sqrt{2/\pi}\sqrt{\left((G_N(x))^{-1}\right)_{11}}
 \le\sqrt{\frac{2}{\pi(1+N^2)}}\quad(x\in D_\delta),\notag\\
 \pi_N(D_\delta)
 &\le Z_*^{-1}\int_0^\delta\int_\R e^{-x_2^2/2}\,\dd x_2\,\dd x_1
 =Z_*^{-1}\sqrt{2\pi}\,\delta .\label{eq:barrier-strip}
\end{align}
Let $h_\delta(u)=\min(1,\max(0,u/\delta))$. In both dynamics
$X_{t,1}=X_{0,1}+\int_0^t V_{s,1}\,\dd s$, including across
refreshments. The chain rule for absolutely continuous paths,
\eqref{eq:barrier-domination} and \eqref{eq:barrier-strip} yield
\begin{align*}
 \E\left[|h_\delta(X_{t,1})-h_\delta(X_{0,1})|\right]
 &\le\frac1\delta\int_0^t\E[\ind_{D_\delta}(X_s)|V_{s,1}|]\,\dd s\\
 &\le\frac{2t}{\delta}\int_{D_\delta}
 \sqrt{2/\pi}\sqrt{\left((G_N(x))^{-1}\right)_{11}}\,\dd\pi_N(x)\\
 &\le\frac{4t}{Z_*\sqrt{1+N^2}}\le\frac{Ct}{N},
 \qquad C=4/Z_* .
\end{align*}
As $\delta\downarrow0$, $h_\delta(u)\to\ind_{\{u>0\}}$ and
$0\le h_\delta(u)\le1$. Since $X_{0,1}>0$ almost surely, the
dominated convergence theorem gives
\[
 \mu_t(x_1\le0)
 =\lim_{\delta\downarrow0}
 \E\left[|h_\delta(X_{t,1})-h_\delta(X_{0,1})|\right]\le Ct/N .
\]
This proves \eqref{eq:barrier-crossing} in part~\ref{it:barrier-mass}
uniformly over the schedules and hence also unconditionally.

\textbf{Step 3. Wasserstein lower bounds.}
By \eqref{eq:barrier-normalizer},
\[
 \pi_N(x_1\le-1)\ge\frac1{2\pi}
 \int_{[-2,-1]\times[0,1]}e^{-|x|^2/2-|a^\top x|-C_\chi|x_1|}\,\dd x
 =:p_*>0.
\]
By \eqref{eq:barrier-crossing}, every $\lambda\in\Pi(\mu_t,\pi_N)$ satisfies
\[
 \lambda(x_1>0,y_1\le-1)
 \ge\pi_N(y_1\le-1)-\mu_t(x_1\le0)
 \ge p_*-Ct/N .
\]
Since $G_N\succeq I_2$, on this event $d_{G_N}(x,y)\ge|x-y|\ge1$.
Taking the infimum over couplings in \eqref{eq:wass} gives
\[
 \mathcal W_{2,G_N}^2(\mu_t,\pi_N)\ge\WE^2(\mu_t,\pi_N)
 \ge p_*-Ct/N\ge p_*/2 \qquad (0\le t\le p_*N/(2C)).
\]
This proves \eqref{eq:barrier-lower} in part~\ref{it:barrier-wasserstein}
with $c_0=\sqrt{p_*/2}$ and $c_1=p_*/(2C)$.

\end{proof}

\subsection{Invariance and contraction of the grid dynamics}\label{app:mesh}

The next argument treats simultaneous crossings and the
possibility of infinitely many events in a finite time interval.

\begin{lemma}[Global grid flights and invariance]\label{le:flow}
Under Assumptions~\ref{ass:chart} and~\ref{ass:interpolant}
with the regularity of Theorem~\ref{th:mesh}, the flight starting
from $\widehat\omega=\omega\otimes\mathcal N(0,I_d)$ is almost
surely well defined and preserves $\widehat\omega$, with or without
the refreshments \eqref{eq:umla}.
\end{lemma}

\begin{proof}
\textbf{Step 1. Energy conservation and volume preservation.}
First consider a flight without refreshments.
Write $z=(q,v)$, $\mathcal H_V(z)=V(q)+|v|^2/2$ and
$\mathcal D=\mathcal Q\times\R^d$. Starting in a simplex interior,
continue through transverse hits in the relative interior of a
single face. Here a face means a facet of codimension one.
Let $\zeta$ be the first tangency, hit of multiple faces or accumulation
of crossings, with $\zeta=\infty$ if none occurs. Until
$\zeta$ the trajectory $\Phi_t(z)=Z_t=(q_t,v_t)$ is obtained by concatenating
the maps $\Phi_t^b$ in \eqref{eq:flight}. Inside each simplex,
\[
 \frac{\dd}{\dd t}\mathcal H_V(Z_t)
 =\nabla V(q_t)^\top v_t+v_t^\top b=0,\qquad
 D\Phi_t^b=\begin{pmatrix}I_d&tI_d\\0&I_d\end{pmatrix},
 \qquad \det D\Phi_t^b=1 .
\]
At each hit $q_t,v_t$ and $V(q_t)$ are continuous, so the energy
is conserved up to $\zeta$. By Assumption~\ref{ass:interpolant}\ref{it:grid-compact},
at energy $E$ the positions stay in the compact set $\{V\le E\}$
and $|v_t|^2\le2(E-\min_{q\in\mathcal Q}V(q))$.

At a transverse crossing let $z_*=(q_*,v_*)$ be the hit state,
$n^\top q=c$ the face equation with $|n|=1$, $N=(n,0)$ and
$F_\pm=(v_*,b_\pm)$ the incoming and outgoing phase velocities.
Extend each constant-force flight in \eqref{eq:flight} to signed
times. For an incoming perturbation $\epsilon w$ at the nominal
hit time, the shift $\Delta t(\epsilon)$ of the crossing solves
\begin{equation}\label{eq:hit-time}
 H(\epsilon,\Delta t(\epsilon))=0,\qquad
 H(\epsilon,s)=N^\top\Phi_s^{b_-}(z_*+\epsilon w)-c .
\end{equation}
Since $H(0,0)=0$ and $\partial_s H(0,0)=N^\top F_-=n^\top v_*\ne0$,
the implicit function theorem \cite[Theorem~9.2]{Munkres} gives a smooth branch with
$\Delta t(0)=0$. Differentiating \eqref{eq:hit-time} at zero yields
\[
 0=N^\top w+N^\top F_-\,\Delta t'(0),\qquad
 \Delta t'(0)=-\frac{N^\top w}{N^\top F_-}.
\]
To compare the outgoing flights at the same time, transport the
perturbed hit state back by the signed time $-\Delta t(\epsilon)$
under the outgoing force. The chain rule gives
\begin{align*}
 D_{\rm hit}w
 &:=\left.\frac{\dd}{\dd\epsilon}\right|_{\epsilon=0}
 \Phi_{-\Delta t(\epsilon)}^{b_+}
 \left(\Phi_{\Delta t(\epsilon)}^{b_-}(z_*+\epsilon w)\right)\\
 &=w+(F_--F_+)\Delta t'(0)
 =\left(I_{2d}+\frac{(F_+-F_-)N^\top}{N^\top F_-}\right)w .
\end{align*}
The rank-one determinant identity $\det(I+uv^\top)=1+v^\top u$ gives
\[
 \det D_{\rm hit}=1+\frac{N^\top(F_+-F_-)}{N^\top F_-}
 =\frac{N^\top F_+}{N^\top F_-}=1,\qquad N^\top F_\pm=n^\top v_*\ne0 .
\]

Let $\mathcal C$ be the family of grid simplices and write
$b_C=-\nabla(V|_C)$ for the force in $C^\circ$. Local finiteness
and a compact exhaustion of $\mathcal Q$ imply that $\mathcal C$
is countable. Fix $t>0$. For a finite sequence
$\sigma=(C_0,\ldots,C_m)$ of successively adjacent simplices, let
$D_\sigma(t)$ consist of the initial states $z$ with $t<\zeta$
whose crossings in $(0,t)$ occur at $t_1<\cdots<t_m$ and satisfy
\[
 q_0\in C_0^\circ,\qquad q_t\in C_m^\circ,\qquad
 q_u\in C_j^\circ\quad(t_j<u<t_{j+1},\ 0\le j\le m),
\]
where $t_0=0$ and $t_{m+1}=t$. These domains form a countable
partition of the surviving states with both endpoints off the faces.

Fix $z\in D_\sigma(t)$. For $1\le j\le m$, orient the normal
$n_j$ of the $j$-th crossed face outward from $C_{j-1}$ and
write its equation as $n_j^\top q=c_j$. The duration
$s_j=t_j-t_{j-1}$ is a simple root of
\[
 h_j(s,z)=n_j^\top\!\left(q_{t_{j-1}}+s v_{t_{j-1}}
                +\frac12 s^2 b_{C_{j-1}}\right)-c_j ,
 \qquad \partial_s h_j(s_j,z)=n_j^\top v_{t_j}>0 .
\]
Starting from $Z_0=z'$, the implicit function theorem
\cite[Theorem~9.2]{Munkres} applied to $h_j$ and the recursion
$Z_{t_j}=\Phi_{s_j}^{b_{C_{j-1}}}(Z_{t_{j-1}})$ give smooth
candidate crossing times $t_j(z')$ and hit states for $z'$ near $z$.
By continuity these times remain strictly ordered in $(0,t)$.

To check that these are precisely the crossings, set
$t_0(z')=0$, $t_{m+1}(z')=t$ and parametrize the candidate
segments for $0\le j\le m$ by
\[
 (q_j(u,z'),v_j(u,z'))=
 \Phi^{b_{C_j}}_{u(t_{j+1}(z')-t_j(z'))}(Z_{t_j(z')}),
 \qquad 0\le u\le1 .
\]
At each hit the inequalities for all other facets of the two
adjacent simplices are strict. By continuity and the finiteness of
the sequence, there exists $\alpha\in(0,1/2)$ such that these
inequalities remain strict on the two adjacent end segments for
all $z'$ sufficiently close to $z$. Shrinking $\alpha$ and the
neighborhood if necessary, for $1\le j\le m$ and $0\le u\le\alpha$,
\[
 \min\left\{n_j^\top v_{j-1}(1-u,z'),\,n_j^\top v_j(u,z')\right\}
 \ge \frac12 n_j^\top v_{t_j}(z)>0 .
\]
Since both positions at $u=0$ in this comparison lie on the
plane, integration in time gives
\[
 n_j^\top q_{j-1}(1-u,z')<c_j<n_j^\top q_j(u,z')
 \qquad(0<u\le\alpha).
\]
The first and last endpoints remain interior by continuity.
For the rest of each segment let
$I_j=[\alpha,1-\alpha]$, extending $I_0$ to $0$ and $I_m$ to $1$.
Compactness and uniform continuity give
\[
 d_*:=\min_{0\le j\le m}\min_{u\in I_j}
 \operatorname{dist}(q_j(u,z),\partial C_j)>0,\qquad
 \max_{0\le j\le m}\sup_{u\in I_j}|q_j(u,z')-q_j(u,z)|<d_*/2
\]
for $z'$ sufficiently close to $z$. Thus the candidate segments
stay in the prescribed interiors between successive hits, proving
that $D_\sigma(t)$ is open.

Let $A_j=D\Phi^{b_{C_j}}_{t_{j+1}-t_j}$ denote the derivative
with the duration held fixed, and let $S_j$ be $D_{\rm hit}$ at
the $j$-th crossing. The matrices $S_j$ account for the changes in
crossing times. Hence the derivative at the common terminal time is
\[
 D\Phi_t(z)=A_m S_m\cdots A_1 S_1 A_0,\qquad
 \det D\Phi_t(z)=\prod_{j=0}^m\det A_j\prod_{j=1}^m\det S_j=1 .
\]
For $m=0$ the derivative is just $A_0$. With
$\mathcal R(q,v)=(q,-v)$, each segment satisfies
$\mathcal R\Phi_s^b\mathcal R=\Phi_{-s}^b$. The reversed path
crosses the same faces transversely in reverse order, so
\[
 \mathcal R\Phi_t\mathcal R(\Phi_t(z))=z,\qquad
 \Phi_t(D_\sigma(t))\cap\Phi_t(D_{\sigma'}(t))=\varnothing
 \quad\text{if }\sigma\ne\sigma' .
\]
Since the phase density is proportional to
$e^{-\mathcal H_V}$, change of variables gives, for Borel $A\subset\mathcal D$,
\begin{align}
 \Prob_{\widehat\omega}(Z_t\in A,\ t<\zeta,\ q_t\text{ in a simplex interior})
=\sum_{\sigma:D_\sigma(t)\ne\varnothing}
 \widehat\omega\left(A\cap\Phi_t(D_\sigma(t))\right)
 \le\widehat\omega(A).
 \label{eq:surviving-flow}
\end{align}

\textbf{Step 2. Exclusion of exceptional hits.}
Let $\mathcal F=\bigcup_{C\in\mathcal C}\partial C$. Since each
face is Lebesgue null, $\Prob_{\widehat\omega}(q_0\in\mathcal F)=0$.
For a simplex $C$, define
\[
 \mathcal N_C=
 \bigcup_{S\text{ face of } C}\left\{(q,v):q\in S,\ n_S^\top v=0\right\}
 \ \cup\!
 \bigcup_{E\text{ stratum of } C,\ \operatorname{codim}E\ge2}
 (E\times\R^d),
\]
where $n_S$ is a unit normal. This set lies in finitely many
affine spaces of dimension at most $2d-2$. For $T,u>0$, let
\[
 A_C(T)=\bigcup_{0\le s\le T}\Phi_{-s}^{b_C}(\mathcal N_C),
 \qquad
 B_C(u)=\Phi_{-u}^{b_C}(\partial C\times\R^d).
\]
The set $B_C(u)$ is Lebesgue null since the fixed-time map is
affine and invertible. To treat $A_C(T)$, the map
\[
 F(q,v,s)=\Phi_{-s}^{b_C}(q,v)=\left(q-sv+s^2b_C/2,v-sb_C\right)
\]
is Lipschitz on bounded sets. For $R\ge1$,
$K_R=(\mathcal N_C\cap\overline B_{2d}(0,R))\times[0,T]$ lies
in a bounded part of finitely many affine spaces of dimension
at most $2d-1$. Covering each such part by cubes of side
$\eps\in(0,1)$ in its affine coordinates and bounding each image
diameter by $C_{R,T,C}\eps$ gives
\[
 \mathcal L^{2d}(F(K_R))\le
 C'_{R,T,C}\eps^{-(2d-1)}\eps^{2d}\longrightarrow0 .
\]
Thus $A_C(T)=\bigcup_{R=1}^\infty F(K_R)$ is also Lebesgue null.

Let $H_T$ be the event of an exceptional hit at $\zeta\le T$
after finitely many transverse crossings. Outside the null event
$\{q_0\in\mathcal F\}$, the last open flight interval before $\zeta$
contains some $s\in\mathbb Q\cap(0,T)$. In its simplex $C$,
$Z_s=\Phi_{-(\zeta-s)}^{b_C}(Z_{\zeta-})$ with $Z_{\zeta-}\in\mathcal N_C$.
Thus, up to that null event,
\begin{align*}
 H_T&\subseteq
 \bigcup_{s\in\mathbb Q\cap(0,T)}\ \bigcup_{C\in\mathcal C}
 \{s<\zeta,\ q_s\in C^\circ,\ Z_s\in A_C(T)\},\\
 \Prob_{\widehat\omega}(H_T)
 &\le\sum_{s\in\mathbb Q\cap(0,T)}\ \sum_{C\in\mathcal C}
 \widehat\omega(A_C(T)\cap\mathcal D)=0
\end{align*}
by \eqref{eq:surviving-flow}. Likewise, if a crossing occurs at a
fixed time $t<\zeta$, a rational $s$ in the preceding flight satisfies
$Z_s=\Phi_{-(t-s)}^{b_C}(Z_t)\in B_C(t-s)$. Hence \eqref{eq:surviving-flow}
gives, for each fixed $t>0$,
\[
 \Prob_{\widehat\omega}(t<\zeta,\ q_t\in\mathcal F)
 \le\sum_{s\in\mathbb Q\cap(0,t)}\ \sum_{C\in\mathcal C}
       \widehat\omega(B_C(t-s)\cap\mathcal D)=0 .
\]
Removing the interior restriction in \eqref{eq:surviving-flow} yields
\begin{equation}\label{eq:alive-law}
 \Prob_{\widehat\omega}(Z_t\in A,\ t<\zeta)\le\widehat\omega(A).
\end{equation}

\textbf{Step 3. Expected number of crossings of a face.}
Let $N_S(T)$ count transverse crossings of $S$ before $\zeta$ and
up to time $T$. For $\eta>0$ let
\[
 S_\eta:=\left\{y+u n_S:y\in\operatorname{relint}S,\ |u|<\eta\right\}.
\]
At a crossing time $t_0\in(0,T)$ the signed distance
$g(t)=n_S^\top(q_t-q_{t_0})$ has continuous derivative
$g'(t)=n_S^\top v_t$ with $g'(t_0)\ne0$. Choose an interval $I$
around $t_0$ on which $g$ is strictly monotone and the orthogonal
projection of $q_t$ lies in $\operatorname{relint}S$.
For all sufficiently small $\eta$,
\[
 \frac1{2\eta}\int_I\ind_{S_\eta}(q_t)\left|n_S^\top v_t\right|\,\dd t
 =\frac1{2\eta}\int_{-\eta}^\eta\dd u=1 .
\]
Disjoint intervals for any finite selection of hits and the
absence of hits at $0,T$ give almost surely
\[
 N_S(T)\le\liminf_{\eta\downarrow0}\frac1{2\eta}
 \int_0^T\ind_{\{t<\zeta,\,q_t\in S_\eta\}}\left|n_S^\top v_t\right|\,\dd t .
\]
By Fatou's lemma, Tonelli's theorem and \eqref{eq:alive-law},
\begin{align}
 \E_{\widehat\omega}\left[N_S(T)\right]
 &\le\liminf_{\eta\downarrow0}
 \frac{T}{2\eta}\int_{S_\eta}\omega(q)\,\dd q
                 \int_{\R^d}\left|n_S^\top v\right|\,\dd\mathcal N(0,I_d)(v)
 \notag\\
 &=T\sqrt{2/\pi}\lim_{\eta\downarrow0}
 \int_S\frac1{2\eta}\int_{-\eta}^\eta\omega(y+un_S)\,\dd u\,\dd S(y)
 \notag\\
 &=T\sqrt{2/\pi}\int_S\omega(y)\,\dd S(y).
 \label{eq:single-face-flux}
\end{align}
Here $\overline S\subset\mathcal Q$, so $\omega$ is uniformly
continuous on a compact neighborhood of $\overline S$.

\textbf{Step 4. Exclusion of accumulation and invariance.}
For $E\in\mathbb N$, let $\mathcal S_E$ be the faces whose closures
meet $\{V\le E\}$. Compactness of this sublevel and local finiteness
of the grid give $|\mathcal S_E|<\infty$. By \eqref{eq:single-face-flux},
\[
 \E_{\widehat\omega}\left[\sum_{S\in\mathcal S_E}N_S(T)\right]
 \le T\sqrt{2/\pi}\sum_{S\in\mathcal S_E}\int_S\omega\,\dd S<\infty .
\]
On $\{\mathcal H_V(Z_0)\le E\}$ every hit belongs to $\mathcal S_E$.
Accumulation by time $T$ would force this sum to be infinite.
Taking the union over positive integer $E,T$ and using Step~2
gives $\Prob_{\widehat\omega}(\zeta<\infty)=0$.
Both measures in \eqref{eq:alive-law} now have mass one, proving
invariance. Each clock update preserves the conditional standard
Gaussian, so the result also holds with refreshments.
\end{proof}

We next pass from the Neumann estimate on bounded boxes to a
vector field on $\mathcal Q$ with the bounds in \eqref{eq:grid-field}.

\begin{lemma}[Neumann criterion for weighted divergence]\label{le:box-field}
Let $V$ be the continuous piecewise affine interpolant on the locally
finite triangulation \eqref{eq:triangulation} with $0<Z_\delta<\infty$, and let
$\omega(\dd q)=Z_\delta^{-1}e^{-V(q)}\,\dd q$.
Let $R=\operatorname{diag}(r_1,\ldots,r_d)$ with $1\le r_i\le r$.
Suppose \eqref{eq:regular} holds with the same $C_0$ on compact
boxes $K_j\subset K_{j+1}^\circ$ with
$\bigcup_{j=1}^\infty K_j=\mathcal Q$.
Then for every $a\in L^2_0(\omega)$ there is a field
$w\in H^1_{\rm loc}(\mathcal Q;\R^d)$ such that
\begin{equation}\label{eq:limit-field}
 \operatorname{div}w-\nabla V\cdot w=a\quad\text{a.e.},\qquad
 \|Dw\|_\omega+\left\|R^{-1}w\right\|_\omega\le C_0\|a\|_\omega .
\end{equation}
In particular, Assumption~\ref{ass:grid} holds with this $C_0$.
\end{lemma}

\begin{proof}
Fix $a\in L^2_0(\omega)$ and let $\omega_j=\omega(\cdot\mid K_j)$.
Local finiteness of the triangulation gives $V\in W^{1,\infty}(K_j)$.
Since $\omega_j(a-\omega_j a)=0$, Step~1 of the proof of
Lemma~\ref{le:transport} applied to \eqref{eq:poisson} with
$f=V$ and $g=a-\omega_j a$ gives $u_j\in H^2(K_j)$ satisfying
\[
 L_Vu_j=a-\omega_j a,\qquad
 \partial_{\boldsymbol n}u_j=0\ \text{on }\partial K_j,\qquad
 \omega_j u_j=0 .
\]
Extend $w_j=\nabla u_j$ and $B_j=\nabla^2u_j$ separately by zero
to $\mathcal Q$. Multiplying \eqref{eq:regular} by
$\sqrt{\omega(K_j)}$ gives
\begin{equation}\label{eq:neumann-uniform}
 \|B_j\|_\omega+\left\|R^{-1}w_j\right\|_\omega
 \le C_0\left(\int_{K_j}|a|^2\,\dd\omega
       -\omega(K_j)|\omega_j a|^2\right)^{1/2}\le C_0\|a\|_\omega .
\end{equation}
As $|w_j|\le r|R^{-1}w_j|$, a subsequence of $(w_j,B_j)$ converges
weakly in the product $L^2(\omega)$ space to $(w,B)$. We keep
the same indices along this subsequence. For any
$\psi\in C_c^\infty(\mathcal Q)$ its support lies inside
$K_j^\circ$ for all large $j$. Since $\omega$ is bounded away from
zero on $\operatorname{supp}\psi$, $\psi/\omega$ and $(\partial_k\psi)/\omega$ belong to
$L^2(\omega)$. The interior weak derivative identities therefore give
\[
 \int_{\mathcal Q} B_{ik}\psi\,\dd q
 =\lim_{j\to\infty}\int_{K_j}(B_j)_{ik}\psi\,\dd q
 =-\lim_{j\to\infty}\int_{K_j}(w_j)_i\partial_k\psi\,\dd q
 =-\int_{\mathcal Q}w_i\partial_k\psi\,\dd q .
\]
Hence $Dw=B$ and $w\in H^1_{\rm loc}(\mathcal Q;\R^d)$.
Since $\omega(K_j)\to1$ and $a\in L^1(\omega)$,
$\omega_j a=\omega(K_j)^{-1}\int_{K_j}a\,\dd\omega\to\omega a=0$.
Testing \eqref{eq:box-weak} with $\psi$ and taking the weak limit gives
\[
 -\int_{\mathcal Q}w\cdot\nabla\psi\,\dd\omega
 =\lim_{j\to\infty}\int_{K_j}(a-\omega_j a)\psi\,\dd\omega
 =\int_{\mathcal Q}a\psi\,\dd\omega .
\]
Thus $\operatorname{div}(\omega w)=\omega a$ in distributions.
The density is positive and locally Lipschitz with
$\nabla\omega=-\omega\nabla V$ almost everywhere, so
$\operatorname{div}w-\nabla V\cdot w=a$ almost everywhere.
By weak lower semicontinuity and \eqref{eq:neumann-uniform},
\[
 \|Dw\|_\omega+\|R^{-1}w\|_\omega
 \le\liminf_{j\to\infty}\left(\|B_j\|_\omega+\left\|R^{-1}w_j\right\|_\omega\right)
 \le C_0\|a\|_\omega .
\]
This proves \eqref{eq:limit-field}. The bounds in
\eqref{eq:grid-field} follow since $|w|\le r|R^{-1}w|$ and
$\|\operatorname{sym}Dw\|_{\rm F}\le\|Dw\|_{\rm F}$.
\end{proof}

The bounds on $w$ and $\operatorname{sym}Dw$ in \eqref{eq:grid-field}
control the two observables in Lemma~\ref{le:time}.

\begin{lemma}[Contraction in the isometric chart]\label{le:neumann}
Under Assumptions~\ref{ass:chart}--\ref{ass:grid} with the regularity
of Theorem~\ref{th:mesh}, let $\widetilde P_\delta$ be the UMLA position kernel in the
$q$ coordinates. With $\theta_{\rm U}$ from Theorem~\ref{th:mesh},
\[
 \left\|\widetilde P_\delta a\right\|_\omega\le\theta_{\rm U}\|a\|_\omega
 \qquad\text{for all }a\in L^2(\omega)\text{ with }\omega a=0.
\]
\end{lemma}

\begin{proof}
\textbf{Step 1. Estimates for the observables.}
Take $a$ in the dense subset of Assumption~\ref{ass:grid} and
a corresponding field $w$ from \eqref{eq:grid-field}.
Let $W(q,v)=v^\top w(q)$ and $Y(q,v)=v^\top Dw(q)v-\nabla V(q)\cdot w(q)$.
With $A=(Dw+Dw^\top)/2$, \eqref{eq:grid-field} gives
\[
 Y=a+v^\top Av-\operatorname{tr}A .
\]
Applying \eqref{eq:gaussian-quadratic} conditionally on $q$ yields
\[
 \E[W\mid q]=0,\qquad \E[Y\mid q]=a,\qquad
 \E[Y^2\mid q]=a^2+2\|A\|_{\rm F}^2.
\]
Integrating over $q$ and using \eqref{eq:grid-field}, we obtain
\begin{align}
 \|W\|_{\widehat\omega}^2
 &=\|w\|_\omega^2
 \le r^2 C_0^2\|a\|_\omega^2,\notag\\
 \|Y\|_{\widehat\omega}^2
 &=\|a\|_\omega^2+2\int_{\mathcal Q}\|A\|_{\rm F}^2\,\dd\omega
 \le\left(1+2C_0^2\right)\|a\|_\omega^2.\label{eq:grid-observables}
\end{align}

\textbf{Step 2. Integrated identity along a flight.}
Start in $\widehat\omega$. On a clock interval $[s,t]$ use the
post-refreshment state at $s$ and the pre-refreshment state at $t$.
For $E>\min_{q\in\mathcal Q}V(q)$, let
$A_E=\{\mathcal H_V(q_s,v_s)\le E\}$ and choose a compact interior
box $B_E$ containing $\{V\le E\}$ in its interior. By energy
conservation in Lemma~\ref{le:flow} and local finiteness of the
grid, on $A_E$ we have, for $s\le u\le t$,
\[
 q_u\in B_E,\qquad
 |v_u|^2\le 2\left(E-\min_{q\in\mathcal Q}V(q)\right),\qquad
 \|\nabla V\|_{L^\infty(B_E)}<\infty.
\]
Let $g=\chi w$ with $\chi\in C_c^\infty(\mathcal Q)$ equal to one
near $B_E$. The zero extension of $g$ belongs to $H^1(\R^d;\R^d)$.
For a smooth probability density $\varrho$ supported in $B(0,1)$
let $w^{(m)}=(m^d\varrho(m\,\cdot))*g$.
Minkowski's integral inequality and continuity of translations
of $g,Dg$ in $L^2$ give
\[
 \left\|w^{(m)}-w\right\|_{H^1(B_E)}
 \le\sup_{|y|\le1/m}\|g(\cdot-y)-g\|_{H^1(\R^d)}\longrightarrow0 .
\]
Define $W^{(m)},Y^{(m)}$ by replacing $w$ with $w^{(m)}$ in Step~1.
For $\psi\in C^1([s,t])$, differentiation along \eqref{eq:flight}
and summation over the almost surely finite crossings give
\begin{equation}\label{eq:grid-smooth-path}
 \psi(t)W_{t-}^{(m)}-\psi(s)W_s^{(m)}
 =\int_s^t\left(\psi'(u)W_u^{(m)}+\psi(u)Y_u^{(m)}\right)\,\dd u .
\end{equation}
Indeed, at each internal crossing time $u$ the two endpoint
terms give $\psi(u)\left(W_{u-}^{(m)}-W_{u+}^{(m)}\right)=0$ by continuity
of $q,v$ and $w^{(m)}(q)$.

Write $e_m=w^{(m)}-w$. The bounds on $B_E$ give, on $A_E$
off the faces,
\[
 \left|W_u^{(m)}-W_u\right|+\left|Y_u^{(m)}-Y_u\right|
 \le C_E\left(|e_m(q_u)|+\|De_m(q_u)\|_{\rm F}\right).
\]
By Lemma~\ref{le:flow}, $q_u$ has law $\omega$ at each fixed time.
At $u=t$ we evaluate all observables at the pre-refreshment state.
Since the faces are $\omega$-null and the density of $\omega$ is
bounded on $B_E$, we obtain
\begin{align}
 \mathcal D_m&:=\sup_{s\le u\le t}\E_{\widehat\omega}\!\left[\ind_{A_E}
   \left(\left|W_u^{(m)}-W_u\right|^2+\left|Y_u^{(m)}-Y_u\right|^2\right)\right]\notag\\
 &\le C'_E\int_{B_E}\left(|e_m|^2+\|De_m\|_{\rm F}^2\right)\,\dd q
 \longrightarrow0\qquad(m\to\infty).\label{eq:grid-path-error}
\end{align}
By the Cauchy--Schwarz inequality and \eqref{eq:grid-path-error},
the integral in \eqref{eq:grid-smooth-path} satisfies
\begin{align*}
 &\E_{\widehat\omega}\!\left[\ind_{A_E}
 \left|\int_s^t\!\left(\psi'(u)\left(W_u^{(m)}-W_u\right)
           +\psi(u)\left(Y_u^{(m)}-Y_u\right)\right)\,\dd u\right|^2\right]\\
 &\qquad\le \mathcal D_m(t-s)\int_s^t(|\psi'|^2+|\psi|^2)\,\dd u\longrightarrow0 .
\end{align*}
By \eqref{eq:grid-path-error}, the squared $L^2$ error of the
left-hand side of \eqref{eq:grid-smooth-path} on $A_E$ is bounded by
\[
 \E_{\widehat\omega}\!\left[\ind_{A_E}
 \left|\psi(t)(W_{t-}^{(m)}-W_{t-})-\psi(s)(W_s^{(m)}-W_s)\right|^2\right]
 \le 2\left(|\psi(t)|^2+|\psi(s)|^2\right)\mathcal D_m .
\]
Passing to the $L^2$ limit in \eqref{eq:grid-smooth-path} on $A_E$
and taking the union over integers $E>\min_{\mathcal Q} V$ gives,
almost surely,
\[
 \psi(t)W_{t-}-\psi(s)W_s
 =\int_s^t\left(\psi'(u)W_u+\psi(u)Y_u\right)\,\dd u .
\]
For $\psi(u)=1-u/T$ this is precisely \eqref{eq:time-interval}
on each clock interval.

\textbf{Step 3. Averaging over the observation time.}
In \eqref{eq:mixture} write $\widetilde P_\delta=(7P_1+P_0)/8$,
where $P_1$ uses the first uniform law and $P_0$ uses \eqref{eq:time}.
Stationarity and Jensen's inequality give $\|P_1 a\|_\omega\le\|a\|_\omega$. For $P_0$, Lemma~\ref{le:time} applies
by Step~2 and \eqref{eq:grid-observables} with $B_0=C_0$ and
$D=\sqrt{1+2C_0^2}$. Thus for every centered $a$,
\[
 \left\|\widetilde P_\delta a\right\|_\omega
 \le\frac78\|a\|_\omega+\frac18\sqrt{1-[8(D+C_0)^2]^{-1}}\|a\|_\omega
 =\theta_{\rm U}\|a\|_\omega .
\]
This completes the proof.
\end{proof}

\subsection{Isometric charts and grid estimates}\label{app:checks}

For a Hessian metric, the existence of a local isometric chart
forces a family of matrices to commute. This condition can fail
even when $m_Z=1$ and $\kappa_Z<\infty$ in \eqref{eq:dualconstants}.

\begin{lemma}[Regularity and a local obstruction to isometric charts]\label{le:chart-obstruction}
Let $G=\nabla^2\phi\succ0$ be $C^2$ on an open subset of $\R^d$.
\begin{claims}
\item \emph{Regularity and compatibility.}
Suppose a local $C^1$ diffeomorphism $Q$ satisfies the metric identity
$(DQ)^\top DQ=G$ in Assumption~\ref{ass:chart}.
Then $Q$ is $C^3$ and, wherever the chart is defined,
\begin{equation}\label{eq:chart-commute}
 [A_i,A_j]:=A_iA_j-A_jA_i=0,\qquad
 A_i=G^{-1}\partial_iG,\qquad 1\le i,j\le d.
\end{equation}
\item \emph{A nonseparable mirror.}
On $\R^2$ let $\epsilon=1/16$, $c=1-3\epsilon$ and
\[
 f(x)=\phi(x)=|x|^2/2+\epsilon\sin x_1(1-\cos x_2).
\]
Then $m_Z=1$ and $\kappa_Z\le\sqrt{11/2}\epsilon c^{-3/2}$
in \eqref{eq:dualconstants}.
There is no local $C^1$ isometric chart near the origin.
\end{claims}
\end{lemma}
\begin{proof}
\textbf{Step 1. Regularity of the isometric chart.}
Let $P=Q^{-1}$ locally. For each direction $e$, take a segment
$q+te$ in the chart image and let $x(t)=P(q+te)$.
For any $C^1$ curve $z$ with the same endpoints in the chart
domain, the Cauchy--Schwarz inequality gives
\[
 \int_a^b\dot z^\top G(z)\dot z\,\dd t
 =\int_a^b\left|\frac{\dd}{\dd t}Q(z(t))\right|^2\dd t
 \ge\frac{|Q(z(b))-Q(z(a))|^2}{b-a}=(b-a)|e|^2.
\]
Equality holds for $x$. Varying $x$ by $\lambda\zeta e_i$ for
$\zeta\in C_c^\infty((a,b))$ and differentiating at $\lambda=0$ yields
\[
 0=\int_a^b\left(2\zeta'(G(x)\dot x)_i+
                 \zeta\,\dot x^\top(\partial_iG)(x)\dot x\right)\dd t .
\]
Thus $(G(x)\dot x)_i$ has continuous distributional derivative
$\dot x^\top(\partial_iG)(x)\dot x/2$. It follows that $G(x)\dot x$
and then $\dot x$ are $C^1$. Symmetry of the third derivatives of
$\phi$ gives
\begin{equation}\label{eq:chart-line}
 (D_{\dot x}G(x)\dot x)_i=\dot x^\top(\partial_iG)(x)\dot x,\qquad
 \ddot x=-\frac12(G(x))^{-1}(D_{\dot x}G(x))\dot x .
\end{equation}
Fix a ball $B$ compactly contained in the chart image. Evaluating
\eqref{eq:chart-line} at $t=0$ gives, for $q\in B$ and $e\in\R^d$,
\begin{equation}\label{eq:chart-direction}
 H_e(q):=\left.\frac{\dd^2}{\dd t^2}P(q+te)\right|_{t=0}
 =-\frac12 G(P(q))^{-1}\left(D_{DP(q)e}G\right)(P(q))\,DP(q)e .
\end{equation}
Since $P\in C^1$ and $G\in C^2$, $H_e$ is continuous on $B$.
For $\zeta\in C_c^\infty(B)$, Fubini's theorem and two integrations
by parts on lines parallel to $e\ne0$ give
\[
 \int_B P\,\partial_{ee}\zeta\,\dd q
 =-\int_B DP(q)e\,\partial_e\zeta\,\dd q
 =\int_B H_e\,\zeta\,\dd q .
\]
Polarizing this identity yields the distributional derivatives
\begin{equation}\label{eq:chart-polarization}
 \partial_{ij}P=H_{ij}:=\frac12(H_{e_i+e_j}-H_{e_i}-H_{e_j})
 \in C(B;\R^d),\qquad 1\le i,j\le d .
\end{equation}
On each ball $B'$ with $\overline{B'}\subset B$, let $P_\epsilon=\varrho_\epsilon*P$
for a smooth mollifier supported in $B(0,\epsilon)$, with
$0<\epsilon<\operatorname{dist}(B',\partial B)$. By
\eqref{eq:chart-polarization} and uniform continuity of $\partial_iP$
and $H_{ij}$ on a compact neighborhood of $\overline{B'}$ in $B$,
\begin{equation}\label{eq:chart-limit}
 \sup_{q\in B'}\left|\partial_iP_\epsilon(q)-\partial_iP(q)\right|
 +\sup_{q\in B'}\left|\partial_{ij}P_\epsilon(q)-H_{ij}(q)\right|
 \longrightarrow0\qquad(\epsilon\downarrow0).
\end{equation}
Here $\partial_iP_\epsilon=\varrho_\epsilon*\partial_iP$ and
$\partial_{ij}P_\epsilon=\varrho_\epsilon*H_{ij}$ on $B'$.
For a segment from $q$ to $q+he_j$ in $B'$, the fundamental theorem
of calculus and \eqref{eq:chart-limit} give
\[
 \partial_iP(q+he_j)-\partial_iP(q)
 =\lim_{\epsilon\downarrow0}\int_0^h\partial_{ij}P_\epsilon(q+se_j)\,\dd s
 =\int_0^h H_{ij}(q+se_j)\,\dd s .
\]
Dividing by $h$ and letting $h\to0$ proves $P\in C^2$.
Now \eqref{eq:chart-direction} gives $H_e\in C^1$, so
\eqref{eq:chart-polarization} gives $P\in C^3$.
Since $DQ(P(q))DP(q)=I_d$, $DP(q)$ is invertible.
The inverse function theorem \cite[Theorem~8.3]{Munkres} applied
to $P$ therefore yields $Q=P^{-1}\in C^3$.

\textbf{Step 2. A necessary commutation condition.}
Let $J=DQ$. Differentiating $J^\top J=G$ and using symmetry of
the third derivatives of $\phi$ gives
\[
 2\langle\partial_{ij}Q,\partial_kQ\rangle
 =\partial_iG_{jk}+\partial_jG_{ik}-\partial_kG_{ij}
 =\partial_iG_{jk}.
\]
Consequently $J^\top\partial_iJ=\partial_iG/2$ and
$\partial_iJ=JA_i/2$. Differentiation of $A_j$ gives
$\partial_i A_j-\partial_j A_i=-[A_i,A_j]$, so
\[
 0=(\partial_i\partial_j-\partial_j\partial_i)J
 =J[A_i,A_j]/4+J(\partial_i A_j-\partial_j A_i)/2
 =-J[A_i,A_j]/4 .
\]
Since $J$ is invertible, this proves \eqref{eq:chart-commute}.

\textbf{Step 3. A nonseparable counterexample.}
For the mirror in (ii),
\[
 G-I_2=\epsilon
 \begin{pmatrix}
 -\sin x_1(1-\cos x_2)&\cos x_1\sin x_2\\
 \cos x_1\sin x_2&\sin x_1\cos x_2
 \end{pmatrix}.
\]
Thus $cI_2\preceq G\preceq(1+3\epsilon)I_2$ with $c=1-3\epsilon$,
and $\|\nabla^3\phi\|_{\rm F}\le\sqrt{11}\epsilon$.
Since $f=\phi$, $\langle\Delta\nabla f,\Delta\nabla\phi\rangle
=|\Delta\nabla\phi|^2$, so \eqref{eq:dualconstants} gives $m_Z=1$.
For $S(x)=(G(x))^{1/2}$ take the Frobenius inner product of
$S(x)\Delta S+\Delta S\,S(x')=\Delta G$ with $\Delta S$. This gives
\[
 2\sqrt c\,\|\Delta S\|_{\rm F}\le\|\Delta G\|_{\rm F}
 \le\sqrt{11}\epsilon |x-x'|
 \le\sqrt{11}\epsilon c^{-1}|\Delta\nabla\phi| .
\]
Taking the supremum in \eqref{eq:dualconstants} gives
$\kappa_Z\le\sqrt{11/2}\epsilon c^{-3/2}$.
At the origin $G(0)=I_2$ and
\[
 A_1(0)=\epsilon\begin{pmatrix}0&0\\0&1\end{pmatrix},\qquad
 A_2(0)=\epsilon\begin{pmatrix}0&1\\1&0\end{pmatrix},\qquad
 [A_1(0),A_2(0)]=\epsilon^2\begin{pmatrix}0&-1\\1&0\end{pmatrix}\ne0 .
\]
This contradicts \eqref{eq:chart-commute} for any chart near zero.
\end{proof}

For the separable chart \eqref{eq:chart-sep}, we use
$\mathcal M$ defined after Corollary~\ref{cor:complexity} to measure
the gradient error in the Neumann estimate.
The next lemma shows how a bound on this gradient error transfers
the Neumann estimate for $U$ to the interpolant $V$ on every interior box.

\begin{lemma}[Neumann estimate in the isometric chart]\label{le:scaled-box}
Suppose Assumption~\ref{ass:basic} holds on a rectangle with the
separable mirror and chart of \eqref{eq:chart-sep}. Assume
$\Lambda,\eta<\infty$, $\mathcal M\succeq cR^{-2}$ for some $c>0$,
and
\begin{equation}\label{eq:scaled-defect}
 \sigma=\operatorname*{ess\,sup}_{q\in\mathcal Q}
 \left|\left(\mathcal M(q)\right)^{-1/2}\nabla(V-U)(q)\right|<1 .
\end{equation}
Then \eqref{eq:regular} holds on every compact interior box with
\begin{equation}\label{eq:scaled-C}
 C_0=\frac{\exp(\operatorname{osc}(V-U)/2)}{1-\sigma}
      \left(\sqrt{1+\Lambda^2/4}+c^{-1/2}\right).
\end{equation}
\end{lemma}

\begin{proof}
Write $s_i(x_i)=\sqrt{\phi_i''(x_i)}$, $\rho_K=\rho(\cdot\mid K)$
and $L_U=\Delta-\nabla U\cdot\nabla$.
For a smooth function $u$ on a box $K$ with zero normal derivative,
let $w_i(x)=\partial_{q_i}u(Q(x))/s_i(x_i)$.
By \eqref{eq:U} and \eqref{eq:chart-sep},
\begin{align}
 \operatorname{div} w-\nabla f\cdot w
 &=\Delta_q u-\sum_{i=1}^d
       \left(\frac{\partial_i f}{s_i}+\frac{s_i'}{s_i^2}\right)
               \partial_{q_i}u=(L_Uu)\circ Q,\notag\\
 G^{1/2}DwG^{-1/2}
 &=\nabla_q^2u-\operatorname{diag}\left(
           \frac{s_i'}{s_i^2}\partial_{q_i}u\right)
   =\nabla_q^2u-\frac12\mathcal T_x(w),\label{eq:chart-fields}
\end{align}
where the derivatives of $u$ on the right are evaluated at $Q(x)$.
Let $\Omega=Q^{-1}(K^\circ)$, a box by \eqref{eq:chart-sep}.
On a face normal to $e_i$ the Neumann condition gives
$w_i=(\partial_{q_i}u)\circ Q/s_i=0$.
Thus the boundary integral in \eqref{eq:vector} vanishes by
Lemma~\ref{le:weighted-ibp}\textup{(ii)}. The matrix
$G^{1/2}DwG^{-1/2}$ in \eqref{eq:chart-fields} is symmetric, so
$\operatorname{tr}((Dw)^2)=\|G^{1/2}DwG^{-1/2}\|_{\rm F}^2$.
Since $w=G^{-1/2}(\nabla_q u)\circ Q$, we also have
$w^\top H_f w=|\mathcal M^{1/2}\nabla_q u|^2\circ Q$.
Let $A(Q(x))=\mathcal T_x(w(x))$. Substituting
\eqref{eq:chart-fields} into \eqref{eq:vector} gives
\begin{equation}\label{eq:chart-unscaled}
 \int_\Omega |(L_Uu)(Q(x))|^2\,\dd\pi(x)
 =\int_\Omega\left(\left\|\nabla_q^2u-A/2\right\|_{\rm F}^2
        +\left|\mathcal M^{1/2}\nabla_q u\right|^2\right)(Q(x))\,\dd\pi(x).
\end{equation}
Divide both sides of \eqref{eq:chart-unscaled} by
$\pi(\Omega)=\pi(Q^{-1}(K))=\rho(K)>0$.
By \eqref{eq:U}, the change of variables $q=Q(x)$ sends
$\pi(\cdot\mid\Omega)$ to $\rho_K$, and hence
\begin{equation}\label{eq:chart-bochner}
 \left\|L_Uu\right\|_{\rho_K}^2
 =\left\|\nabla_q^2u-A/2\right\|_{\rho_K}^2
   +\left\|\mathcal M^{1/2}\nabla_q u\right\|_{\rho_K}^2 .
\end{equation}
In particular, \eqref{eq:chart-bochner} holds on each interior
box even when $\Lambda=\infty$.

For finite $\Lambda$, by \eqref{eq:variation}, $\|A\|_{\rm F}\le
\Lambda|\mathcal M^{1/2}\nabla_q u|$ pointwise. The triangle
inequality, the Cauchy--Schwarz inequality and
\eqref{eq:chart-bochner} give
\begin{align*}
 \left\|\nabla^2u\right\|_{\rho_K}
 &\le\left\|\nabla^2u-A/2\right\|_{\rho_K}
     +(\Lambda/2)\left\|\mathcal M^{1/2}\nabla u\right\|_{\rho_K}
 \le\sqrt{1+\Lambda^2/4}\,\|L_Uu\|_{\rho_K},\\
 \left\|R^{-1}\nabla u\right\|_{\rho_K}
 &\le c^{-1/2}\left\|\mathcal M^{1/2}\nabla u\right\|_{\rho_K}
 \le c^{-1/2}\left\|L_Uu\right\|_{\rho_K}.
\end{align*}
By \eqref{eq:scaled-defect},
$\|(L_V-L_U)u\|_{\rho_K}\le
\sigma\|\mathcal M^{1/2}\nabla u\|_{\rho_K}$, and hence
\[
(1-\sigma)\|L_Uu\|_{\rho_K}\le\|L_Vu\|_{\rho_K}.
\]
For $s(q)=\omega(q)/\rho(q)$ the ratio $\dd\omega_K/\dd\rho_K$
is $s/\rho_K(s)$. Thus converting the two sides of
\eqref{eq:regular} from $\rho_K$ to $\omega_K$ costs at most
\[
 \left(\frac{\max_{q\in K}s(q)}{\min_{q\in K}s(q)}\right)^{1/2}
 \le\exp(\operatorname{osc}(V-U)/2),
\]
which gives \eqref{eq:scaled-C}.
The cosine approximation in Step~1 of Lemma~\ref{le:transport}
extends the estimate to $H^2(K)$ with zero normal derivative,
since both drifts are bounded on $K$.
\end{proof}

The quantity $A_j(I)$ in \eqref{eq:strip} bounds the rate of change
of each component of $\nabla\bar U$ as $y_j$ varies in $I$.
For example, if
$\bar U(y)=\sum_{i=1}^d U_i(y_i)+J(y)$ with $U_i\in C^2(J_i)$
and $\nabla^2J$ bounded, then
\[
A_j(I)\le\sup_{s\in I}\left|U_j''(s)\right|+
\sup_{y\in R^{-1}\mathcal Q}\left\|\nabla^2J(y)\right\|_{\rm op}.
\]

We use the bounds $A_j(I)$ to choose the mesh widths so that the
grid satisfies both the density and weighted divergence estimates
needed for Theorem~\ref{th:mesh}.

\begin{proposition}[Grid estimates from the smooth potential]\label{pr:design}
Suppose Assumption~\ref{ass:basic} holds on a rectangle with
the separable mirror and chart of \eqref{eq:chart-sep}.
Let $\Lambda<\infty$, $\mathcal M\succeq cR^{-2}$ for some $c>0$
and assume $U$ has compact sublevels. Suppose \eqref{eq:strip} holds
for every $1\le j\le d$ and every compact interval $I\subset J_j$.
For $0<\delta\le\min\{1,\sqrt c/(2d^{3/2})\}$ there is a locally
finite rectangular grid satisfying Assumptions~\ref{ass:interpolant}
and~\ref{ass:grid} with
\begin{equation}\label{eq:grid-design}
 \eta\le2d^2\delta^2,\qquad
 C_0\le2e^{d^2\delta^2}\left(\sqrt{1+\Lambda^2/4}+c^{-1/2}\right).
\end{equation}
\end{proposition}

\begin{proof}
For each $1\le j\le d$, choose an increasing homeomorphism
$\psi_j:\R\to J_j$. For $J_j=\R$, $(a,\infty)$, $(-\infty,b)$
or $(a,b)$, respectively, one can take
$t$, $a+e^t$, $b-e^{-t}$,
and $a+\frac{b-a}{1+e^{-t}}$.

Let $s_{j,k}=\psi_j(k)$ and $I_{j,k}=[s_{j,k},s_{j,k+1}]$ for
$k\in\mathbb Z$. The knots tend to the endpoints of $J_j$ as
$k\to\pm\infty$. By \eqref{eq:strip}, we may subdivide $I_{j,k}$
at the points
\[
 s_{j,k}+\frac{\ell}{N_{j,k}}|I_{j,k}|,
 \qquad 0\le\ell\le N_{j,k},\quad \ell\in\mathbb Z,\qquad
 N_{j,k}=\left\lceil\frac{|I_{j,k}|(1+A_j(I_{j,k}))}{\delta}\right\rceil .
\]
Each compact subset of $J_j$ meets only finitely many $I_{j,k}$
because its inverse image under $\psi_j$ is compact. Each $N_{j,k}$
is finite, so the product grid is locally finite, as is its image
under the invertible map $R$. For each product cell
$C=\prod_{i=1}^d[l_i,u_i]$ in $y$ coordinates, triangulate the
rectangle $RC$ in $q$ coordinates by \eqref{eq:triangulation}
of Section~\ref{sec:discrete}. Since $q=Ry$ and $r_i>0$,
\[
 \frac{q_i-r_i l_i}{r_i u_i-r_i l_i}
 =\frac{y_i-l_i}{u_i-l_i},\qquad
 S_\sigma(RC)=R S_\sigma(C).
\]
Thus the same ordering of fractional coordinates determines the
simplices in both cells. Interpolate $U$ at the vertices of each
$S_\sigma(RC)$ to obtain $V$.

Let $y,z$ belong to one cell with sides contained in
$I_j=I_{j,k_j}$. Then
\begin{equation}\label{eq:design-width}
 |y_j-z_j|\le\frac{|I_j|}{N_{j,k_j}}
 \le\frac{\delta}{1+A_j(I_j)}\le\delta .
\end{equation}
Let $y^{(0)}=y$ and $y^{(j)}=(z_1,\ldots,z_j,y_{j+1},\ldots,y_d)$
for $1\le j\le d$. By the fundamental theorem of calculus along
each segment, followed by \eqref{eq:strip} and \eqref{eq:design-width},
\begin{align}
 \left|\partial_i\bar U(z)-\partial_i\bar U(y)\right|
 &=\left|\sum_{j=1}^d\int_{y_j}^{z_j}
 \partial^2_{y_i y_j}\bar U\left(y^{(j-1)}+(s-y_j)e_j\right)\,\dd s\right|\notag\\
 &\le\sum_{j=1}^d A_j(I_j)|z_j-y_j|\le d\delta .
 \label{eq:design-osc}
\end{align}
Let $\bar V(y)=V(Ry)$. Each simplex has an edge from $v$ to
$v+t e_i$ for each $i$, with $t>0$. Since the interpolant
matches both endpoints, \eqref{eq:design-osc} gives, for $y$ inside that simplex,
\[
 \left|\partial_i\bar V(y)-\partial_i\bar U(y)\right|
 \le t^{-1}\int_0^t
 \left|\partial_i\bar U(v+s e_i)-\partial_i\bar U(y)\right|\,\dd s\le d\delta.
\]
By the chain rule, $|R\nabla_q(V-U)|=|\nabla_y(\bar V-\bar U)|
\le d^{3/2}\delta$ off the faces. For a vertex $v$ of the simplex,
$\bar V(v)=\bar U(v)$ and $|y-v|\le\sqrt d\,\delta$ by
\eqref{eq:design-width}. Integrating within the simplex gives
\[
 \left|\bar V(y)-\bar U(y)\right|
 \le |y-v|\int_0^1\left|\nabla_y\left(\bar V-\bar U\right)(v+s(y-v))\right|\,\dd s
 \le d^2\delta^2 .
\]
The bound extends to the faces by continuity.
Since $U$ has compact sublevels and $\eta\le 2d^2\delta^2$,
Lemma~\ref{le:grid-law}\textup{(i), (iii)} verifies both parts of
Assumption~\ref{ass:interpolant}. Since
$\mathcal M^{-1}\preceq c^{-1}R^2$, we have
$\sigma\le d^{3/2}\delta/\sqrt c\le1/2$. Lemma~\ref{le:scaled-box}
gives \eqref{eq:regular} with the constant in \eqref{eq:grid-design},
which verifies Assumption~\ref{ass:grid} by Lemma~\ref{le:box-field}.
\end{proof}

In dimension one \eqref{eq:strip} holds by continuity of $U''$.

\subsection{The two comparisons under diagonal scaling}\label{app:dense}

\begin{proof}[Proof of Theorem~\ref{th:dense}]
\phantomsection\label{proof:dense}

\textbf{Step 1. Exact dynamics.}
Assumption~\ref{ass:scaling}\textup{(i)} gives
\[
 \|R\|_{\rm op}^2=r_k^2=\frac{a_-g_-}{a_+g_+}\kappa\le\kappa .
\]
Using $H_f\succeq a_-R^{-2}\succeq (a_-/r_k^2)I_d$ from
\eqref{eq:densecurv} and $G\preceq g_+I_d$ in \eqref{eq:S} gives
\[
 \max(S_G,S_{I_d})\le r_k\sqrt{\max(g_+,1)/a_-}\le C\sqrt\kappa .
\]
By \eqref{eq:scaled} and $\nabla\mathcal F(0)=0$,
\[
a_-|z|^2/2\le\mathcal F(z)-\mathcal F(0)\le a_+|z|^2/2.
\]
Writing the initial density ratio in the $z$ coordinates gives
\begin{align*}
 F(Rz)&=\frac{\ind_{B(-D_0 e,1)}(z)}{|B(0,1)|}
   e^{\mathcal F(z)-\mathcal F(0)}
   \int_{\R^d}e^{\mathcal F(0)-\mathcal F(w)}\,\dd w\\
 &\le\frac{(2\pi/a_-)^{d/2}}{|B(0,1)|}
        \exp\!\left(a_+(D_0+1)^2/2\right)=:H_0 .
\end{align*}
Thus \eqref{eq:warmL2} yields $\|F\|_\pi\le\sqrt{H_0}$
independently of $\kappa$.

The uniformly convex mirror on $\R^d$ satisfies Assumption~\ref{ass:legendre}.
By the chain rule, \eqref{eq:metricder} and the Cauchy--Schwarz
inequality, for $z=R^{-1}x$ we have
\begin{align}
 \|D_vG(x)\|_{\rm F}
 =\left\|\sum_{i=1}^d \left(R^{-1}v\right)_i\,\partial_{z_i}\mathcal G(z)\right\|_{\rm F}
 \le L_0\sum_{i=1}^d \left|\left(R^{-1}v\right)_i\right|\le\sqrt d\,L_0\left|R^{-1}v\right|\le\sqrt d\,L_0|v| .
 \label{eq:scaled-metric-derivative}
\end{align}
Using \eqref{eq:scaled}, \eqref{eq:scaled-metric-derivative} and
\eqref{eq:densecurv}, we obtain
\begin{equation}\label{eq:scaled-variation}
 \left\|G^{-1/2}(D_vG)G^{-1/2}\right\|_{\rm F}
 \le \frac{\sqrt d L_0}{g_-}\left|R^{-1}v\right|
 \le\frac{\sqrt d L_0}{g_-\sqrt{a_-}}\sqrt{v^\top H_f v}.
\end{equation}
Let $\Lambda_0=\sqrt d L_0/(g_-\sqrt{a_-})$,
$m=a_+/(g_-\kappa)$ and $M=a_+/g_-$. The lower bound in
\eqref{eq:densecurv} verifies Assumption~\ref{ass:relative} with this $m$.
Combining \eqref{eq:scaled-variation} with the upper bound
$H_f\preceq MG$ in \eqref{eq:densecurv} gives
\[
 \|\mathcal T_x(v)\|_{\rm F}\le\Lambda_0\sqrt{v^\top H_f v}
 \le\Lambda_0\sqrt M\,|v|_x ,
\]
verifying \eqref{eq:metricK} with $K=\Lambda_0\sqrt M$.
With this $\Lambda_0$ in \eqref{eq:directD},
the first inequality in \eqref{eq:exactscale} of
Corollary~\ref{cor:complexity}\textup{(i)} gives
\[
 \max_{B\in\{G,I_d\}}\mathcal W_{2,B}(\nu_t,\pi)
 \le C\sqrt\kappa\,e^{-ct/\sqrt\kappa}.
\]
Thus $t\ge c^{-1}\sqrt\kappa\log_+(C\sqrt\kappa/\eps)$ suffices.
The second inequality in \eqref{eq:exactscale} gives
$n=\mathcal O_\eps(\log\kappa)$ exact iterations. Their total time
is at most $4n/\sqrt m=\mathcal O_\eps(\sqrt\kappa\log\kappa)$
by Theorem~\ref{th:exact}\ref{it:exact-cost}.
This proves part~\ref{it:dense-exact}.

\textbf{Step 2. UMLA for constant $G$.}
For constant $G$, the map $Q(x)=O^\top G^{1/2}x$ in
Theorem~\ref{th:dense}\textup{(ii)} satisfies Assumption~\ref{ass:chart}
since it is invertible and
\[
(DQ)^\top DQ=G^{1/2}OO^\top G^{1/2}=G.
\]
Let $A=G^{-1/2}R^{-1}$. Since $A$ is invertible,
$A^{-1}(AA^\top)A=A^\top A$. By \eqref{eq:scaled},
\begin{equation}\label{eq:scaled-sandwich}
 g_+^{-1}R^{-2}\preceq A^\top A=R^{-1}G^{-1}R^{-1}
 \preceq g_-^{-1}R^{-2}.
\end{equation}
For a symmetric matrix $B$ with eigenvalues in nondecreasing order,
let $E$ range over linear subspaces of $\R^d$. The Courant--Fischer
minimax formula reads
\begin{equation}\label{eq:minmax}
 \lambda_j(B)=
 \min_{\dim E=j}\ \max_{0\ne v\in E}\frac{v^\top Bv}{|v|^2},
 \qquad 1\le j\le d .
\end{equation}
Indeed, the span of the first $j$ orthonormal eigenvectors attains
$\lambda_j(B)$ as its maximum, and every $j$-dimensional subspace
meets the span of the last $d-j+1$ eigenvectors nontrivially.
Applying \eqref{eq:minmax} to the three quadratic forms in
\eqref{eq:scaled-sandwich} and using the similarity of $A^\top A$
and $AA^\top$ gives
\[
 \frac{\lambda_j(R^{-2})}{g_+}\le\lambda_j\left(A^\top A\right)
 =\lambda_j\left(AA^\top\right)\le\frac{\lambda_j(R^{-2})}{g_-}.
\]
With the ordering of $O$ in Theorem~\ref{th:dense}\textup{(ii)},
$\Delta=O^\top AA^\top O$ therefore satisfies
\[
R^{-2}/g_+\preceq\Delta\preceq R^{-2}/g_-.
\]
Since $\log\det G$ is constant, \eqref{eq:U} and \eqref{eq:densecurv}
give
\[
 a_-\Delta\preceq\nabla_q^2U
 =O^\top G^{-1/2}H_f(x)G^{-1/2}O\preceq a_+\Delta .
\]
Combining the two matrix bounds yields
\begin{equation}\label{eq:anis}
 c R^{-2}\preceq\nabla_q^2 U\preceq C R^{-2},\qquad
 c=a_-/g_+,\quad C=a_+/g_- .
\end{equation}
Work in the $q$ coordinates with the identity metric, mirror
$|q|^2/2$ and target potential $U$. Then $\Lambda=0$,
$\mathcal M=\nabla_q^2 U$, and the lower bound in \eqref{eq:anis}
gives compact sublevels. The upper bound in \eqref{eq:anis} gives
$\nabla_u^2[U(Ru)]\preceq CI_d$, so $A_j(I)\le C$ in \eqref{eq:strip}.
The uniform grid of width $\delta$ in $u=R^{-1}q$ meets the
mesh condition in the proof of Proposition~\ref{pr:design} with
$\delta'=(1+C)\delta$, since $\delta\le\delta'/(1+A_j(I))$.
For $\delta'\le\min\{1,\sqrt c/(2d^{3/2})\}$,
Proposition~\ref{pr:design} therefore gives Assumptions~\ref{ass:interpolant}
and~\ref{ass:grid} with $\eta\le C_*\delta^2$ and $C_0\le C_*$
by \eqref{eq:grid-design}, where $C_*$ depends only on $d,c,C$.
Together with the initial density bound, \eqref{eq:gridnormalizer}
and \eqref{eq:initial-grid-bound}, these estimates verify Assumption~\ref{ass:meshscale} for the original
chart. Applying Corollary~\ref{cor:complexity}\textup{(iii)} with
$r=r_k\asymp\sqrt\kappa$, $h=2$ and the bounds on $S_G,S_{I_d}$ from Step~1
proves part~\ref{it:dense-umla}.

\textbf{Step 3. Lower bounds for the overdamped diffusion and MLA.}
For parts~\ref{it:dense-od} and~\ref{it:dense-mla}, let $y=\nabla\phi(x)$ and
$V_*(y)=\phi^*(y)-\phi^*(\nabla\phi(0))$.
By \eqref{eq:scaled}, $\nabla^2\phi(x)=G(x)\succeq g_-I_d$, so
$\phi$ is $g_-$-strongly convex. For each fixed $y\in\R^d$,
\[
 \phi(x)-y^\top x
 \ge\phi(0)+(\nabla\phi(0)-y)^\top x+\frac{g_-}{2}|x|^2
 \longrightarrow+\infty\qquad(|x|\to\infty).
\]
Thus $\phi(x)-y^\top x$ has a unique minimizer $x(y)$ satisfying
$\nabla\phi(x(y))=y$, and $\nabla\phi$ maps $\R^d$ bijectively
onto $\R^d$. Since $G(x)$ is invertible, the inverse function
theorem \cite[Theorem~8.3]{Munkres} and differentiation of
$\phi^*(y)=y^\top x(y)-\phi(x(y))$ give
\begin{equation}\label{eq:dual-hessian}
 \nabla V_*(y)=x(y),\qquad
 0\prec\nabla^2V_*(y)=Dx(y)=G(x(y))^{-1}\preceq I_d/g_- .
\end{equation}
Let $y_*=\nabla\phi(0)$. Since $V_*(y_*)=0$ and $x(y_*)=0$,
\eqref{eq:dual-hessian} gives
\[
 0\le V_*(y)\le\frac{|y-y_*|^2}{2g_-},\qquad
 |x(y)|\le\frac{|y-y_*|}{g_-}.
\]
Set
$\overline H(x):=\int_0^1 H_f(tx)\dd t$.
By \eqref{eq:densecurv},
\[
 \nabla f(x)=\overline H(x)x,\qquad
 |\nabla f(x)|^2\le a_+ x^\top\nabla f(x),\qquad
 x^\top\nabla f(x)\ge a_-|R^{-1}x|^2 .
\]
By \eqref{eq:mla}, \eqref{eq:scaled} and $|\nabla f(x)|\le a_+|x|$,
\begin{align*}
 \E[|y^+-y_*|^2\mid x]
 &=|y-y_*-\alpha\nabla f(x)|^2+2\alpha\operatorname{tr}G(x)\\
 &\le (1+\alpha a_+/g_-)^2|y-y_*|^2+2\alpha d g_+ .
\end{align*}
Since the initial law has bounded support, induction gives finite
second moments for both $Y_j$ and $X_j=x(Y_j)$ at every finite step.
Taylor's inequality with \eqref{eq:dual-hessian} and the conditional
covariance in \eqref{eq:mla} imply
\begin{align*}
 \E[V_*(y^+)\mid x]
 &\le V_*(y)-\alpha x^\top\nabla f(x)
  +\frac{\alpha^2|\nabla f(x)|^2+2\alpha\operatorname{tr}G(x)}{2g_-}\\
 &\le V_*(y)-\alpha a_-(1-\bar\alpha a_+/(2g_-))|z|^2
          +\alpha d g_+/g_- .
\end{align*}
Initially, $|x|\le r_k(D_0+1)\le\sqrt\kappa(D_0+1)$, so \eqref{eq:scaled} gives
\[
V_*(y)\le |y-y_*|^2/(2g_-)\le g_+^2|x|^2/(2g_-)
\le g_+^2\kappa(D_0+1)^2/(2g_-).
\]
With $t_n=\sum_{j=1}^n\alpha_j$, $Z_j=R^{-1}X_j$ and
$\chi=a_-(1-\bar\alpha a_+/(2g_-))>0$, summing the conditional
inequality and using $V_*\ge0$ yields
\begin{equation}\label{eq:dissipation}
 \chi\sum_{j=1}^n\alpha_j\E\left[|Z_{j-1}|^2\right]
 \le \E[V_*(Y_0)]+(d g_+/g_-)t_n\le C(\kappa+t_n).
\end{equation}

For the diffusion \eqref{eq:od}, let $S(x)=G(x)^{1/2}$.
As in the proof of Proposition~\ref{pr:variation}, differentiating
$S^2=G$ gives $S(D_vS)+(D_vS)S=D_vG$. In an orthonormal eigenbasis
of $G(x)$ with eigenvalues $\lambda_i\ge g_-$, \eqref{eq:scaled}
and \eqref{eq:scaled-metric-derivative} yield
\begin{equation}\label{eq:scaled-root}
 \|D_vS(x)\|_{\rm F}^2
 =\sum_{i,j=1}^d
 \frac{|(D_vG(x))_{ij}|^2}{(\sqrt{\lambda_i}+\sqrt{\lambda_j})^2}
 \le\frac{\|D_vG(x)\|_{\rm F}^2}{4g_-}
 \le\frac{dL_0^2}{4g_-}|v|^2 .
\end{equation}
For $x=\nabla\phi^*(y)$ and $x'=\nabla\phi^*(y')$,
$\nabla^2\phi^*\preceq I_d/g_-$ gives $|x-x'|\le |y-y'|/g_-$.
Integrating \eqref{eq:densecurv} and \eqref{eq:scaled-root}
along $[x,x']$ gives the global Lipschitz bounds
\begin{align*}
 |\nabla f(x)-\nabla f(x')|&\le a_+|x-x'|\le (a_+/g_-)|y-y'|,\\
 \left\|\sqrt2 S(x)-\sqrt2 S(x')\right\|_{\rm F}
 &\le\frac{\sqrt d\, L_0}{\sqrt{2g_-}}|x-x'|
 \le\frac{\sqrt d\, L_0}{\sqrt2\,g_-^{3/2}}|y-y'| .
\end{align*}
Consequently the solution is global with finite second moments on
compact time intervals. With $Z_t=R^{-1}X_t$, It\^o's formula gives
\[
 \dd V_*(Y_t)=
 \left(d-X_t^\top\nabla f(X_t)\right)\dd t+
 \sqrt2\,X_t^\top\left(G(X_t)\right)^{1/2}\dd B_t .
\]
The trace term is $\operatorname{tr}(G^{-1}G)=d$. The martingale
has mean zero since
\[
 2\int_0^t \E\left[X_s^\top G(X_s)X_s\right]\,\dd s
 \le 2g_+t\sup_{0\le s\le t}\E\left[|X_s|^2\right]<\infty .
\]
Using $V_*\ge0$ and the initial bound gives
\begin{equation}\label{eq:od-diss}
 a_-\int_0^t\E[|Z_s|^2]\dd s\le\E[V_*(Y_0)]+dt\le C(\kappa+t).
\end{equation}

Consider $\ell(x)=e^\top(\nabla\phi(x)-\nabla\phi(0))/r_k$.
Integrating \eqref{eq:scaled} along line segments gives
\[
 \ell(-D_0r_k e)\le-g_-D_0,\qquad
 |\ell(x)-\ell(x')|\le(g_+/r_k)|x-x'| .
\]
Since $|X_0+D_0r_k e|\le r_k$, we have
$\E[\ell(X_0)]\le-g_-D_0+g_+$. Integrating
$\operatorname{div}(z e^{-\mathcal F(z)})$ over $B(0,A)$ gives
\[
 \int_{B(0,A)}\left(d-z^\top\nabla\mathcal F(z)\right)e^{-\mathcal F(z)}\dd z
 = A\int_{\partial B(0,A)}e^{-\mathcal F(z)}\dd S
 \le C A^d e^{-a_- A^2/2}\longrightarrow0 .
\]
By the dominated convergence theorem,
\[
d=\E_\pi\left[Z^\top\nabla\mathcal F(Z)\right]\ge a_-\E_\pi[|Z|^2],
\]
for $Z=R^{-1}X$. Thus $|\pi\ell|\le g_+\E_\pi[|Z|]\le g_+\sqrt{d/a_-}$ and the
initial mean gap is at least two. Since
$|e^\top\nabla f(x)|=|e^\top\nabla\mathcal F(z)|/r_k
\le a_+|z|/r_k$ and $r_k^2\asymp\kappa$, centering the Gaussian innovations in
\eqref{eq:mla} and applying the Cauchy--Schwarz inequality with
\eqref{eq:dissipation} gives
\[
 \left|\E[\ell(X_n)]-\E[\ell(X_0)]\right|
 \le\frac{a_+}{r_k^2}\sum_{j=1}^n\alpha_j\E\left[|Z_{j-1}|\right]
 \le\frac C\kappa\sqrt{t_n(\kappa+t_n)} .
\]

Taking expectations in \eqref{eq:od} along $e$ and using
\eqref{eq:od-diss} gives the continuous counterpart
\[
 \left|\E[\ell(X_t)]-\E[\ell(X_0)]\right|
 \le\frac{a_+}{r_k^2}\int_0^t\E[|Z_s|]\dd s
 \le\frac C\kappa\sqrt{t(\kappa+t)} .
\]
Both upper bounds are at most one when the respective elapsed
time $t_n$ or $t$ is at most $c_1\kappa$ with $c_1$ sufficiently small.
By the Lipschitz bound on $\ell$, for $\nu=\mu_n$ or $\mu_t^{\rm od}$ and $\lambda\in\Pi(\nu,\pi)$,
\[
 1\le |\nu\ell-\pi\ell|
 \le\frac{g_+}{r_k}
 \left(\int_{\R^d\times\R^d}|x-x'|^2\,\dd\lambda(x,x')\right)^{1/2}.
\]
Taking the infimum over $\lambda$ gives $\WE(\nu,\pi)\ge r_k/g_+$.
By \eqref{eq:scaled} and \eqref{eq:wass}, $\WG(\nu,\pi)\ge\sqrt{g_-}\,\WE(\nu,\pi)$.
With $c_2=\sqrt{a_-g_-/(a_+g_+)}\,\min\{1,\sqrt{g_-}\}/g_+$, this proves
\eqref{eq:dense-lower} in part~\ref{it:dense-od} for $\nu=\mu_t^{\rm od}$
when $t\le c_1\kappa$, and \eqref{eq:dense-mla-lower} in
part~\ref{it:dense-mla} for $\nu=\mu_n$ when $t_n\le c_1\kappa$.
\end{proof}

\subsection{Interacting models and their grids}\label{app:models}

We estimate each interaction after scaling by the one-dimensional
curvatures $h_i=g_i''$. This gives the Hessian comparison used in
Lemma~\ref{le:models} even for a complete interaction graph.

\begin{lemma}[Derivatives of the interaction]\label{le:model-derivatives}
In Example~\ref{ex:models}, let $D=\operatorname{diag}(h_1,\ldots,h_d)$.
\begin{claims}
\item For each $1\le i\le d$ and $x_i\in J$,
\[
 |b_i|\le1,\qquad |b_i'|\le\sqrt{h_i},\qquad |b_i''|\le h_i .
\]
\item The interaction in \eqref{eq:coupled} satisfies
\begin{align}
 \left|D^{-1/2}\nabla\mathcal I\right|&\le\sqrt2/5,\qquad
 \left\|D^{-1/2}\left(\nabla^2\mathcal I\right)D^{-1/2}\right\|_{\rm op}\le2/5,
 \label{eq:feature-derivatives}\\
 \left\|D^{-1/2}(H_f-D)D^{-1/2}\right\|_{\rm op}&\le5/8 .
 \label{eq:feature-perturbation}
\end{align}
\end{claims}
\end{lemma}
\begin{proof}
For (i), all features in Example~\ref{ex:models} have absolute
value at most one. For the three hyperbolic tangent features,
$h_i(x_*)\le h_i(x)$, $|\tanh'|\le1$ and
$|\tanh''|\le4/(3\sqrt3)$. The chain rule gives
$|b_i'|\le\sqrt{h_i(x_*)}$ and
$|b_i''|\le4h_i(x_*)/(3\sqrt3)$.
For Gamma let $R=\sqrt B/r\ge\sqrt2$. Since $h_i=R^2/x^2$,
\[
 \frac{|b_i'|}{\sqrt{h_i}}=\frac{x}{R(1+x)^2}\le1,\qquad
 \frac{|b_i''|}{h_i}=\frac{2x^2}{R^2(1+x)^3}\le1 .
\]
For orthant entropy, $t=x/r^2$ and $h_i=1/(r^4t)$ give
\[
 \frac{|b_i'|}{\sqrt{h_i}}=\frac{\sqrt t}{(1+t)^2}\le1,\qquad
 \frac{|b_i''|}{h_i}=\frac{2t}{(1+t)^3}\le1 .
\]

For (ii), let $B_{ij}(x)=b_i(x_i)b_j(x_j)$ for $i<j$.
The only possibly nonzero entries of $D^{-1/2}\nabla B_{ij}$
are $b_i'b_j/\sqrt{h_i}$ and $b_ib_j'/\sqrt{h_j}$.
The corresponding block of $D^{-1/2}(\nabla^2 B_{ij})D^{-1/2}$ is
\[
 \begin{pmatrix}
 b_i'' b_j/h_i & b_i'b_j'/\sqrt{h_ih_j}\\
 b_i'b_j'/\sqrt{h_ih_j} & b_i b_j''/h_j
 \end{pmatrix}.
\]
By (i), all these entries have absolute value at most one.
The gradient norm is at most $\sqrt2$ and the operator norm of
the block is bounded by its Frobenius norm, at most $2$.
Summing with weights $\eta_{ij}$ of total mass $1/5$ proves
\eqref{eq:feature-derivatives}. Since $1+\mathcal I\ge4/5$ and
\[
 H_f-D=-\frac{\nabla^2\mathcal I}{1+\mathcal I}
       +\frac{\nabla\mathcal I\,\nabla\mathcal I^\top}{(1+\mathcal I)^2},
\]
\eqref{eq:feature-derivatives} gives
\begin{align*}
 \left\|D^{-1/2}\left(H_f-D\right)D^{-1/2}\right\|_{\rm op}
 \le \frac{\|D^{-1/2}(\nabla^2\mathcal I)D^{-1/2}\|_{\rm op}}{1+\mathcal I}
     +\frac{|D^{-1/2}\nabla\mathcal I|^2}{(1+\mathcal I)^2}\le \frac{2/5}{4/5}+\frac{2/25}{(4/5)^2}=\frac58 .
\end{align*}
This completes the proof.
\end{proof}

\paragraph{The joint simplex mesh}
Write $u_i=q_i/r_i$ and denote the image interval for $u_i$
by $I_i$. With $x_i(u_i)=Q_i^{-1}(r_i u_i)$, write the potential
\eqref{eq:U} as
$U(q)=\sum_{i=1}^d U_i(u_i)+J(u)$,
with
\begin{align*}
 J(u)=-\log(1+\mathcal I(x(u))),
 \qquad
 U_i(u_i)=g_i(x_i(u_i))+\frac12\log G_{ii}(x_i(u_i)).
\end{align*}
Choose the additive constants in $g_i$ so that $U_i(0)=0$.
The grid in \eqref{eq:grid} and the triangulation in
Section~\ref{sec:discrete} determine the interpolant $V$.
The next lemma bounds the interpolation error and its first
derivatives, including near the ends of the intervals $I_i$.

\begin{lemma}[Marginal densities and joint interpolation]\label{le:shape}
Let $p_i$ be the normalized density proportional to $e^{-U_i}$ on
$I_i$. Uniformly in $\kappa\ge208/3$, $p_i$ is bounded above and below
by positive constants on $[-2,2]$. For $0<\delta\le1$, writing
$\partial_{u_i}$ for differentiation after substituting $q_i=r_i u_i$,
we have
\begin{align}
 U_i''&\ge -C-(U_i')^2/4,\qquad
 |\nabla_u J|\le\sqrt2/4,\label{eq:curvature}\\
 \|V-U\|_\infty&\le C_d\delta^2,\qquad
 |\partial_{u_i}(V-U)|\le C_d\delta(1+|U_i'|)
                    \quad\text{off faces}.\label{eq:interpolation}
\end{align}
Both $U$ and $V$ have compact sublevel sets.
\end{lemma}

\begin{proof}
\textbf{Step 1. Density bounds.}
In the scalar calculations write $U,p,V$ for $U_i,p_i$ and
the linear interpolant of $U_i$, and let $I=I_i$. In each row
$[-2,2]\subset I$. We reduce the density estimates to the bounds
\begin{equation}\label{eq:scalar-slopes}
 \sup_{|u|\le2}\left(|U'(u)|+|U''(u)|\right)\le C,\qquad
 \operatorname{sign}(u)U'(u)\ge c
 \quad(u\in I,\ |u|\ge1),
\end{equation}
where $c,C>0$ are independent of $\kappa$. Indeed, under
\eqref{eq:scalar-slopes}, $|U(u)|\le C|u|$ for $|u|\le2$ and
$U(u)\ge-C+c(|u|-1)$ for $|u|\ge1$. Hence
\[
 2e^{-C}\le\int_{-1}^1 e^{-U(u)}\,\dd u
 \le\int_I e^{-U(u)}\,\dd u\le 2e^C(1+c^{-1}).
\]
Thus $p$ is uniformly bounded above and away from zero on $[-2,2]$.
For $0\le s\le t$ with $\pm t\in I$, integrating the outward
derivative in \eqref{eq:scalar-slopes} gives
$U(\pm t)-U(\pm s)\ge c(t-s)-(C+c)$. Hence
\begin{equation}\label{eq:tails}
 p(\pm t)\le e^{C+c}e^{-c(t-s)}p(\pm s).
\end{equation}

\textbf{Step 2. Scalar potentials for the five models.}
We verify \eqref{eq:scalar-slopes} using \eqref{eq:U} and
Table~\ref{tab:models}.

\emph{Gaussian model.} Here $U=u^2/2$, so $U'=u$ and $U''=1$.

\emph{Gamma model.} For Gamma and Beta models, let $R=\sqrt B/r\ge\sqrt2$,
so $a=1+R^2$ and $I=\R$. In the Gamma case, \eqref{eq:U} yields
\begin{equation}\label{eq:gammaU}
 U=a\left(e^{u/R}-1-u/R\right),\quad
 U'=(a/R)\left(e^{u/R}-1\right),\qquad U''=(a/R^2)e^{u/R}.
\end{equation}
Since $1\le a/R^2\le3/2$, we have
$e^{-\sqrt2}\le U''\le (3/2)e^{\sqrt2}$ on $[-2,2]$.
Integrating from $U'(0)=0$ and using convexity gives \eqref{eq:scalar-slopes}.

\emph{Beta model.} By \eqref{eq:beta}, $u=R A(z)$, $1/\sqrt2\le A'(z)\le1$ and
$\dd w/\dd z=-w\tanh(z/2)$. In \eqref{eq:U} the metric is
$B D(z)/w^2$, so
\begin{equation}\label{eq:betaU}
 U=-a\log(4w)+\frac12\log(2D(z)),\qquad
 U'=\frac{(a+w/D(z))\tanh(z/2)}{R\sqrt{D(z)}} .
\end{equation}
Let $T=\tanh(z/2)$. From \eqref{eq:beta}, $T'=2w$, $D'=2wT$
and $T^2=2D-1$, where primes on functions of $z$ denote
$z$-derivatives. Hence
\[
 \frac{\dd}{\dd z}\frac{w}{D}=-\frac{wT}{D^2},\qquad
 \frac{\dd}{\dd z}\frac{T}{\sqrt D}
 =\frac{w(2D-T^2)}{D^{3/2}}=\frac{w}{D^{3/2}} .
\]
Differentiating \eqref{eq:betaU} with $\dd z/\dd u=1/(R\sqrt D)$
and using $0<w\le1/4$, $1/2\le D\le1$ and $T^2\le D$ yields
\begin{equation}\label{eq:beta-curvature}
 0\le\frac{w(a-1)}{R^2D^2}\le
 U''=\frac{w}{R^2D^2}\left(a+\frac{w-T^2}{D}\right)
 \le\frac{a+1/2}{R^2}\le\frac74 .
\end{equation}
For $|u|\le1$, $|z|\le\sqrt2|u|/R\le1$. Hence
$U''\ge w/D^2\ge 1/(4\cosh^2(1/2))$ there.
Since $U'(0)=0$, integration and convexity give \eqref{eq:scalar-slopes}.

\emph{Orthant entropy.} Let $v_*=u+2\sqrt{32}>0$. Then $t=v_*^2/4$
and \eqref{eq:U} becomes
\[
 U=t(\log(t/32)-1)+32-\frac12\log(t/32),
 \qquad U'=\frac12 v_*\log(t/32)-1/v_*.
\]
These functions are independent of $r$ and smooth on $[-2,2]$.
For $u\le-1$, $U'\le-1/(2\sqrt{32})$. For $u\ge1$,
$\log(1+s)\ge s/(1+s)$ for $s\ge0$ gives
$v_*\log(v_*/(2\sqrt{32}))\ge u$, so $U'\ge1-1/(2\sqrt{32})$.

\emph{Binary entropy.} Let
$R=\sqrt H/r\ge\sqrt{32}$, $z=u/R\in(-\pi/2,\pi/2)$. Here
$x=(1+\sin z)/2$ and
\begin{equation}\label{eq:binU}
 U=R^2(j(x)+\log2)-\log\cos z,\qquad
 U'=R\cos z\,\operatorname{artanh}(\sin z)+\tan z/R .
\end{equation}
The derivative of $\cos z\,\operatorname{artanh}(\sin z)$ is
$1-\sin z\,\operatorname{artanh}(\sin z)$, bounded for
$|z|\le2/\sqrt{32}$. Thus $U''$ is uniformly bounded there
and $U'(0)=0$. For $0\le z\le\pi/4$,
$\operatorname{artanh}(\sin z)\ge z$ by differentiation, so
$U'\ge u/\sqrt2$. For $\pi/4\le z<\pi/2$, \eqref{eq:binU} gives
\[
U'\ge c(R\cos z+1/(R\cos z))\ge2c.
\]
Symmetry gives the other half.

\textbf{Step 3. Estimates for the nonuniform grids.}
Suppress the coordinate index in \eqref{eq:grid} and write
$\Psi=\Psi_i$, $z_j=\Psi(j\delta)$. For $u=\Psi(s)$ let
$m_\Psi(u)=\Psi'(s)$. By \eqref{eq:grid},
$0<m_\Psi\le1$ and $\log \Psi'$ has uniformly bounded one-sided
derivatives. We verify
\begin{equation}\label{eq:mgrid}
 |U''|m_\Psi^2\le C,\qquad |U''|m_\Psi\le C(1+|U'|).
\end{equation}
\emph{Gaussian and Beta.} Here $m_\Psi=1$ and $|U''|\le C$ by Step~2.

\emph{Gamma.} Here $m_\Psi=e^{-u_+/(2R)}$ and
\[
 U''m_\Psi^2\le a/R^2,\qquad U''=a/R^2+U'/R .
\]

\emph{Orthant entropy.} Differentiating $U'$ in Step~2 gives
\begin{equation}\label{eq:orthant-curvature}
 U''=1+\frac12\log(v_*^2/128)+\frac1{v_*^2}.
\end{equation}
For $u\le0$ we have $m_\Psi=v_*/D_*$, so
\[
 |U''|m_\Psi^2\le C,\qquad |U''|m_\Psi\le C/v_*\le C|U'|
\]
by the boundedness of $v_*^2\log v_*$ and the formula for $U'$
on this finite interval. For $u\ge0$, $1/m_\Psi=1+u/(2D_*)$,
so $|U''|m_\Psi\le C$.

\emph{Binary entropy.} Here $m_\Psi=\cos z$ with $z=u/R$.
Differentiating \eqref{eq:binU} gives
\begin{equation}\label{eq:binary-curvature}
 U''=1-\sin z\,\operatorname{artanh}(\sin z)+1/(R^2\cos^2 z).
\end{equation}
Since $\cos z\,|\operatorname{artanh}(\sin z)|\le C$ and
$\sec z\le1+|\tan z|$, we have
$|U''|m_\Psi^2\le C$ and
\[
|U''|m_\Psi\le C+|\tan z|/R^2
\le C(1+|U'|),
\]
proving \eqref{eq:mgrid}.

\textbf{Step 4. Scalar interpolation errors.}
Let $K=[z_j,z_{j+1}]$. Since the oscillation of $\log\Psi'$ on
$[j\delta,(j+1)\delta]$ is at most $C\delta$ by \eqref{eq:grid},
for each $u\in K$ we have
\begin{equation}\label{eq:scalar-width}
 |K|=\int_{j\delta}^{(j+1)\delta}\Psi'(s)\,\dd s
 \le\delta e^{C\delta}m_\Psi(u).
\end{equation}
For $z_j<u<z_{j+1}$, the linear interpolation remainder is
\begin{equation}\label{eq:scalar-remainder}
 U(u)-V(u)=\frac12 U''(\xi_u)(u-z_j)(u-z_{j+1}),
 \qquad \xi_u\in(z_j,z_{j+1}).
\end{equation}
Indeed, choose $\lambda$ so that
$U(y)-V(y)-\lambda(y-z_j)(y-z_{j+1})$ vanishes at $y=u$.
It also vanishes at both endpoints, so two applications of Rolle's
theorem give $U''(\xi_u)=2\lambda$.
Since $(u-z_j)(z_{j+1}-u)\le |K|^2/4$ and $0<\delta\le1$,
\eqref{eq:scalar-remainder}, \eqref{eq:scalar-width} and \eqref{eq:mgrid} give
\[
 \sup_{u\in K}|V(u)-U(u)|
 \le \frac18 |K|^2\sup_{y\in K}|U''(y)|
 \le C\delta^2\sup_{y\in K}(m_\Psi(y))^2|U''(y)|\le C\delta^2 .
\]
By the second bound of \eqref{eq:mgrid},
$\log(1+|U'(\Psi(s))|)$ is locally absolutely continuous with
derivative bounded by $C$ in absolute value almost everywhere.
Thus for $y,u\in K$,
\[
1+\left|U'(y)\right|\le e^{C\delta}\left(1+\left|U'(u)\right|\right).
\]
Using the secant slope for $V'$ and \eqref{eq:mgrid} once more,
for $u$ in the interior of $K$ we obtain
\begin{align*}
 \left|V'(u)-U'(u)\right|
 &\le\frac1{|K|}\int_K|U'(y)-U'(u)|\,\dd y\\
 &\le\int_{j\delta}^{(j+1)\delta}
       |U''(\Psi(s))|\Psi'(s)\,\dd s
 \le C\delta\left(1+|U'(u)|\right).
\end{align*}

\textbf{Step 5. Lower curvature bounds and confinement.}
The Gaussian potential has $U''=1$, and \eqref{eq:gammaU} and
\eqref{eq:beta-curvature} give $U''\ge0$ for Gamma and Beta.
For orthant entropy, let $h(v)=1+\frac12\log(v^2/128)+v^{-2}$
for $v>0$. By \eqref{eq:orthant-curvature},
\[
 h'(v)=\frac{v^2-2}{v^3},\qquad
 U''=h(v_*)\ge h(\sqrt2)=\frac32-\log8 .
\]
For binary entropy, the two terms of $U'$ in \eqref{eq:binU} have
the same sign. Combining their product with \eqref{eq:binary-curvature}
gives
\begin{align*}
 (U')^2&\ge 4(R\cos z\,\operatorname{artanh}(\sin z))(\tan z/R)
 =4\sin z\,\operatorname{artanh}(\sin z),\\
 U''&\ge 1+\frac1{R^2\cos^2 z}-\frac14(U')^2 .
\end{align*}
These bounds prove the first inequality in \eqref{eq:curvature}
with $C=\log8-3/2$ in all five models. At infinite endpoints
\eqref{eq:scalar-slopes} gives $U\to+\infty$. At the finite
endpoints the terms $-\frac12\log(t/32)$ for orthant entropy and
$-\log\cos z$ in \eqref{eq:binU} diverge while the other terms stay bounded.

\textbf{Step 6. Interaction terms and joint interpolation.}
Let $\widehat{\mathcal I}(u)=\mathcal I(x(u))$ and
$D=\operatorname{diag}(h_1,\ldots,h_d)$. Since
$Q_i'=\sqrt{G_{ii}}$ and $h_i=G_{ii}/r_i^2$,
$x_i'(u_i)=h_i^{-1/2}$ and $x_i''(u_i)=-h_i'/(2h_i^2)$.
The chain rule gives
\begin{equation}\label{eq:interaction-chain}
 \nabla_u\widehat{\mathcal I}=D^{-1/2}\nabla_x\mathcal I,
 \qquad
 \nabla_u^2\widehat{\mathcal I}
 =D^{-1/2}(\nabla_x^2\mathcal I)D^{-1/2}
 -\operatorname{diag}\!\left(\frac{h_i'\partial_i\mathcal I}{2h_i^2}\right).
\end{equation}
By \eqref{eq:coupled}, $|\partial_i\mathcal I|\le |b_i'|/5$.
For Gaussian the diagonal correction vanishes. For Gamma and Beta,
Lemmas~\ref{le:model-derivatives}\textup{(i)} and~\ref{le:models}\textup{(iv)} give
\[
 \frac{|h_i'b_i'|}{2h_i^2}
 \le\frac{|h_i'|}{2h_i^{3/2}}
 =\frac{r_i|\phi_i^{(3)}|}{2(\phi_i'')^{3/2}}
 \le\frac{r_i}{\sqrt B}\le1.
\]
For orthant entropy $h_i=1/(r_i^2 x_i)$ and
$b_i'=1/(r_i^2(1+t)^2)$, so $|h_i'b_i'|/(2h_i^2)=1/(2(1+t)^2)$.
For binary entropy $h_i=R^2/w$, $R=\sqrt H/r_i$ and $|b_i'|\le2R$,
so $|h_i'b_i'|/(2h_i^2)\le |1-2x_i|/R\le1$.
Thus \eqref{eq:feature-derivatives} and \eqref{eq:interaction-chain} give
\[
 |\nabla_u\widehat{\mathcal I}|\le\sqrt2/5,\qquad
 \|\nabla_u^2\widehat{\mathcal I}\|_{\rm op}\le 2/5+1/5=3/5 .
\]
Since $|\widehat{\mathcal I}|\le1/5$, differentiating
$J=-\log(1+\widehat{\mathcal I})$ now gives
\begin{align}
 |J|&\le\log(5/4),\qquad
 |\nabla_u J|\le\frac{\sqrt2/5}{4/5}=\frac{\sqrt2}4,\notag\\
 \|\nabla_u^2 J\|_{\rm op}
 &\le\frac{\|\nabla_u^2\widehat{\mathcal I}\|_{\rm op}}{1+\widehat{\mathcal I}}
 +\frac{|\nabla_u\widehat{\mathcal I}|^2}{(1+\widehat{\mathcal I})^2}
 \le\frac{3/5}{4/5}+\frac{2/25}{(4/5)^2}=\frac78 .
 \label{eq:interaction-chart}
\end{align}
Let $V_i$ be the linear interpolant of $U_i$ on the coordinate grid
and $J_\delta$ the simplex interpolant of $J$. On a given simplex
each $V_i$ is affine and agrees with $U_i$ at all vertex coordinates.
Uniqueness of affine interpolation therefore gives
\begin{equation}\label{eq:joint-interpolant}
 V(q)=\sum_{i=1}^d V_i(u_i)+J_\delta(u),\qquad q_i=r_i u_i .
\end{equation}
Since $\Psi_i'\le1$, each cell has diameter at most
$\sqrt d\,\delta$ in $u$. By \eqref{eq:interaction-chart} the oscillation
of $\partial_{u_i}J$ there is at most $7\sqrt d\,\delta/8$.
For an edge $[v,v+l e_i]$ of the simplex, the secant formula gives
\[
 |\partial_{u_i}J_\delta(u)-\partial_{u_i}J(u)|
 \le\frac1l\int_0^l
 |\partial_{u_i}J(v+t e_i)-\partial_{u_i}J(u)|\,\dd t
 \le 7\sqrt d\,\delta/8
\]
in its interior. Integrating along $[v,u]$ and using continuity yields
\[
|J_\delta(u)-J(u)|\le (7d\delta/8)|u-v|\le C_d\delta^2.
\]
Adding the scalar errors from Step~4 using \eqref{eq:joint-interpolant}
proves \eqref{eq:interpolation}.
The endpoint divergence in Step~5 and boundedness of $J$ give
compact sublevels for $U$. The uniform error in \eqref{eq:interpolation}
gives $\{V\le s\}\subseteq\{U\le s+C_d\delta^2\}$, so the sublevels
of $V$ are compact as well.
\end{proof}

To prove \eqref{eq:regular}, we compare $V$ with the sum of the
one-dimensional potentials. Write
$U_0(q)=\sum_{i=1}^d U_i(q_i/r_i)$,
$L_i=\partial_{q_iq_i}-r_i^{-1}U_i'\partial_{q_i}$
and $L_0=\sum_{i=1}^d L_i$. On any compact interior box use
$\|\cdot\|_0$ for the norm under the normalized restriction
of $e^{-U_0}\dd q$. For this subsection $R=\operatorname{diag}(r_i)$.

\begin{lemma}[Neumann estimate for the interacting models]\label{le:joint}
For all sufficiently small $\delta$ depending only on $d$,
\eqref{eq:regular} holds for the joint $V$ with $C_0$
independent of $\kappa$ and the box.
\end{lemma}

\begin{proof}
\textbf{Step 1. Product potential.}
Fix a compact interior box $K$ and let $b$ be a finite cosine sum
on $K$. Let $\nu_0$ be the probability defining $\|\cdot\|_0$. Write $a_i=r_i^{-1}U_i'(q_i/r_i)$,
$w_i=\partial_{q_i}b$ and $z_i=L_i b=\partial_{q_i}w_i-a_iw_i$.
For the product potential $f_0=\sum_{i=1}^d g_i$ in the original
coordinates, $G^{-1/2}H_{f_0}G^{-1/2}=R^{-2}$. The identity
\eqref{eq:chart-bochner} is local on $Q^{-1}(K)$, where the mirror
derivatives are bounded and $G$ is uniformly positive definite.
Dropping its first square gives
\begin{equation}\label{eq:scaledgrad}
 \left\|R^{-1}\nabla b\right\|_0^2\le\|L_0 b\|_0^2 .
\end{equation}
In $q$ coordinates the fields $w_i e_i$ and $\nabla b$ are tangent
to all faces of $K$. Applying Lemma~\ref{le:weighted-ibp}\textup{(i)--(iii)}
with potential $U_0$ to these fields gives
\begin{align}
 \|z_i\|_0^2
 &=\|\partial_{q_i}w_i\|_0^2+
         \int_K a_i' w_i^2\,\dd\nu_0,\label{eq:coordinate-bochner}\\
 \|L_0 b\|_0^2
 &=\|\nabla^2 b\|_0^2+
         \int_K\sum_{i=1}^d a_i' w_i^2\,\dd\nu_0 .
 \label{eq:product-bochner}
\end{align}
Indeed $\operatorname{tr}((D(w_i e_i))^2)=(\partial_{q_i}w_i)^2$
and $\nabla^2 U_0=\operatorname{diag}(a_1',\ldots,a_d')$.
Subtracting the sum of \eqref{eq:coordinate-bochner} from
\eqref{eq:product-bochner} yields
\begin{equation}\label{eq:mixed}
 \|L_0 b\|_0^2=\sum_{i=1}^d\|z_i\|_0^2+
           \sum_{1\le i\ne j\le d}\left\|\partial_{q_iq_j}b\right\|_0^2 .
\end{equation}
Since $a_iw_i=\partial_{q_i}w_i-z_i$, \eqref{eq:mixed} gives
\begin{equation}\label{eq:weight-sum}
 \sum_{i=1}^d\|a_iw_i\|_0^2
 \le 2\|\nabla^2 b\|_0^2+2\|L_0 b\|_0^2 .
\end{equation}
By \eqref{eq:curvature}, $a_i'\ge-Cr_i^{-2}-a_i^2/4$.
Substituting this bound into \eqref{eq:product-bochner} and using
\eqref{eq:scaledgrad} and \eqref{eq:weight-sum}, we obtain
\begin{align*}
 \left\|\nabla^2 b\right\|_0^2
 \le \|L_0 b\|_0^2+C\left\|R^{-1}\nabla b\right\|_0^2
       +\frac14\sum_{i=1}^d\|a_iw_i\|_0^2
       \le (C+3/2)\|L_0 b\|_0^2+\frac12\|\nabla^2 b\|_0^2 .
\end{align*}
Absorption, \eqref{eq:weight-sum} and the Cauchy--Schwarz inequality give
\begin{equation}\label{eq:weighted}
 \left\|\nabla^2 b\right\|_0+\sum_{i=1}^d\|a_i w_i\|_0
 \le C_d\|L_0 b\|_0 .
\end{equation}

\textbf{Step 2. Transfer to the interpolated potential.}
Since $V-U_0=J+(V-U)$, the interaction and the interpolation
error contribute separately to $(L_V-L_0)b$. By
\eqref{eq:curvature}--\eqref{eq:interpolation}, \eqref{eq:scaledgrad}
and \eqref{eq:weighted},
\begin{align*}
 \|(L_V-L_0)b\|_0
 &=\left\|\nabla_u(J+V-U)\cdot R^{-1}\nabla b\right\|_0\\
 &\le \frac{\sqrt2}4\left\|R^{-1}\nabla b\right\|_0
    +C_d\delta\sum_{i=1}^d
       \left(r_i^{-1}\|w_i\|_0+\left\|a_i w_i\right\|_0\right)
       \le \left(\sqrt2/4+C_d'\delta\right)\|L_0 b\|_0 .
\end{align*}
Choose $\delta$ so that $\sqrt2/4+C_d'\delta\le1/2$.
Then $\|L_0 b\|_0\le2\|L_V b\|_0$. The bounds
\eqref{eq:interpolation} and $|\mathcal I|\le1/5$ imply
\[
 \|V-U_0\|_\infty\le C_d\delta^2+\log(5/4)=:M,\qquad
 e^{-2M}\le\frac{\dd\omega_K}{\dd\nu_0}\le e^{2M}.
\]
By \eqref{eq:scaledgrad} and \eqref{eq:weighted},
\begin{align*}
 \left\|\nabla^2 b\right\|_{\omega_K}+\left\|R^{-1}\nabla b\right\|_{\omega_K}
 &\le e^M(1+C_d)\|L_0 b\|_0
 \le 2e^{2M}(1+C_d)\|L_V b\|_{\omega_K}.
\end{align*}
The constant is uniform in $K,\kappa$ and all sufficiently small
$\delta$. Since $\nabla V$ is essentially bounded on each $K$,
the cosine approximation in Step~1 of Lemma~\ref{le:transport}
extends this estimate to every $H^2(K)$ function satisfying the
Neumann condition.
\end{proof}

\subsection{MLA moments and exit probabilities}\label{app:lower}

\begin{proof}[Proof of Proposition~\ref{pr:mla}]
\phantomsection\label{proof:mla}

Write $R_i=\partial_i\mathcal I/(1+\mathcal I)$, so
$\partial_i f=g_i'-R_i$. For fixed $\kappa$, $R_i$ is bounded
uniformly over $\X$ since $|R_i|\le |b_i'|/4$ and the derivatives
of all features in Example~\ref{ex:models} are bounded for fixed
$\kappa$.

For Gaussian and Beta, $g_i'=\ell y_i$, with $y_i=x_i$
and $y_i=B(2x_i-1)/w$, respectively, each ranging over $\R$.
For Gaussian $G_{ii}=1$. For Beta, $(2x_i-1)^2=1-4w$ gives
$G_{ii}=B(1-2w)/w^2=y_i^2/B+2B/w\ge8B$.
If $|2x_i-1|\ge1/2$ then $1/w\le2|y_i|/B$, and otherwise
$w\ge3/16$. Thus for both models \eqref{eq:mla} gives
\[
 \E\left[(y_i^+)^2\mid x\right]
 =((1-\alpha\ell)y_i+\alpha R_i(x))^2+2\alpha G_{ii}
 \le C_{\kappa,\alpha}(1+y_i^2).
\]
The support of \eqref{eq:start} is compact in $\X$, so the initial
$y_i$ is bounded. Induction gives $\E[Y_{n,i}^2]<\infty$ for each
finite $n$, and $\dd x_i/\dd y_i=G_{ii}^{-1}\le1$ and
$\dd q_i/\dd y_i=G_{ii}^{-1/2}\le1$ transfer this bound to both
coordinates.
For binary entropy $y=H\log(x/(1-x))$ ranges over $\R$, and
both $x$ and $q$ are bounded for fixed $\kappa$.
This proves part~\ref{it:mla-finite}.

For Gamma, $y_i=-B/x_i<0$. Given $X_0=x$, the proposal $Y_1$
in \eqref{eq:mla} is a nondegenerate Gaussian. Its density is
positive everywhere, so $\Prob(Y_{1,i}\ge0\mid X_0=x)>0$ and
$\Prob(Y_1\in\mathcal Y\mid X_0=x)>0$. On $[-1,0]^d$ the density
has a positive minimum $c_x$. Hence
\[
 \E\!\left[\left.\frac{B^2}{Y_{1,i}^2}\ind_{\{Y_1\in\mathcal Y\}}
        \right| X_0=x\right]
 \ge c_x\int_{-1}^0 B^2 y^{-2}\,\dd y=\infty .
\]
Averaging over $X_0$ and dividing by $\Prob(Y_1\in\mathcal Y)>0$ gives
$\E[X_{1,i}^2\mid Y_1\in\mathcal Y]=\infty$, proving part~\ref{it:mla-gamma}.

For orthant entropy fix one coordinate and let $s_0=x_i$.
Then $y_i=\log s_0$, $G_{ii}=1/s_0$ and
$g_i'(s_0)=\ell\log(s_0/(32r^2))$.
The Gaussian exponential moment gives
\begin{equation}\label{eq:blow}
 \E[X_i^+\mid x]=(32r^2)^{\alpha\ell}
        s_0^{1-\alpha\ell}\exp(\alpha/s_0+\alpha R_i(x)).
\end{equation}
For $n\ge2$ condition on the full state $X_{n-2}=x$. Then
$\log X_{n-1,i}$ is normal with finite mean $m_x$ and variance
$\sigma_x^2=2\alpha_{n-1}/s_0>0$. Since $R_i$ is bounded, applying
\eqref{eq:blow} with $\alpha=\alpha_n$ gives
\[
 \E[X_{n,i}\mid X_{n-2}=x]\ge
 c_{x,\alpha}\int_\R\exp\left(\alpha e^{-s}+(1-\alpha\ell)s
              -\frac{(s-m_x)^2}{2\sigma_x^2}\right)\dd s=\infty
\]
for some $c_{x,\alpha}>0$, since $\alpha e^{-s}$ dominates the
quadratic term as $s\to-\infty$. Averaging over $X_{n-2}$ gives
$\E[X_{n,i}]=\infty$. Since $s^2\ge s$ for $s\ge1$ and
$Q_i(s)^2/s\to4$ as $s\to\infty$ by Table~\ref{tab:models}, we have
$\E[X_{n,i}^2]=\E[Q_i(X_{n,i})^2]=\infty$ for every $n\ge2$.
This proves part~\ref{it:mla-orthant}.

The target has finite second moments in $x$
by \eqref{eq:mat} and Lemma~\ref{le:coercivity}, and in $q$ since
\[
 \E_\pi\left[|Q(X)|^2\right]\le\frac32\sum_{i=1}^d r_i^2\int_{I_i}u^2p_i(u)\,\dd u
 <\infty
\]
by \eqref{eq:interaction-density} and \eqref{eq:tails}. Thus both
costs are infinite by $|z|^2\le2|z-\bar z|^2+2|\bar z|^2$.
\end{proof}

The following estimate controls the motion of a slow coordinate
on the time scale used in Theorem~\ref{th:lower} and
Corollary~\ref{cor:diffusion}.

\begin{lemma}[Exit probability of a slow coordinate]\label{le:slow}
Consider the Gaussian, Beta and binary entropy models in
\eqref{eq:coupled} with initial law \eqref{eq:start}. Fix a slow
coordinate $i$ and let $u_i(x)=Q_i(x_i)/r_i$ with $r_i^2=3\kappa/13$.
There exists $c_*>0$ independent of $\kappa$ such that, for any
positive deterministic MLA steps,
\[
 \Prob\left(u_i(X_n)>-0.9\right)\le0.04
 \qquad\text{if}\quad \sum_{j=1}^n\alpha_j\le c_*\kappa .
\]
For Gaussian and Beta, the overdamped diffusion \eqref{eq:od}
satisfies $\Prob(u_i(X_t)>-0.9)\le0.04$ for $0\le t\le c_*\kappa$.
\end{lemma}

\begin{proof}
\textbf{Step 1. Rescaling the slow coordinate.}
Write $R_i=\partial_i\mathcal I/(1+\mathcal I)$ and suppress
the index $i$ in $x_i,y_i,u_i$ for the scalar formulas.
For Gaussian take $s=y/r_i=u$.
For Beta take $s=y/B=(2x-1)/w$. For binary entropy take
$s=y/H=\log(x/(1-x))$. In each case $s$ is a smooth increasing
function of $u$ independent of $\kappa$ in the slow coordinate,
by Table~\ref{tab:models} and the identities $B=2r_i^2$, $H=32r_i^2$
from Example~\ref{ex:models}. Let $D_y$ be the corresponding denominator
$r_i,B,H$. Since $g_i'=\phi_i'/r_i^2$ for these models,
\eqref{eq:mla} gives
\begin{equation}\label{eq:small}
 s'=s+v\,b(x)+\sqrt v\,a_0(s)\xi,\qquad
 b(x)=-s+\frac{r_i^2}{D_y}R_i(x),\qquad v=\alpha/r_i^2 .
\end{equation}
For the Gaussian row $|R_i|\le1/(4r_i)$ on a slow
coordinate. For the other two rows the slow $h_i(x_*)$ is
independent of $\kappa$, so $|R_i|\le C$ and $r_i^2/D_y\le1$.
Thus $|b(x)|\le |s|+C$ uniformly in the remaining coordinates.
The three diffusion coefficients in the same order are
$a_0(s)=\sqrt2$,
$a_0(s)=\frac{\sqrt{1-2w}}{w}$
and $a_0(s)=\frac{1}{4\sqrt w}$.
For example, for Beta the rescaled variance is
$2\alpha B(1-2w)/(B^2w^2)=v(1-2w)/w^2$.

\textbf{Step 2. Exit probability for the discrete MLA.}
Let $K$ be the image in $s$ of $[-2,-0.9]$ in $u$.
On this fixed compact set both $b(x)$ and $a_0(s)$ are uniformly
bounded by the three formulas. Let $v_j=\alpha_j/r_i^2$, $V_n=\sum_{j=1}^n v_j$
and let $\tau$ be the first exit time from $K$. The indicator
$I_j=\ind_{\{\tau\ge j\}}$ depends only on the history through
step $j-1$. Summing \eqref{eq:small} up to and including the
exit increment gives
\[
 s_{n\wedge\tau}-s_0=A_n+M_n,\quad
 A_n=\sum_{j=1}^n I_j v_j b(X_{j-1}),\quad
 M_n=\sum_{j=1}^n I_j\sqrt{v_j}\,a_0(s_{j-1})\xi_j .
\]
The centered increments of $M_n$ are orthogonal since each
$\xi_j$ is independent of the history and has mean zero.
As $s_{j-1}\in K$ whenever $I_j=1$,
\begin{equation}\label{eq:drift}
 |A_n|\le CV_n,\qquad
 \E\left[M_n^2\right]=\sum_{j=1}^n v_j\E\left[I_j (a_0(s_{j-1}))^2\right]\le CV_n .
\end{equation}
For each model the image of $[-1.6,-1]$ in $s$ is a compact
subset of the interior of $K$, independent of $\kappa$. Let
$\delta_0>0$ be the minimum of its distances to $K^c$ over the
three models.
On $\{\tau\le n\}$ we have $|M_n|\ge\delta_0-CV_n$ by
\eqref{eq:drift}. Choose $C$ large enough for both \eqref{eq:drift}
and the continuous estimates in Step~3. Let
\[
 c_*=\frac{3}{13}\min\left\{\frac{\delta_0}{2C},
                               \frac{\delta_0^2}{100C}\right\}.
\]
If $\sum_{j=1}^n\alpha_j\le c_*\kappa$, then
$V_n\le c_*\kappa/r_i^2=13c_*/3$. Consequently,
\[
 \Prob(\tau\le n)\le\Prob(|M_n|\ge\delta_0/2)
 \le 4CV_n/\delta_0^2\le0.04 .
\]
Since $s$ increases with $u$, the event $u_i(X_n)>-0.9$
implies $\tau\le n$.

\textbf{Step 3. Exit probability for the overdamped diffusion.}
For the Gaussian and Beta models the dual SDE \eqref{eq:od} is
globally well posed. For each fixed $\kappa$, the drift components
$-r_i^{-2}y_i+R_i(x(y))$ are Lipschitz since $G\succeq I_d$,
the first two derivatives of $b_i$ are bounded and $1+\mathcal I\ge4/5$.
The diagonal diffusion entries are Lipschitz since
\[
 \left|\frac{\dd \sqrt{G_{ii}}}{\dd y_i}\right|=
 \frac{|\phi_i^{(3)}|}{2(\phi_i'')^{3/2}}
 \le
 \begin{cases}
 0 &\text{for Gaussian},\\
 1/\sqrt B&\text{for Beta by \eqref{eq:logbarrier}} .
 \end{cases}
\]
For the same slow coordinate set $s_t=Y_{t,i}/D_y$ and let
$\tau$ be the first hitting time of $\partial K$. Up to this time,
\[
 s_{t\wedge\tau}-s_0=
 \underbrace{\frac1{r_i^2}\int_0^{t\wedge\tau} b(X_v)\,\dd v}_{A_t}
 +\underbrace{\frac1{r_i}\int_0^{t\wedge\tau}
                   a_0(s_v)\,\dd B_{v,i}}_{M_t}.
\]
The same bounds on $K$ and It\^o's isometry give
$|A_t|\le Ct/r_i^2$ and $\E[M_t^2]\le Ct/r_i^2$.
For $t\le c_*\kappa$ we have $t/r_i^2\le13c_*/3$, so $|A_t|\le\delta_0/2$.
Thus
\[
 \Prob(\tau\le t)\le\Prob(|M_t|\ge\delta_0/2)
 \le\frac{4Ct}{r_i^2\delta_0^2}\le0.04 .
\]
Continuity gives
$\{u_i(X_t)>-0.9\}\subseteq\{\tau\le t\}$.
\end{proof}

\end{document}